\documentclass{article}

\PassOptionsToPackage{numbers,compress}{natbib}
\usepackage[preprint]{neurips_2026}
\usepackage[utf8]{inputenc}
\usepackage[T1]{fontenc}
\usepackage{hyperref}
\usepackage{url}
\usepackage{booktabs}
\usepackage{amsfonts}
\usepackage{amsmath,amssymb}
\usepackage{nicefrac}
\usepackage{microtype}
\usepackage{xcolor}
\usepackage{graphicx}
\usepackage{enumitem}
\usepackage{xspace}
\usepackage{multirow}
\usepackage[ruled,vlined]{algorithm2e}
\usepackage{array}
\usepackage{amsthm}
\usepackage{bm}
\usepackage{rotating}
\usepackage[section]{placeins}
\usepackage{needspace}
\graphicspath{{figures/}}

\hypersetup{colorlinks=true,linkcolor=blue!50!black,citecolor=blue!50!black,urlcolor=blue!50!black}

\AddToHook{bfseries}{\boldmath}

\newcommand{\httpsurl}[1]{\href{https://#1}{\mbox{\nolinkurl{https://}}\nolinkurl{#1}}}
\makeatletter
\def\bib@httpsurl#1{\bib@httpsurl@#1\@nil}
\def\bib@httpsurl@ https://#1\@nil{\httpsurl{#1}}
\renewcommand{\bibfont}{\let\url\bib@httpsurl\def\UrlBreaks{\do\/\do\?\do\=}}
\makeatother

\newtheorem*{conjecture*}{Conjecture}

\newcommand{\method}{\textsc{Lithe}\xspace}
\newcommand{\swift}{\textsc{Lithe}\xspace}
\newcommand{\fluxd}{FLUX.1-dev\xspace}
\newcommand{\sdxl}{SDXL\xspace}

\title{LITHE: Lattice-Indexed Twin Hadamard Encoding for Diffusion Personalization}

\author{%
  Jian Jiang \\
  Global College, Shanghai Jiao Tong University \\
  \texttt{jian.jiang@sjtu.edu.cn} \\
  \And
  Oya Celiktutan \\
  King's College London \\
  \texttt{oya.celiktutan@kcl.ac.uk} \\
  \And
  Yaohui Wang \\
  Shanghai AI Laboratory \\
  \texttt{wangyaohui@pjlab.org.cn} \\
  \And
  Yutong Ban \\
  Global College, Shanghai Jiao Tong University \\
  \texttt{yban@sjtu.edu.cn} \\
}

\begin{document}

\maketitle

\begin{abstract}
Diffusion personalization services maintain growing catalogues of LoRA
adapters, but GPU memory limits how many can stay resident (about
$150$ rank-$16$ adapters on an A100 80\,GB GPU
running \fluxd). We introduce \method{}, a LoRA-compatible
deployment representation that stores each adapter as an
integer-index stream over a deterministic Hadamard codebook.
Bit packing lets us keep $10{,}000$ adapter slots in under $80$\,GB.
A warm decode takes $4.56$\,ms per adapter. The same on-disk indices
support two serving modes. In \emph{index-resident} mode, each image
in a batch can use a different adapter. The \emph{decoded compiled}
mode runs within $1\%$ of an
optimized LoRA${+}$compile baseline at $1024^2$ and
$1.07$--$1.42{\times}$ faster at lower resolutions. On disk, each
rank-$16$ adapter averages $3.23$\,MB. Dense bf16 LoRA files are
$47{\times}$ and $190{\times}$ as large at
$r{=}16$ and $r{=}64$, respectively.\footnote{Code is at \href{https://github.com/JianJiang1995/LITHE}{\nolinkurl{github.com/JianJiang1995/LITHE}} and adapters at \href{https://huggingface.co/Fanjue/LITHE}{\nolinkurl{huggingface.co/Fanjue/LITHE}}.}
\end{abstract}

\begin{figure}[!ht]
  \centering
  \includegraphics[width=\linewidth,height=0.36\textheight,keepaspectratio]{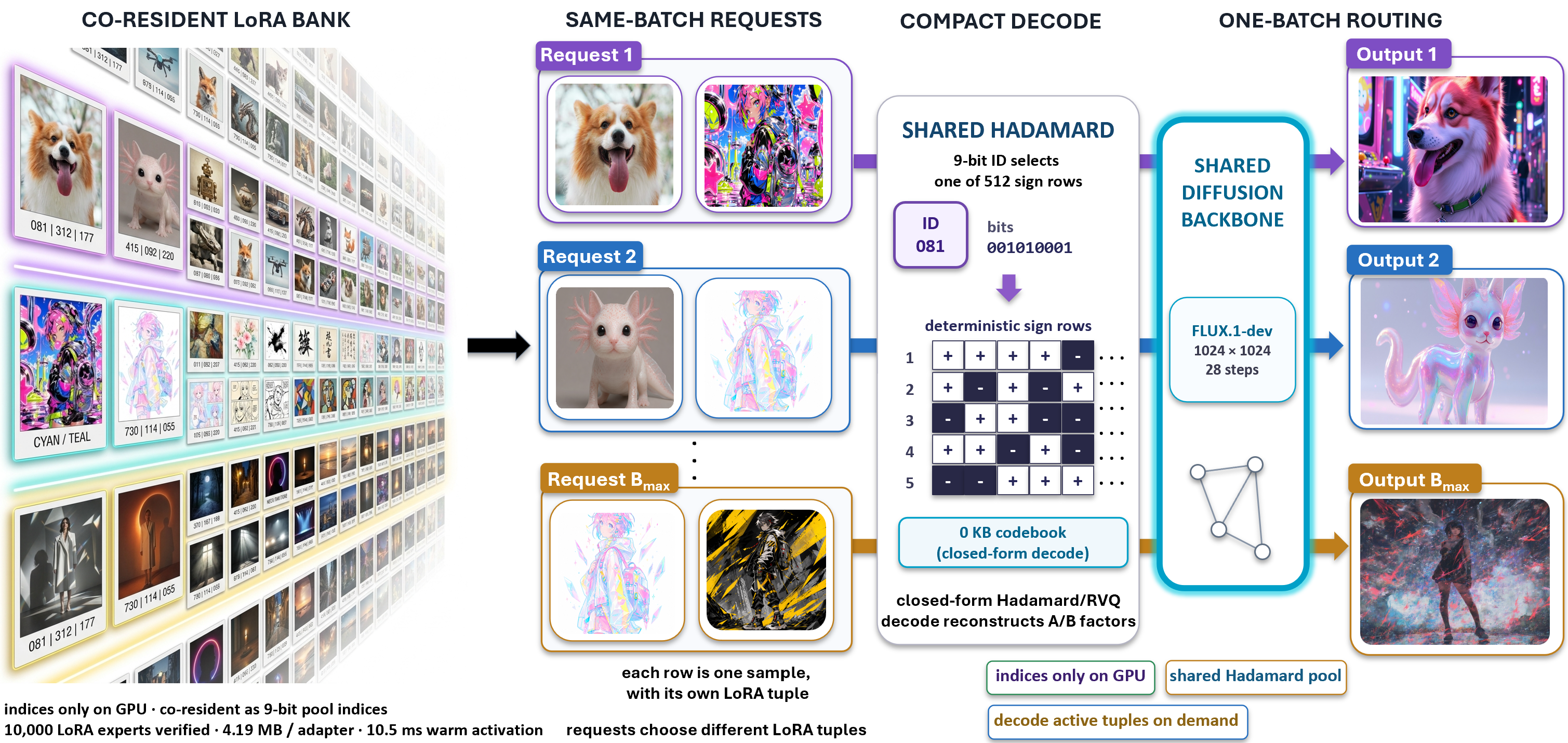}
  \caption{\textbf{Per-sample routing with \method{} on \fluxd.}
  At $1024^2/28$ steps, $10{,}000$ slots fit in $75.7$\,GB with
  $B_{\max}{=}14$ adapters per batch (Tab.~\ref{tab:hybrid-main},
  P6, $13.04$\,s/sample). At $256^2/4$ steps, $B{=}96$ distinct
  adapters take $16.43$\,s versus $163.5$\,s in sequence
  ($9.95{\times}$ speedup, App.~\ref{sec:appendix-interference}).
  Tab.~\ref{tab:walltime-main} compares LoRA${+}$compile with the
  decoded compiled mode. The $10{,}000$-slot test uses packed indices.}
  \label{fig:qual}
\end{figure}

\section{Introduction}
\label{sec:intro}

Two requests to the same diffusion model may call for different
subjects, styles, or combinations of the two. A personalization
service maintains a catalog of small adapters that capture art styles
(StyleDrop~\citep{sohn2023styledrop}, StyleShot~\citep{gao2024styleshot},
InstantStyle~\citep{wang2024instantstyle}), reference-image conditioning
modules, lighting and pose templates, outfit and garment concepts,
painterly and anime stylizations, and subject identities trained from a
handful of
images~\citep{ruiz2023dreambooth,kumari2023customdiffusion,gal2023textual}.
At request time, the platform must route a prompt to one or more of
these experts, sometimes compose
them~\citep{shah2024ziplora,gu2023mixofshow,huang2023lorahub,frenkel2024blora},
and render under request-level latency and throughput constraints.
Our goal is a representation of LoRA factors that makes this
Diffusers serving loop cheaper, regardless of which personalization
recipe produced the expert.

Three bottlenecks dominate this serving path on a rank-$16$ \fluxd
adapter (the production setting throughout this paper). (i) Hot-swap
latency: replacing the active LoRA at runtime without restarting the
backbone requires disk-loading the next ${\sim}150$\,MB of bf16 (bfloat16)
weights, merging that delta into the base
weights for the render, and
reverting the merge afterwards. The full cycle measures
${\sim}0.9$\,s on $1{\times}$A100 80\,GB ($0.05$ revert $+$ $0.78$ load
$+$ $0.06$ merge; CephFS catalog cold-touch, $4$-server consensus,
App.~\ref{app:fuse-remeasure}), paid again whenever a request activates
a different expert. (ii) Module-global fusion forces serial fuse-and-render under
heterogeneous traffic, sacrificing GPU batch parallelism. (iii)
Catalogs of thousands of community and user-trained experts at
${\sim}150$\,MB each are expensive to store, transfer, and keep
resident in GPU memory. This paper's scope is the representation
beneath that active set: keeping large catalogs as compact index
streams, decoding only activated adapters, and routing those adapters
within one diffusion batch. We report \method{}'s serving cost against
both the measured Diffusers serial fuse path and an optimized dense
multi-LoRA baseline, a resident graph-compiled $r{=}16$ LoRA
(Tab.~\ref{tab:walltime-main}).

Existing work covers parts of this serving path. Quantization-based compressors~\citep{dettmers2023qlora,li2023loftq}
and structural PEFT variants~\citep{liu2024dora,kopiczko2024vera,balazy2024lora_xs}
reduce per-expert weight footprint but still emit LoRA weight tensors at
deployment. Composition- and interference-oriented work
(ZipLoRA~\citep{shah2024ziplora}, Mix-of-Show~\citep{gu2023mixofshow},
LoRAHub~\citep{huang2023lorahub}, B-LoRA~\citep{frenkel2024blora},
MoLE~\citep{wu2024mole}) targets multi-expert
stacking and routing, again on LoRA weight tensors. Multi-LoRA serving
systems (Punica~\citep{chen2024punica}, S-LoRA~\citep{sheng2024slora})
batch heterogeneous LoRAs on a shared backbone but still require full
LoRA weights when a new adapter enters the active set. \method{}
keeps the catalog in GPU memory as compact index streams and
decodes only the adapters selected by a request.

We introduce \method, a Hadamard-indexed parameterization for
diffusion LoRA. It changes how we store and serve the LoRA $A/B$
factors while preserving the low-rank update. During training
those factors are represented as integer
indices into an asymmetric twin codebook using straight-through
estimation. At deployment, index streams replace the dense
per-adapter weight tensors and are decoded into the corresponding LoRA
update on demand. The decode is a closed-form Hadamard sign
recombination that runs in $4.56$\,ms warm, against ${\sim}900$\,ms for
the standard serial-fuse swap path (\S\ref{sec:moe},
App.~\ref{app:fuse-remeasure}). \method{} therefore yields
compact adapter payloads, pointer-level hot-swap, low-overhead
host-side composition, and prompt-level routing across heterogeneous
LoRA experts, while leaving the host backbone unchanged.

\paragraph{Contributions.}
(1) We encode both diffusion LoRA factors with a shared Hadamard
sign pool $H_9$ (\S\ref{sec:method}). The two factors use different
scales ($\sigma_A^{\mathrm{cb}}{=}0.06$ for $A$, a
multiscale residual chain at $\{0.0025,0.001,0.0005\}$ for $B$). The
deployed adapter is an index stream over a $0$\,KB deterministic pool.
A four-cell ablation along the scale axis
(Tab.~\ref{tab:twin-isolation-main}) shows that removing the
per-side scale asymmetry, not pool-sign separation, causes the
model to collapse.
\par (2) We use the same per-concept index stream for two serving modes
(\S\ref{sec:moe}). The \emph{decoded compiled} mode for hot sets
($N_{\mathrm{res}}{\lesssim}156$ during a $B{=}14$, $1024^2$ render) is $0.8\%$ slower than an optimized
LoRA${+}$compile baseline at $1024^2$/$28$
(Tab.~\ref{tab:walltime-main}). A \emph{bit-packed
index-residency} mode, verified at $10{,}000$ slots and $75.7$\,GB,
routes $14$ heterogeneous $1024^2$/$28$ requests per forward
(Tab.~\ref{tab:hybrid-main} P6) and $96$ at $256^2$/$4$
(App.~\ref{sec:appendix-interference}, $16.43$\,s vs.\ serial
$163.5$\,s). App.~\ref{app:serving-ablation} separates the
contributions of graph compilation and the codebook-shared decode
cache.
\par (3) We evaluate the storage--quality trade-off on DreamBooth-30,
CC101-20, SCIdentity, and SC-40 (\S\ref{sec:eval}). A \method{}
adapter averages $3.23$\,MB per concept (LZMA-9 compression of the
$7.18$\,MB uint16 stream), ${\sim}47{\times}$/${\sim}190{\times}$
smaller than bf16 $r{=}16$/$r{=}64$ LoRA. The LLM-avg gap to LoRA stays
within $0.18$ on the three identity benchmarks
(Tab.~\ref{tab:db30-pareto}). Strict identity remains a limitation
(App.~\ref{app:limits-impact}).

\section{Related Work}
\label{sec:related}

\paragraph{PEFT for diffusion personalization.}
LoRA~\citep{hu2022lora} freezes the backbone and inserts low-rank
updates, becoming the de-facto recipe for FLUX/SD3-style
diffusion~\citep{flux2024,esser2024sd3} personalization. Variants attack
the residual cost: \textsc{AdaLoRA}~\citep{zhang2023adalora} adaptively
prunes singular values, \textsc{DoRA}~\citep{liu2024dora} decomposes
magnitude and direction, and \textsc{VeRA}~\citep{kopiczko2024vera} freezes
randomly-initialized projection matrices and only learns scaling vectors.
\textsc{LoRA-XS}~\citep{balazy2024lora_xs} inserts a tiny trainable
$r{\times}r$ block between SVD-derived frozen factors.
\textsc{DyLoRA}~\citep{valipour2023dylora} trains rank prefixes so the
deployed rank can vary, and \textsc{LoRA-FA}~\citep{zhang2023lorafa}
freezes one LoRA factor to reduce optimization state.
The LyCORIS family~\citep{yeh2023lycoris} explores Kronecker
(\textsc{LoKr} / \textsc{DiffuseKronA}~\citep{marjit2024diffusekrona}) and
Hadamard (\textsc{LoHa}) factorizations for SD attention/MLP blocks.
\textsc{SVDiff}~\citep{han2023svdiff} fine-tunes only per-Linear singular-value
deltas, \textsc{OFT}~\citep{qiu2023oft} parameterizes weight updates as
orthogonal Cayley-Neumann blocks, and \textsc{Textual Inversion}~\citep{gal2023textual}
trains only a single placeholder token-embedding row.
\textsc{T-LoRA}~\citep{soboleva2026tlora} is diffusion-specific. It keeps
the LoRA factorization but masks the rank dimension as a function of the
denoising timestep, which throttles the effective rank at high-noise
(overfit-prone) steps. This regulariser is concurrent with our
submission and orthogonal to the discrete-codebook axis we explore.
All of these reduce training-time parameters but store continuous fp16/bf16
deltas.
\textsc{HyperDreamBooth}~\citep{ruiz2024hyperdreambooth} reports very
small per-subject representations via a shared hypernetwork; \method{}
targets a different operating point, namely LoRA-compatible
integer-index adapters with same-batch routing. For style personalization,
\textsc{StyleDrop}~\citep{sohn2023styledrop} attaches a per-style adapter
to Muse, and \textsc{StyleShot}~\citep{gao2024styleshot} sidesteps
per-style tuning altogether via a pretrained style encoder.
\method{} stores per-subject \emph{integer indices} over deterministic
Hadamard codewords rather than LoRA weight tensors.

\paragraph{Discrete representation and post-hoc quantization.}
VQ-VAE~\citep{van2017vqvae} introduced discrete latent codes;
SoundStream~\citep{zeghidour2021soundstream} and
EnCodec~\citep{defossez2022encodec} made residual VQ standard in neural
codecs. \textsc{Neural Weight Search} (NWS)~\citep{jiang2022nws} is the
closest discrete-adapter precedent: it represents per-task classifier
adapters as indices into a shared $K$-means codebook fitted from oracle
weights for small CNNs trained from scratch. \method{} differs in the
object being parameterized and in the deployment constraints. It trains
FLUX LoRA $A/B$ factors natively with a straight-through estimator and
uses asymmetric twin pools for the observed
$\sigma_A{\gg}\sigma_B$ factor scales. It also replaces the learned
shared table with a deterministic Hadamard pool and exposes ordinary
decoded LoRA factors for same-batch routing. In the PEFT literature, quantization has been applied
\emph{post-training}: GPTQ~\citep{frantar2023gptq},
QLoRA~\citep{dettmers2023qlora}, LoftQ~\citep{li2023loftq},
AQLM~\citep{egiazarian2024aqlm}, and QuIP\#~\citep{tseng2024quipsharp}
quantize an already-trained continuous adapter or backbone.
LQ-LoRA~\citep{guo2024lqlora} and QA-LoRA~\citep{xu2024qalora} instead
quantize the frozen backbone so that low-rank finetuning fits in
memory. That axis is complementary. They compress what the adapter
attaches to, \method{} discretizes the adapter itself, and the two
compose naturally.
BitDelta~\citep{liu2024bitdelta} stores fine-tune deltas as $1$-bit
residuals with per-tensor scales. \method differs by training the
adapter \emph{natively} on a discrete codebook with straight-through
gradient estimation~\citep{bengio2013ste}. Its deployed integer
indices therefore decode deterministically to the reported deployed
weights, not to a post-hoc quantized dense checkpoint.

\paragraph{Token-level versus subject-level Mixtures-of-Experts.}
Sparse MoE~\citep{fedus2022switch,jiang2024mixtral} routes each
\emph{token} to a small subset of expert FFN blocks at every layer.
LoraHub~\citep{huang2023lorahub} and Mixture-of-LoRA-Experts
(MoLE)~\citep{wu2024mole} compose pre-trained LoRAs via gradient-free or
learned weighted averaging. ZipLoRA~\citep{shah2024ziplora},
Mix-of-Show~\citep{gu2023mixofshow}, and B-LoRA~\citep{frenkel2024blora}
fuse subject and style LoRAs but require pairwise training or
attention-mask engineering. \method{} addresses a complementary axis:
compact per-subject \emph{footprint} and serving \emph{hot-swap}
latency for prompt-routed diffusion personalization.
App.~\ref{app:baseline-coverage} documents the baseline coverage scope
and excluded ports.

\paragraph{Multi-LoRA serving.}
Punica~\citep{chen2024punica} introduces SGMV (Single-Group Matrix-Vector multiply, a batched per-sample routing kernel) to batch heterogeneous
LoRAs on a shared backbone with $\sim$$2$\,ms per-token overhead.
S-LoRA~\citep{sheng2024slora} scales to thousands of concurrently served
adapters via Unified Paging, and vLLM~\citep{kwon2023pagedattention}
integrates the Punica kernel for multi-tenant LoRA serving. These
systems excel at \emph{concurrent} inference once LoRA weights are
materialized, whereas \method{} asks how many adapters can be kept
resident before any LoRA weights are decoded. Our Triton route is
SGMV-style but operates on decoded index streams; we compare against resident
LoRA baselines in Tab.~\ref{tab:walltime-main} and against the released
Punica/S-LoRA SGMV kernel in App.~\ref{app:paging-modern}.
\method shrinks the per-subject disk payload by
$\sim$$47{\times}$ versus matched-rank bf16 LoRA. It uses the same SGMV
family of kernels for per-sample routing, adapted to run after a
packed-index decode rather than over dense resident factor tensors~(\S\ref{sec:moe}).

\section{Method}
\label{sec:method}

\method{} combines two architectural components. The first is
a \emph{twin codebook} that decouples the asymmetric
$\sigma_A{\gg}\sigma_B$ scales of LoRA factors $A$ and $B$. The second
is a \emph{Hadamard-sign codebook} construction whose codewords are
deterministic functions of a $512$-row, $9$-bit sign table derived from
a Sylvester Hadamard construction
\citep{conway1998sphere}. This construction gives a closed-form decode
(\S\ref{sec:method-native}) and a $0$\,KB shared-codebook deployment
(per-adapter index streams only; \S\ref{sec:moe}).

\begin{figure}[tbp]
  \centering
  \includegraphics[width=0.98\linewidth,height=0.36\textheight,keepaspectratio]{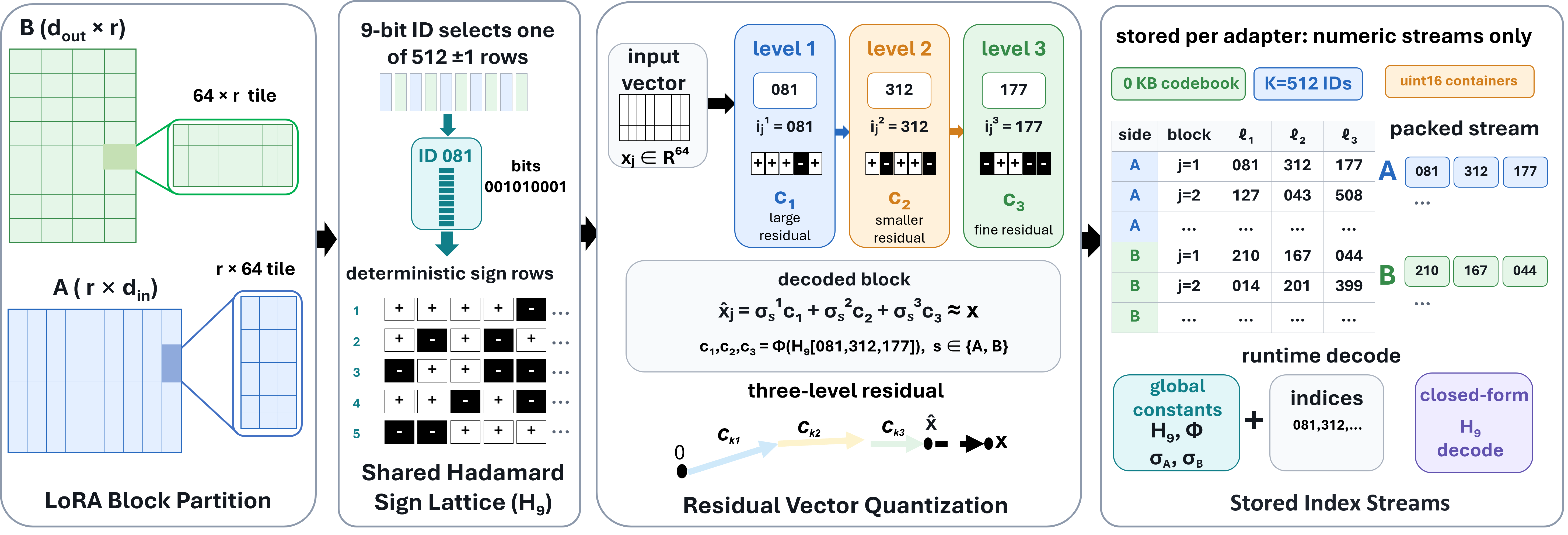}
  \caption{\textbf{Hadamard-indexed LoRA factors.}
  The diagram follows the deployed adapter path. (1) Each LoRA
  $A/B$ factor is partitioned into 64-value blocks. (2) A 9-bit ID
  selects a deterministic row of the shared Hadamard sign table. (3)
  Three residual levels store IDs whose scaled sign rows reconstruct
  the block. (4) The deployed per-adapter payload is only the index
  stream over side, block, and RVQ level; $H_9$, $\Phi$, and the
  side-specific $A/B$ scales are global procedural constants used by
  the runtime decoder.}
  \label{fig:method-lattice}
  \vspace{4pt}
\end{figure}

\subsection{\swift discrete LoRA training}

\paragraph{Setup.} Let $\Delta W = BA$ denote a LoRA correction, with
$A\in\mathbb{R}^{r\times d_{\text{in}}}$ and
$B\in\mathbb{R}^{d_{\text{out}}\times r}$, $r{\ll}\min(d_{\text{in}},d_{\text{out}})$.
\swift reshapes $A$ and $B$ into uniform vector blocks
$\{a_j\},\{b_j\}\subset\mathbb{R}^B$ ($B{=}64$ throughout) and quantizes
each block via $L$-level residual vector quantization (RVQ) against a
shared codebook of size $K$. The forward pass uses the discrete
reconstruction $\hat{a}=\sum_{\ell=1}^L c_{k_\ell}^{(\ell)}$; gradients
propagate through a straight-through
estimator~\citep{bengio2013ste,van2017vqvae}.
Figure~\ref{fig:method-lattice} shows the storage-to-decode pipeline
used throughout the paper. Each $A/B$ factor is first viewed as a
sequence of 64-value blocks. For every block and residual level, the
adapter stores an integer ID rather than a dense vector. At runtime the
ID stream selects deterministic Hadamard rows, applies the side-specific
scale schedule, and sums the three residual contributions into the
64-vector used by the LoRA matmul.

\paragraph{Hadamard codebook (asymmetric twin construction).}
In \method, the Hadamard construction fixes the codewords in advance.
The two codebooks differ in the scales applied to these codewords.
Both pools share the same $512$-row sign-signature table
$H_9{\in}\{\pm 1\}^{512\times 9}$ derived from a Sylvester Hadamard
construction (Conway--Sloane~\citep{conway1998sphere}, \S 4.7). A fixed
expansion map $\Phi$ turns each 9-bit signature into a 64-dimensional
sign codeword; the exact decode is given in Eq.~\ref{eq:closed-form-decode}.
The A and B sides
use asymmetric per-side scales: $\sigma_A^{\text{cb}}{=}0.06$ and
$\sigma_B^{\text{cb},\ell}{\in}\{0.0025,0.001,0.0005\}$ across the three
residual levels, set from observed scale statistics in our trained
continuous LoRA probes ($\sigma_A/\sigma_B{\approx}25{\times}$).
The equal A-side scale across residual levels is an empirical design
choice. It treats the Hadamard signs as an equal-amplitude combinatorial
sum rather than a coarse-to-fine residual schedule, while the smaller B
side receives decaying residual scales. The reported FLUX, SDXL, and
Qwen-Image runs use these constants as global implementation
constants, not per-adapter metadata. They are a fixed design heuristic,
not a rate-distortion guarantee, and App.~\ref{sec:appendix-rd}
gives the supporting heuristic calibration.
Both pools are
\emph{deterministic constants} of the construction; no learned parameters
are stored or transferred in the deployed pool. The Hadamard choice is a
computational and deployment property, not a quality lever. At
matched rate it stays within trial noise of learned and random sign
codebooks while storing no table (App.~\ref{app:impl-cb}).

\paragraph{Per-concept index encoding.}
Per-concept indices are uint16 vectors over a $K{=}512$-entry codebook,
with ${\sim}3.6\!\times\!10^{6}$ entries per concept (rank $r{=}16$,
$L{=}3$ levels, $304$ \fluxd Linears, both $A$ and $B$ sides).
All reported \fluxd quality and serving results use adapters trained
with the Kohya sd-scripts framework in fused-QKV form. Its $304$ Linears
cover the attention, MLP, and modulation projections of all double and
single blocks, and the same adapter becomes $494$ Diffusers wrappers
after QKV splitting. Our code release defaults to a lighter
$342$-Linear Diffusers configuration without the modulation layers
(${\sim}2.1\!\times\!10^{6}$ entries, $1.93$\,MB on disk under the same
coder), which no reported quality number uses.
Fixed $9$-bit packing would occupy $4.04$\,MB (measured zero-order
entropy ${\approx}8.99$ bits/symbol). We compress
the raw uint16 byte stream with LZMA-9, the lossless general-purpose
compressor of xz at its maximum preset ($9$). LZMA
exploits cross-level and cross-position correlations and reaches
$3.23$\,MB per concept on average over all $110$ \method{} $r{=}16$
adapters of our benchmarks (DreamBooth-30, CC101-20, SCIdentity,
SC-40). This is a ${\sim}47{\times}$ reduction relative to the matched
bf16 $r{=}16$ LoRA at $153.3$\,MB, and ${\sim}190{\times}$
relative to the strongest dense $r{=}64$ LoRA at $612.6$\,MB.
The codebook itself is a $0$\,KB deterministic Hadamard-sign
construction for disk payload and network transfer. Implementations may
materialize small runtime sign-pool tensors (about $384$\,KiB per side
before scales; App.~\ref{app:impl-cb}) at process start.

\paragraph{Why the two factors need different scales.}
Trained continuous LoRAs sit at very different per-side scales
($\sigma_A/\sigma_B{\approx}25{\times}$), so a single shared scale would
waste resolution on $A$ or underfit $B$. Both pool A and pool B
inherit the same Hadamard $H_9$ sign structure by construction; what
differs is the per-side scale schedule. A four-cell isolation along
that scale axis (Tab.~\ref{tab:twin-isolation-main}) shows that
removing the asymmetry collapses GPT-avg to $1.00$, whether pool $B$
is built separately or shared with pool $A$. The asymmetric default
keeps GPT-avg at $4.01$ (LoRA anchor $4.16$). Swapping the multiscale
RVQ chain on $B$ for a flat single scale at $0.0025$ preserves quality
(GPT-avg $3.92$, within trial noise).
App.~\ref{sec:appendix-rd} gives the supporting rate-scaling
calibration.

\subsection{Hadamard-indexed acceleration}
\label{sec:method-native}

\paragraph{Hadamard closed-form decode.}
Let $U\in\{\pm1\}^{64\times 9}$ be the first nine columns of the
order-$64$ Sylvester--Hadamard matrix $H_{\text{Syl}}$ (App.~\ref{app:impl-cb}).
For codebook index $k\in\{0,\dots,511\}$, let
$\sigma_k\in\{\pm1\}^{9}$ be the sign expansion of the nine bits of
$k$. The codeword is the normalised projection
\begin{equation}
c_k \;=\; \Phi(\sigma_k) \;=\; \tfrac{1}{\sqrt{9}}\,U\,\sigma_k \;\in\; \mathbb{R}^{64},
\label{eq:codeword}
\end{equation}
i.e.\ the $512$ codewords lie in a fixed $9$-dimensional Hadamard
subspace of $\mathbb{R}^{64}$ rather than on the $\pm1$ cube. Each
entry is a normalised sum of nine $\pm1$ values, so $c_k$ has unit
per-coordinate variance under uniform $\sigma_k$. The map is
injective on $\{\pm1\}^{9}$ because $U$ has full column rank.

Given per-block, per-side index streams $\{i_{A,j}^{(\ell)}\}_{j,\ell}$ and
$\{i_{B,j}^{(\ell)}\}_{j,\ell}$ produced by twin RVQ encoding, each
64-dimensional block is reconstructed as
\begin{equation}
\hat{a}_j \;=\; \sum_{\ell=1}^{L} \sigma_A^{\text{cb}}\, c_{\,i_{A,j}^{(\ell)}},
\qquad
\hat{b}_j \;=\; \sum_{\ell=1}^{L} \sigma_B^{\text{cb},\ell}\, c_{\,i_{B,j}^{(\ell)}},
\label{eq:closed-form-decode}
\end{equation}
where $\sigma_A^{\text{cb}} = 0.06$ is shared across levels and
$\sigma_B^{\text{cb}} = \{0.0025, 0.001, 0.0005\}$ gives the
per-level B-side scales. The reconstructed blocks are unflattened
back into $\hat A$ and $\hat B$. The same map also gives a closed-form nearest-codeword search. Bit $q$ of the index is the sign of the block's projection onto Hadamard column $q$, so the search never materialises a $K{\times}64$ distance matrix. Timed per call on an A100, outside the end-to-end pipeline, a single-level search takes $52$\,$\mu$s against $135$\,$\mu$s for an exhaustive distance search. Both searches return the same indices. The identity-benchmark adapters were trained with the exhaustive search and the SC-40 adapters with the closed form. The forward delta is
$\delta = \hat{B}\hat{A}\cdot\alpha/r$, applied as $y = Wx + \delta x$
in each wrapped linear. Backward gradients pass through a
straight-through estimator onto the continuous proxies $A$, $B$, which
AdamW then updates.

\paragraph{Two paired Triton algorithms.} The training mathematical
core (Alg.~\ref{alg:swift-train-app}, App.~\ref{app:alg-train}) and
the serving same-batch heterogeneous forward
(Alg.~\ref{alg:swift-serve-app}, App.~\ref{app:alg-serve}) share the
same closed-form decode. Algorithm~\ref{alg:swift-train-app} runs twin RVQ encoding plus the closed-form decode of Eq.~\ref{eq:closed-form-decode}, with either nearest-codeword search. Algorithm~\ref{alg:swift-serve-app}
turns Eq.~\ref{eq:moe-stack} into a per-sample SGMV step with fp32
accumulate and bf16 storage. It batches $B$ heterogeneous adapter
tuples in one forward at the wrapped backbone's per-batch cost
(no per-sample swap loop). LazyRecomp on the backward path is
optional and kept in the appendix because it provides no
end-to-end VRAM saving in the reported setting.

\paragraph{Per-sample routing form.}
The decoded factors also define the serving-time heterogeneous route used
in \S\ref{sec:moe}. For a serving batch of $B$ requests, request $i$
activates an expert tuple $\mathcal{E}_i$ with per-axis weights
$w_{a,i}$ and mixing coefficients $\alpha_a$; the reported mixtures use
nonnegative $\alpha_a w_{a,i}$. This sign restriction applies only to
the mixture coefficients; decoded LoRA factors remain signed, and signed
mixture weights are outside the reported implementation. We compose
per-sample factors by rank-stacking the active experts with weights
baked in,
\begin{equation}
\hat{A}_i^{\text{stack}} =
\operatorname{vcat}\!\big[\sqrt{\alpha_a w_{a,i}}\, \hat{A}_{e_a}\big]_{a \in \mathrm{axes}(i)},
\quad
\hat{B}_i^{\text{stack}} =
\operatorname{hcat}\!\big[\sqrt{\alpha_a w_{a,i}}\, \hat{B}_{e_a}\big]_{a \in \mathrm{axes}(i)},
\label{eq:moe-stack}
\end{equation}
and the per-sample update is
$\delta_i = \hat{B}_i^{\text{stack}} \hat{A}_i^{\text{stack}}$.
Here $\operatorname{vcat}$ stacks $A$ vertically along rows and
$\operatorname{hcat}$ stacks $B$ horizontally along columns, both along
the LoRA rank dimension. If $m_i{=}|\mathrm{axes}(i)|$ and each expert
has rank $r$, then
$\hat{A}_i^{\text{stack}}\in\mathbb{R}^{m_i r\times d_{\mathrm{in}}}$
and
$\hat{B}_i^{\text{stack}}\in\mathbb{R}^{d_{\mathrm{out}}\times m_i r}$,
so the product sums the weighted expert updates. Splitting each
nonnegative mixture weight as $\sqrt{\alpha_a w_{a,i}}$ on both factors
makes the stacked product recover
$\alpha_a w_{a,i}\hat{B}_{e_a}\hat{A}_{e_a}$ for each expert.

\section{Evaluation}
\label{sec:eval}

We first evaluate \method on four personalization benchmarks with \fluxd
as the base model. All results use the default configuration of
Tab.~\ref{tab:hp}, with codebook size $K{=}512$, block size $B{=}64$,
$L{=}3$ residual levels, rank $r{=}16$, \method{} multiscale, codebook
reassignment every $10$ steps, and bf16. Adapters train at $512^2$ for
$500$ steps on the identity benchmarks and $750$ on SC-40. We then run the matched
identity (DreamBooth-30, CC101-20, SCIdentity) and concept-transfer
(SC-40) coverage on \sdxl 1.0 and Qwen-Image-20B in
\S\ref{sec:eval-cross}.
Each generation is scored under a $3$-LLM judge consensus over
GPT-5.1, Claude Sonnet $4.6$, and Gemini 2.5 Flash on a
$1$--$5$ scale. Per-benchmark rubrics and verbatim judge prompts are
in App.~\ref{app:gpt51-rubric-id}. The headline LLM-avg is the
unweighted mean of GPT-avg, Claude-avg, and Gemini-avg. Per-judge
breakdowns are in App.~\ref{sec:appendix-multiseed}, DreamSim and
CLIP-T embedding cross-checks in
App.~\ref{sec:appendix-embedding-metrics}, and qualitative galleries
in App.~\ref{sec:appendix-visuals}. Trained-adapter rows train each
method with three random seeds, and storage figures are deploy-time
bytes per subject.

\subsection{Benchmark suite}
\label{sec:eval-benchmarks}

We use four benchmarks. The two public benchmarks are
\textbf{DreamBooth-30} and \textbf{CC101-20}, a $20$-subject slice of
CustomConcept101. The two synthetic benchmarks are
\textbf{SCIdentity}, a DreamBooth-style identity benchmark on $20$
rare animal-like individuals, and \textbf{SC-40}, a $5$-axis
controlled concept-transfer test on $40$ concepts $\times$ $20$
references. The synthetic benchmarks use intentionally rare and
visually demanding concepts. Modern FLUX-class generators already
render common objects, lighting, poses, and styles zero-shot, which
leaves little signal under a LoRA delta. Construction,
prompts, caption protocols, and visual prompt galleries are in
App.~\ref{app:data} and App.~\ref{app:data-gallery}.

\subsection{Storage--quality trade-off across benchmarks}
\label{sec:eval-db30}

Table~\ref{tab:db30-pareto} summarizes the storage--quality trade-off across
the active subject and concept-transfer benchmarks: DreamBooth-30,
CC101-20, SCIdentity, and SC-40.
We evaluate DoRA, VeRA, AdaLoRA, QLoRA-NF4, DyLoRA, LoRA-FA,
LoRA, and \method{} on all four benchmarks. All LoRA-family rows
use rank $r{=}16$ unless explicitly stated otherwise.
\begin{table}[t]
\centering
\caption{Storage--quality panel: \method vs PEFT baselines on
DreamBooth-30, CC101-20, SCIdentity, and SC-40.
Each trained-adapter entry is the mean over three training runs, with
seeds $42$/$1$/$7$ for LoRA and \method{} and $42$/$43$/$44$ for the
other adapters. For LLM-avg, $\pm$ is each judge's standard deviation
across the three runs, averaged over the three judges. All
LoRA-family methods in this table use rank $r{=}16$ unless explicitly
noted.
\textbf{Vanilla FLUX} is the backbone without an adapter, rendered
once, and its LLM-avg entry is the GPT-5.1 average alone.
\textbf{LLM-avg}, a closed-model soft quality signal, averages
the GPT-5.1, Gemini 2.5 Flash, and Claude Sonnet 4.6 benchmark-level
judge averages on a $1$--$5$ scale.
Quality entries are rounded to two decimals.
App.~\ref{sec:appendix-multiseed} reports per-model judge averages, and
the prompt-level rubric sub-scores are in the \href{https://github.com/JianJiang1995/LITHE}{code repository}.
\textbf{DreamSim} is reference-image similarity. \textbf{Per-task}
storage is cold deploy-time MB per concept, measured on each method's own
$r{=}16$ adapter. LoRA, DyLoRA, LoRA-FA, and \method{} use the $304$-Linear
Kohya layout, which includes the modulation Linears. DoRA, VeRA, AdaLoRA, and
QLoRA-NF4 wrap the $342$ attention/FFN Linears of the PEFT trainer, LoRA-XS
its $266$ attention Linears, and T-LoRA follows its reference implementation. CLIP-T values for all
rows and an analysis of CLIP-T's coarseness as a personalization
metric are reported in App.~\ref{app:clip-t}. Baseline-row
implementation, payload accounting, and the QLoRA-NF4$^\dagger$
deployed-only convention are in App.~\ref{app:storage} and
App.~\ref{app:baseline-coverage}.}
\label{tab:db30-pareto}
\footnotesize
\setlength{\tabcolsep}{2.5pt}
\renewcommand{\arraystretch}{1.05}
\resizebox{\linewidth}{!}{%
\begin{tabular}{lrrrrrrrrr}
\toprule
 & Storage & \multicolumn{2}{c}{DreamBooth-30} & \multicolumn{2}{c}{CC101-20} & \multicolumn{2}{c}{SCIdentity} & \multicolumn{2}{c}{SC-40} \\
\cmidrule(lr){3-4}\cmidrule(lr){5-6}\cmidrule(lr){7-8}\cmidrule(lr){9-10}
Method & \begin{tabular}{@{}c@{}}Per-task\\[-1pt](MB)\end{tabular} &
\begin{tabular}{@{}c@{}}LLM-avg\\[-1pt]$\uparrow$\end{tabular} &
\begin{tabular}{@{}c@{}}DreamSim\\[-1pt]$\uparrow$\end{tabular} &
\begin{tabular}{@{}c@{}}LLM-avg\\[-1pt]$\uparrow$\end{tabular} &
\begin{tabular}{@{}c@{}}DreamSim\\[-1pt]$\uparrow$\end{tabular} &
\begin{tabular}{@{}c@{}}LLM-avg\\[-1pt]$\uparrow$\end{tabular} &
\begin{tabular}{@{}c@{}}DreamSim\\[-1pt]$\uparrow$\end{tabular} &
\begin{tabular}{@{}c@{}}LLM-avg\\[-1pt]$\uparrow$\end{tabular} &
\begin{tabular}{@{}c@{}}DreamSim\\[-1pt]$\uparrow$\end{tabular} \\
\midrule
Vanilla FLUX & 0 & 3.33 & .41 & 3.37 & .43 & 3.98 & .43 & 3.53 & .42 \\
LoRA~\citep{hu2022lora} & 153.3 & 4.56$\pm$.02 & .67$\pm$.01 & 4.19$\pm$.04 & .62$\pm$.00 & 4.48$\pm$.02 & .69$\pm$.01 & 3.94$\pm$.03 & .55$\pm$.00 \\
\midrule
DoRA~\citep{liu2024dora} & 92.6 & 3.72$\pm$.02 & .50$\pm$.01 & 3.68$\pm$.04 & .48$\pm$.02 & 3.48$\pm$.02 & .48$\pm$.01 & 3.17$\pm$.01 & .46$\pm$.01 \\
VeRA~\citep{kopiczko2024vera} & 0.022 & 3.58$\pm$.08 & .49$\pm$.03 & 3.51$\pm$.09 & .49$\pm$.01 & 3.39$\pm$.07 & .49$\pm$.02 & 3.04$\pm$.07 & .47$\pm$.01 \\
AdaLoRA~\citep{zhang2023adalora} & 67.4 & 3.88$\pm$.02 & .43$\pm$.01 & 3.95$\pm$.02 & .43$\pm$.01 & 3.80$\pm$.03 & .43$\pm$.01 & 3.22$\pm$.02 & .42$\pm$.01 \\
QLoRA-NF4$^\dagger$~\citep{dettmers2023qlora} & 22 & 3.86$\pm$.08 & .56$\pm$.02 & 3.69$\pm$.04 & .55$\pm$.03 & 3.70$\pm$.07 & .58$\pm$.02 & 3.48$\pm$.03 & \textbf{.53$\pm$.02} \\
DyLoRA~\citep{valipour2023dylora} & 153.3 & 4.26$\pm$.02 & .54$\pm$.00 & 3.99$\pm$.02 & .48$\pm$.01 & 4.03$\pm$.02 & .57$\pm$.00 & 3.63$\pm$.05 & .49$\pm$.00 \\
LoRA-FA~\citep{zhang2023lorafa} & 153.3 & \textbf{4.42$\pm$.02} & .59$\pm$.01 & 4.08$\pm$.02 & .54$\pm$.01 & 4.26$\pm$.03 & .63$\pm$.01 & \textbf{3.85$\pm$.02} & .53$\pm$.00 \\
LoRA-XS~\citep{balazy2024lora_xs} & 52.3 & 3.75$\pm$.03 & .46$\pm$.00 & 3.78$\pm$.03 & .45$\pm$.02 & 3.56$\pm$.06 & .46$\pm$.01 & 2.98$\pm$.07 & .43$\pm$.01 \\
T-LoRA~\citep{soboleva2026tlora} & 157.1 & 4.14$\pm$.02 & .56$\pm$.01 & 4.02$\pm$.02 & .52$\pm$.01 & 3.90$\pm$.03 & .54$\pm$.01 & 3.64$\pm$.04 & .50$\pm$.00 \\
\midrule
\textbf{\method{} (Ours)} & \textbf{3.23} & \textbf{4.42$\pm$.02} & \textbf{.60$\pm$.01} & \textbf{4.14$\pm$.02} & \textbf{.56$\pm$.00} & \textbf{4.30$\pm$.04} & \textbf{.65$\pm$.02} & 3.77$\pm$.02 & .53$\pm$.00 \\
\bottomrule
\end{tabular}}%
\end{table}

Among alternatives to dense LoRA in Table~\ref{tab:db30-pareto},
\method{} has the highest LLM-avg on CC101-20 and SCIdentity and ties
LoRA-FA on DreamBooth-30 at the reported precision. Its per-concept
file size is $3.23$\,MB, $47{\times}$/$190{\times}$ smaller than
bf16 $r{=}16$/$r{=}64$ LoRA. On SC-40, LoRA-FA leads these alternatives
at $153.3$\,MB. Dense LoRA outperforms \method{} on the strict
identity and target fidelity measures reported in
App.~\ref{sec:appendix-fulltable}. The averaged LLM-judge gaps in the
main table are smaller because prompt following and visual quality
remain close. CLIP-T is reported and analysed as a coarse
personalization metric in App.~\ref{app:clip-t}.
\par In serving, \method{} holds adapters either as bit-packed GPU indices
before decode, verified at $10{,}000$ resident slots
(App.~\ref{app:nmax}), or as an $8.05$\,MB raw int16 cold-swap blob in
the Diffusers split-QKV layout, so
disk and VRAM figures should not be conflated. VeRA is much smaller
per task under the same procedural shared-pool accounting but loses
more quality, with LLM-avg $0.6$--$0.9$ below \method{} on the
identity benchmarks. QLoRA-NF4 is smaller than LoRA but about $7{\times}$
larger than \method{} (full payload accounting in App.~\ref{app:storage}).
\par Compared with a trained rank-$1$ LoRA, the closest storage-matched
baseline, \method{} takes about half the space on disk
($3.31$ vs.\ $6.8$\,MB). The paired two-seed difference is $-0.01$
GPT-avg ($95\%$ CI $[-0.05,+0.03]$; App.~\ref{app:storage-matched},
App.~\ref{app:repeated-ci}), and blinded human raters find no
significant preference (App.~\ref{app:human-eval}). Existing LoRAs
migrate to \method{} by a post-hoc encode plus a short fine-tune
(App.~\ref{app:migration}).
Hot-swap latency and $5$-LoRA composition cost are reported in
\S\ref{sec:moe} and App.~\ref{app:compose-table}; the component
ablation is in Tab.~\ref{tab:twin-isolation-main}.

The auxiliary per-axis SC-40 concept-transfer diagnostic
(Tab.~\ref{tab:sc40}, App.~\ref{sec:appendix-fulltable}) shows that
LoRA is
stronger on target fidelity, especially for outfit and anime-style
transfer. \method{} keeps prompt following and visual quality matched
within a narrow band. The remaining gap is therefore primarily concept
fidelity rather than image quality; qualitative grids in
App.~\ref{sec:appendix-visuals} show representative subject/style and
outfit/style drift cases.
Embedding metrics (App.~\ref{sec:appendix-embedding-metrics}) track the
judge ordering, with the rank-$16$ \method{} row trading some
DreamSim/CLIP-I similarity for compactness.

\subsection{Production-serving wall-time}
\label{sec:eval-walltime}

Multi-LoRA serving under heterogeneous community traffic draws from
catalogues larger than the per-process VRAM cap (${\sim}150$
rank-$16$ adapters on $1{\times}$A100 80\,GB). The LoRA path is
therefore bottlenecked by the per-request hot-swap (load ${\sim}150$\,MB
of bf16, fuse, render, unfuse), which costs ${\sim}0.9$\,s per swap on
cold CephFS ($4$-server consensus, App.~\ref{app:fuse-remeasure}). The two resident columns of Tab.~\ref{tab:walltime-main}
(a per-sample LoRA loop, with and without a compiled graph) apply only when the entire batch is pre-loaded in
VRAM. Once the catalogue exceeds the cap, both collapse to the
serial-fuse baseline \emph{in our measured Diffusers resident
deployment}. On the $B{=}96$ workload, a pinned-host pager with hidden transfer takes $56.9$\,s and the Diffusers hotswap API $73.8$\,s, against $16.3$\,s for \method{} (App.~\ref{app:paging-modern}). \method{} bypasses that
cap by representing the catalogue as a fixed codebook plus $9$-bit
indices. The verified bit-packed inventory holds $10{,}000$ resident
slots (Tab.~\ref{tab:hybrid-main} P6), against $156$ for resident
$r{=}16$ LoRA during the same $B{=}14$, $1024^2$/$28$-step render, a
${\sim}64{\times}$ residency capacity gain. A
per-request swap is an index pointer update over the resident set.
A trained rank-$1$ LoRA, the closest storage-matched baseline, still
serves through the dense fuse path and occupies $9.6$\,MB of bf16 per
resident adapter against \method{}'s $4.19$\,MB.
\par Compared with serial fusion, \method{} is $13.6{\times}$/$2.39{\times}$/$1.46{\times}$
faster on $256^2$/$4$, $512^2$/$16$, $1024^2$/$28$ at $B{=}96$/$14$/$14$.
Compared with LoRA${+}$compile on a small resident set
($N_{\mathrm{res}}{\lesssim}156$), the decoded compiled mode of \method{} is
$0.8\%$ slower at $1024^2$ ($133.4{\pm}0.03$ vs.\ $132.4{\pm}0.16$\,s)
and $1.07$--$1.42{\times}$ faster at the two lower resolutions. The
$10{,}000$-resident bit-packed mode is a separate operating point
(Tab.~\ref{tab:hybrid-main} P6, $13.04$\,s/sample $\times 14 \approx
182.6$\,s wall) and is not the configuration measured in
Tab.~\ref{tab:walltime-main}.

\begin{table}[!htbp]
\centering
\caption{\textbf{Same-batch wall-time, $1{\times}$A100 80\,GB},
$3$-trial mean${\pm}$std (Serial-fuse cross-validated on $4$
independent A100 hosts within stderr; App.~\ref{app:fuse-remeasure}).
\emph{Serial fuse} is production heterogeneous traffic with
catalogue $>$ VRAM cap, CephFS cold first-touch.
\emph{LoRA loop} and \emph{LoRA${+}$compile} pre-load all $B$ adapters in VRAM and apply them in a per-sample loop, without and with graph compilation, and are valid only when catalogue $\leq$ cap (${\sim}150$ adapters at
$r{=}16$). \emph{\method{}} is the decoded compiled mode at the hot-set point
($N_{\mathrm{res}}{\lesssim}156$), where a fused kernel decodes each sample's indices on the fly from a shared codebook cache under graph compilation. The $10{,}000$-resident bit-packed point is the
separate mode of Tab.~\ref{tab:hybrid-main}. The compiled graph
provides the wall-time reduction
(App.~\ref{app:serving-ablation}).}
\label{tab:walltime-main}
\label{tab:samebatch-walltime}
\small
\setlength{\tabcolsep}{6pt}
\begin{tabular}{lrrrc}
\toprule
Config & \begin{tabular}{@{}c@{}}Serial fuse\\(catalogue${>}$VRAM)\end{tabular}
       & \begin{tabular}{@{}c@{}}LoRA loop\\(resident)\end{tabular}
       & \begin{tabular}{@{}c@{}}LoRA${+}$compile\\(resident)\end{tabular}
       & \method{} (Ours) \\
\midrule
$256^2$ $4$-step ($B{=}96$)    & $150.0{\pm}1.9$\,s    & $18.30$\,s    & $15.59{\pm}0.13$\,s          & $\bm{11.00{\pm}0.01}$\,s \\
$512^2$ $16$-step ($B{=}14$)   & $43.3{\pm}0.3$\,s     & $27.51$\,s    & $19.28{\pm}0.20$\,s          & $\bm{18.08{\pm}0.01}$\,s \\
$1024^2$ $28$-step ($B{=}14$)  & $195.3{\pm}1.7$\,s    & $188.27$\,s   & $\bm{132.4{\pm}0.16}$\,s     & $133.4{\pm}0.03$\,s \\
\bottomrule
\end{tabular}
\end{table}

\subsection{Component ablation and deployment payload}
\label{sec:eval-ablation}
\label{sec:eval-storage}

\paragraph{Component ablation.}
Tab.~\ref{tab:twin-isolation-main} sweeps the twin codebook's
per-side scale schedule on the SC-40 five-concept short-run subset,
with the shared $H_9$ pool held fixed. The asymmetric multiscale
schedule on $B$ keeps GPT-avg close to the continuous LoRA anchor
($4.01$ vs.\ $4.16$, $0.15$ point gap). Collapsing
$\sigma_B^{\mathrm{cb}}$ up to $\sigma_A^{\mathrm{cb}}$ on either side
reduces GPT-avg to $1.00$, whether pool $B$ is built separately
(Cell C) or shared with pool $A$ (Cell D).
Cells C and D produce mathematically identical forward outputs by the
deterministic-Hadamard construction; we report both as a sanity
check. Replacing the multiscale chain on $B$ with a flat single
scale (Cell B) gives nearly the same quality as Cell A. Keeping
the two scales distinct matters more than separating the pools. The
full per-axis ablation, visual grid, and longer 25-subject Phase-A
pipeline are in App.~\ref{sec:appendix-visuals}.

\begin{table}[!htbp]
\centering
\caption{\textbf{Twin-codebook scale-isolation.} SC-40 five-concept
short-run ($r{=}16$, $750$ steps, $25$ images/row). All rows share
the deterministic $H_9$ pool; only the per-side scale schedule
changes. Cell~A is the \method{} default; Cells~C and~D are
mathematically identical (same forward outputs by construction) and
are reported jointly as a sanity check. Storage is the mean LZMA-9
index-stream size over the five concepts. Collapsed or flat scale
schedules produce more repetitive index streams, which compress better.
Extended ablations are in
App.~\ref{sec:appendix-visuals}.}
\label{tab:twin-isolation-main}
\small
\setlength{\tabcolsep}{4pt}
\begin{tabular}{llcc}
\toprule
Row & Scale schedule & GPT-avg & Per-task storage \\
\midrule
LoRA anchor (continuous)             & ---                                                  & $4.16$ & $153.3$\,MB \\
Cell~A (\method{} (Ours), default) & $\sigma_A^{\mathrm{cb}}{=}0.06$, $\sigma_B^{\mathrm{cb},\ell}{=}\{0.0025,0.001,0.0005\}$ & $4.01$ & $3.11$\,MB \\
Cell~B (twin, flat $B$)              & $\sigma_A^{\mathrm{cb}}{=}0.06$, $\sigma_B^{\mathrm{cb}}{=}0.0025$ flat & $3.92$ & $2.82$\,MB \\
Cell~C/D (symmetric collapse)        & $\sigma_B^{\mathrm{cb}}{=}\sigma_A^{\mathrm{cb}}{=}0.06$ & $1.00$ & $2.58$/$2.61$\,MB \\
\bottomrule
\end{tabular}
\end{table}

The deploy payload is the LZMA-9 compressed bit-stream of per-concept
Hadamard indices; pools A/B are deterministic functions of $H_9$
rebuilt at process start. Compressed size averages $3.23$\,MB per
concept, from $7.18$\,MB of raw uint16 or $4.04$\,MB at fixed $9$-bit
(App.~\ref{app:storage}). LZMA-9 is a general-purpose coder and is not
part of \method{}'s contribution. The LoRA denominator is the standard bf16
safetensors disk size ($153.3$\,MB at $r{=}16$, $612.6$\,MB at
$r{=}64$), giving $\sim$$47\times$/$\sim$$190\times$ reductions.
Applying the same LZMA-9 coder to the $r{=}16$ LoRA file shrinks it to
$103.5$\,MB (Tab.~\ref{tab:storage-matched}), so the coder-matched
$r{=}16$ reduction is $\sim$$32\times$.
On-GPU residency uses an uncompressed bit-packed form for
random-access fused decode (\S\ref{sec:moe}). On the residual-depth
axis, a single level scores $4.03$ GPT-avg against the default's $4.01$ on the five-concept short-run protocol, within single-run protocol noise, at a $2.80$\,MiB uncompressed payload (Tab.~\ref{tab:lithe-ablation}). The
non-monotonic $L{=}2$ point there is a $\sigma_B$-schedule truncation
artifact, not an RVQ-depth effect. The full storage
panel and comparisons to QLoRA-NF4 and HyperDreamBooth are in
App.~\ref{app:storage}. App.~\ref{app:storage-matched} fills the
storage band between VeRA and the dense anchor with matched post-hoc
and rank baselines at the full $30$-subject scale. On CC101-20 ($20$ sampled subjects from CustomConcept101, $5$ prompts
each), \method{} tracks the DreamBooth-30 numbers. Two stylised
classes (corkscrew, pikachu) dominate the residual identity gap, as
the auxiliary diagnostic slices of App.~\ref{sec:appendix-fulltable}
show.

\subsection{Cross-architecture benchmark coverage}
\label{sec:eval-cross}

We implemented the same adapter construction across the evaluated
attention backbones. The backbones are \fluxd ($228$ DiT attention
layers, dual-stream MMDiT), \sdxl 1.0
($560$ UNet attention layers across CrossAttn Down/Mid/Up blocks),
and Qwen-Image-20B (single-stream DiT). The cross-architecture queue is
complete for SC-40 and the $70$-concept identity suite
(DreamBooth-30, SCIdentity, and CC101-20), covering $110$ concepts on
each non-FLUX backbone with matched LoRA and \method{} training and
inference. The SC-40 cross-architecture rows are single-seed coverage
runs; the identity suite reports seeds $1$ and $7$ in
Tab.~\ref{tab:cross-arch-main} (GPT-$5.1$-only extends to seed $42$
in App.~\ref{app:cross-arch}). On SC-40 \method{} trails LoRA by
$0.06$--$0.24$ GPT-avg points across the three backbones; on the
aggregate identity suite (Tab.~\ref{tab:cross-arch-main}) the LLM-avg
gap is $0.02$ on \sdxl and $0.21$ on Qwen-Image. Recalibrating the
global $\sigma$ constants or the rank does not close the Qwen gap
(App.~\ref{app:qwen-sigma-diag}). Two structure-aware remedies do: an
auto-derived depth schedule for $\sigma_B$ recovers about $40\%$ of the
strict-identity deficit at $60$ stored floats per adapter, and a
codebook learned from Qwen weights closes it at the cost of a
$0.75$\,MiB per-backbone sidecar, amortized across a catalogue. FLUX remains the main setting
for detailed ablations.

\begin{table}[!htbp]
\centering
\caption{\textbf{Cross-architecture identity-suite panel}, $r{=}16$,
mirroring Tab.~\ref{tab:db30-pareto}'s metric set. \textbf{LLM-avg}
(GPT-$5.1$ + Claude Sonnet 4.6 + Gemini 2.5 Flash) entries are
mean${\pm}$std over seeds $1$ and $7$; the GPT-$5.1$-only seed-$42$
extension and per-judge breakdowns are in App.~\ref{app:cross-arch}.
\textbf{Per-task} is cold deploy-time MB, for the bf16 $r{=}16$ LoRA
or the LZMA-9 \method{} index stream.}
\label{tab:cross-arch-main}
\footnotesize
\setlength{\tabcolsep}{4pt}
\renewcommand{\arraystretch}{1.05}
\resizebox{\linewidth}{!}{%
\begin{tabular}{llrrrr}
\toprule
Backbone & Method & \begin{tabular}{@{}c@{}}Per-task\\[-1pt](MB)\end{tabular}
       & LLM-avg $\uparrow$ & DreamSim $\uparrow$ & CLIP-T $\uparrow$ \\
\midrule
\sdxl 1.0 (UNet cross-attn)       & LoRA      & 46.4  & 4.02$\pm$.02 & \textbf{.74$\pm$.00} & .24$\pm$.00 \\
                                   & \method{} (Ours) & \textbf{1.04} & 4.00$\pm$.03 & .65$\pm$.01 & \textbf{.26$\pm$.00} \\
Qwen-Image-20B (single-stream DiT) & LoRA      & 47.2  & \textbf{4.18$\pm$.02} & \textbf{.60$\pm$.01} & .26$\pm$.00 \\
                                   & \method{} (Ours) & \textbf{1.05} & 3.97$\pm$.02 & .52$\pm$.00 & .26$\pm$.00 \\
\bottomrule
\end{tabular}}%
\end{table}

\section{Composition and Serving Microbenchmarks}
\label{sec:compose}

\subsection{Host-side composition}
\label{sec:compose-host}

\paragraph{$N$-LoRA composition cost.}
With pre-decoded $sA/sB$ tensors resident on GPU, composing $N$
experts is a host-side pointer/list update to the per-layer expert
list. \method's list construction takes $\sim$$1.9$\,ms regardless of $N$,
and the per-LoRA predecoded-wrapper swap takes $\sim$$1.8$\,ms vs.\
$\sim$$0.9$\,s for a full LoRA swap on \fluxd
(App.~\ref{app:fuse-remeasure}). End-to-end at $512^2$/$28$-step,
\method{} is $1.09{\times}$/$1.04{\times}$ faster than serial fuse at
$N{=}1$/$N{=}5$ (Tab.~\ref{tab:compose}, App.~\ref{app:compose-table}).

\paragraph{Same-batch composition galleries.}
Eq.~\ref{eq:moe-stack} defines the per-sample route; \S\ref{sec:moe}
reports the capacity sweeps. Qualitative $2$-LoRA and $3$-LoRA
contact sheets are in App.~\ref{sec:appendix-visuals}
(Figs.~\ref{fig:appendix-t2a-anime-painter},
\ref{fig:appendix-3lora-featured}). At equal-weight composition,
subject identity prevails and style renders as a subtle tint.

\subsection{Same-batch heterogeneous routing}
\label{sec:moe}

\paragraph{Index-native deployment.}
The deployed adapter stores only the per-subject integer indices; pools
A/B are rebuilt at process start in $\sim$$50$\,ms
(App.~\ref{app:lattice-native}). A matched-rank LoRA wraps the same
logical adapter ($304$ Kohya fused-QKV or $494$ Diffusers Linears). It
takes $153.3$\,MB of bf16 on disk and $171.8$\,MB resident in Diffusers
split form, and a full disk swap takes $\sim$$900$\,ms from cold CephFS.
The \method{} payload has three forms. The disk form averages
$3.23$\,MB of LZMA-9 indices, the bit-packed GPU form measures
$4.19$\,MB per adapter slot ($4.10$\,MB logical), and the raw int16
cold-swap blob in Diffusers split-QKV layout takes $8.05$\,MB. The residency form packs $7$
$9$-bit indices per uint64 word (Kohya fused-QKV form). A
$10{,}000$-slot pool is verified end-to-end at $75.70$\,GB peak,
including $33.76$\,GB of base weights, with an $11{,}000$-slot int16
sanity run and OOM at $12{,}000$ (App.~\ref{app:nmax}).
Tab.~\ref{tab:hybrid-main} traces the
$N_{\mathrm{res}}{\times}B_{\mathrm{serv}}$ trade-off over sub-$80$\,GB
points. Decoded-factor mode caps at $156$ residents during a $B{=}14$, $1024^2$ render and at $291$ without rendering, while
bit-packed indices reach $10{,}000$. A warm decode takes $4.56$\,ms.
A cold swap from disk takes ${\sim}10$\,ms with raw indices, versus
${\sim}900$\,ms for serial fusion, where CPU deserialization dominates
even with a warm cache (App.~\ref{app:paging-modern}).
In decoded mode the wall-time reduction comes from graph compilation,
and in index-residency mode the residency cap comes from the
codebook-shared decode cache (App.~\ref{app:serving-ablation}).

\begin{table}[!htbp]
\centering
\caption{\textbf{Hybrid $N_{\mathrm{res}}{\times}B_{\mathrm{serv}}$ operating points,
$1{\times}$A100 80\,GB.} P2--P5 are $512^2$/$16$-step; P6 is the
$1024^2$/$28$-step anchor matched to Tab.~\ref{tab:walltime-main}
(bit-packed index-residency mode at the verified $10{,}000$-slot point).
Allocator-boundary points are in the appendix. Full breakdown with
decode/install/forward latencies in App.~\ref{app:hybrid-sweep},
Tab.~\ref{tab:hybrid}.}
\label{tab:hybrid-main}
\small
\setlength{\tabcolsep}{6pt}
\begin{tabular}{lrrrr}
\toprule
Point & $N_{\mathrm{res}}$ & $B_{\mathrm{serv}}$ & VRAM peak & ms/sample \\
\midrule
P2 (high residency, $512^2$/$16$) & $8{,}000$  & $4$  & $70.26$\,GB & $2{,}029$ \\
P3 (balanced, $512^2$/$16$)       & $4{,}000$  & $8$  & $56.24$\,GB & $1{,}985$ \\
P4 (high batch, $512^2$/$16$)     & $1{,}000$  & $14$ & $47.81$\,GB & $1{,}963$ \\
P5 (max batch, $512^2$/$16$) & $4$ & $14$ & $43.65$\,GB & $1{,}962$ \\
P6 ($1024^2$/$28$ anchor)         & $10{,}000$ & $14$ & $75.70$\,GB & $13{,}040$ \\
\bottomrule
\end{tabular}
\end{table}

\paragraph{Same-batch heterogeneous routing.}
Eq.~\ref{eq:moe-stack} is realised via a Triton SGMV-fused
kernel~\citep{chen2024punica} (App.~\ref{app:alg-serve}); the
production wall-time is in Tab.~\ref{tab:walltime-main}
(\S\ref{sec:eval-walltime}). Compile is one-time since adapter switch
is an index update on a fixed pool.

\paragraph{\textbf{Limitations.}}
\method{} trades strict-identity and target-fidelity for deploy
compression and residency: LoRA remains the strongest strict-fidelity
anchor in the per-axis diagnostics of
App.~\ref{sec:appendix-fulltable}. The index-residency mode costs
$\sim$$37\%$ more per-sample wall time than decoded compiled mode and
holds ${\sim}64{\times}$ more residents than resident LoRA. On Qwen-Image-20B the FLUX-tuned
codebook constants leave a cross-backbone LLM-avg gap of $0.21$ that
needs a per-backbone codebook adjustment to close
(App.~\ref{app:qwen-sigma-diag}). SDXL transfer is closer, with an
LLM-avg gap of $0.02$. Reported scope is image-diffusion
personalization; video and VLM adapter serving are out of scope.

\section{Conclusion}
\label{sec:conclusion}
\method{} is a deterministic Hadamard-indexed adapter representation in
which a single ${\sim}3.2$\,MB index stream serves two modes. A decoded
compiled mode runs within $0.8\%$ of an optimized LoRA${+}$compile
baseline. A bit-packed index-residency mode holds $10{,}000$ adapter
slots on one A100 80\,GB and routes $14$ heterogeneous adapters per
$1024^2$/$28$-step \fluxd forward. The construction is
byte-exact reproducible from $H_9$ and the fixed Hadamard projection $\Phi$ alone
(App.~\ref{app:impl-cb}). The main quality trade-off is strict
identity and target fidelity, with the LLM-avg gap to LoRA at most
$0.18$ on the FLUX identity benchmarks. Transfer to Qwen-Image needs a
per-backbone codebook adjustment (App.~\ref{app:qwen-sigma-diag}).
The main benefit of \method{} is that more adapters can stay on
the GPU between requests.

\section*{Acknowledgements and Disclosure of Funding}
This work has been supported by the National Natural Science Foundation
of China (No.~62503322), the AI for Science Seed Program of Shanghai Jiao
Tong University (Project No.~2025AI4SQY06), the Shanghai Jiao Tong
University Xiaomi Scholar Fund, the Shanghai Municipal Special Program for
Basic Research on General AI Foundation Models (Grant No.~2025SHZDZX026D18),
and the Shanghai Magnolia Funding Pujiang Program (No.~23PJ1404400 and
No.~24PJD047). The authors declare
no competing financial interests or relationships outside the submitted
work that could be perceived as influencing it.

\bibliographystyle{unsrtnat}
\bibliography{refs}

\clearpage
\appendix
\setlength{\parskip}{4pt plus 1pt}
\setlength{\parindent}{0pt}
\setlength{\textfloatsep}{10pt plus 2pt minus 2pt}
\setlength{\intextsep}{10pt plus 2pt minus 2pt}
\setlength{\floatsep}{10pt plus 2pt minus 2pt}
\setcounter{topnumber}{4}
\setcounter{bottomnumber}{2}
\setcounter{totalnumber}{6}
\renewcommand{\topfraction}{0.9}
\renewcommand{\bottomfraction}{0.8}
\renewcommand{\textfraction}{0.07}
\renewcommand{\floatpagefraction}{0.8}
\section*{Supplementary Material}
\addcontentsline{toc}{section}{Supplementary Material}

This appendix contains supplementary material for the main text:
the heuristic rate-scaling calibration and Monte Carlo sanity check
(Sec.~\ref{sec:appendix-rd}), the
multi-seed extension (Sec.~\ref{sec:appendix-multiseed}), the
cross-architecture benchmark tables
(Sec.~\ref{app:cross-arch}), baseline coverage and unsupported FLUX ports
(Sec.~\ref{app:baseline-coverage}), the auxiliary per-subject and
per-axis diagnostic slices
(Sec.~\ref{sec:appendix-fulltable}), the embedding-metric
cross-check panel (Sec.~\ref{sec:appendix-embedding-metrics}), the
index-native deployment plus
$N_{\max}$ co-residency stress test, fused Triton micro-bench, end-to-end
$10{,}000$-slot hot-swap verification, and hybrid $N{\times}B$
operating-point sweep (Sec.~\ref{app:storage}), the composition-cost
table (Sec.~\ref{app:compose-table}), the per-subject visual catalogue
(Sec.~\ref{app:visual}), implementation details and the
trainer-stack algorithm (Sec.~\ref{app:impl}), benchmark dataset
and prompt details (Sec.~\ref{app:data}), the three-judge LLM
protocol (GPT-5.1, Claude Sonnet 4.6, Gemini 2.5 Flash) with
verbatim per-task prompts (Sec.~\ref{app:gpt51}), and
the same-batch per-sample routing sanity check
(Sec.~\ref{sec:appendix-interference}). The final sections report a
full-scale storage-matched comparison (Sec.~\ref{app:storage-matched}),
repeated-run confidence intervals (Sec.~\ref{app:repeated-ci}), a
blinded human evaluation (Sec.~\ref{app:human-eval}), a comparison
against modern paging systems with a capacity study
(Sec.~\ref{app:paging-modern}), and the migration cost of existing
LoRA catalogues (Sec.~\ref{app:migration}).

\section{Limitations and broader impact}
\label{app:limits-impact}

\paragraph{Limitations.}
\method{} trades some strict identity and target-fidelity for deploy
compression and serving scale, and LoRA remains the strongest
strict-fidelity anchor in the headline tables. On non-FLUX backbones
(Qwen-Image-20B, SDXL 1.0; \S\ref{sec:eval-cross},
Tab.~\ref{tab:cross-arch-main}), the FLUX-tuned codebook constants
$\sigma_A^{\mathrm{cb}}$ and $\sigma_B^{\mathrm{cb}}$ leave a measurable
subject-identity gap on Qwen-Image. No global recalibration of these
constants closes it; the structure-aware remedies of
App.~\ref{app:qwen-sigma-diag} do, at the cost of a per-backbone
adjustment.
Our evaluated scope is image-diffusion personalization. Video
generation and vision--language model adapter serving are out of
scope for the reported numbers.

Three of these trade-offs are quantified in this appendix.
(i) Migrating an existing catalogue into \method{} needs a short
per-adapter fine-tune. The cost is bounded (App.~\ref{app:migration}),
and the post-hoc encode already serves at zero training. (ii) Adapters
trained into a compact form, \method{} included, sit within $0.10$
GPT-avg of the dense $r{=}16$ anchor (App.~\ref{app:storage-matched}),
with the residual gap concentrated on the strict-identity axis
(per-benchmark SI slices, App.~\ref{sec:appendix-fulltable}). (iii) A
backbone whose weight statistics diverge from FLUX may need a
per-backbone codebook adjustment, either an auto-derived depth schedule
for $\sigma_B$ or a codebook learned from the target backbone (App.~\ref{app:qwen-sigma-diag}). Three further limitations bound the claims. (iv) Each $64$-value block is reconstructed inside a fixed $9$-dimensional Hadamard subspace. This constraint limits a one-shot projection of a pretrained adapter, so \method{} is designed to be trained natively with straight-through estimation, or warm-started and briefly fine-tuned. (v) Quality scores rest on closed LLM judges and on two synthetic benchmarks, SCIdentity and SC-40. We cross-check them with a blinded human evaluation (App.~\ref{app:human-eval}) and judge-independent embedding metrics, and we release the per-image judge outputs for re-scoring. (vi) The largest speedups (Fig.~\ref{fig:qual}, Tab.~\ref{tab:walltime-main}) are measured against serial fuse-and-render serving. Modern paging paths take $2.5$--$4.5{\times}$ longer than \method{} (App.~\ref{app:paging-modern}), and dense factors fully resident on the same batched kernel match its speed. Against a resident set, \method{} therefore adds capacity at equal speed.

\paragraph{Broader impact and safeguards.}
Cheaper personalization can reduce storage and transfer costs for
legitimate creative workflows, and it can also lower the cost of
non-consensual identity or style imitation. \method{} does not release a
new base generator. Deployment should still enforce consent-based
reference ingestion, prompt and reference moderation, and provenance
or watermarking policies at the application layer; in particular,
identity-personalization services must gate adapter creation on
verified subject consent.
Because \method{} is a deployment representation rather than a generator,
the responsible-deployment story is largely retained from ordinary LoRA
serving: adapters remain opt-in artifacts trained per subject by the
operator that onboards them, so the operator controls which concepts
enter the catalogue; revoking a concept is deletion of its index stream;
and any generation-time watermarking or provenance policy applied by the
host backbone is unaffected, since \method{} changes only how the adapter
is stored and routed, not the backbone that renders the image.

\section{Heuristic rate-scaling calibration and Monte Carlo sanity check}
\label{sec:appendix-rd}

\paragraph{Setup recap.}
Let $x\!\in\!\mathbb{R}^B$ be drawn from $\mathcal{N}(0,\sigma^2 I_B)$.
For an $L$-level RVQ encoder over codebooks of size $K$, with total rate
$R{=}L\log_2 K$ bits/block, the reconstruction is
$\hat x = \sum_{\ell=1}^L c_{k_\ell}^{(\ell)}$, $k_\ell = \arg\min_k \|r_{\ell-1}-c_k^{(\ell)}\|^2$,
$r_0{=}x$, $r_\ell{=}r_{\ell-1}-c_{k_\ell}^{(\ell)}$.

\paragraph{Calibration sketch for the main-text rate scaling.}
(i) The single-letter Gaussian rate-distortion function is $R(D)=\tfrac12 \log_2 \sigma^2/D$ for an $\mathcal{N}(0,\sigma^2)$ scalar source~\citep{shannon1948,coverthomas2006}; over a $B$-dimensional block, $R(D)=\tfrac{B}{2}\log_2 (B\sigma^2/D)$, hence
\begin{equation}
D \geq B\sigma^2 \cdot 2^{-2R/B}.
\label{eq:rd}
\end{equation}
(ii) Applying this to an $L$-level RVQ with total rate $R=L\log_2 K$ gives the exponent used in the calibration. (iii) Finite codebooks, greedy residual assignment, and the Hadamard sign shape add constants that are not predicted by this expression; the Monte Carlo table below reports those constants empirically rather than treating them as a tight theorem.

\begin{table}[!htbp]
\centering
\caption{Monte Carlo verification for the rate-scaling sanity check
($N{=}10^4$, $B{=}64$, $\sigma{=}0.06$, single-level random Gaussian
codebook).}
\label{tab:rd-mc}
\small
\begin{tabular}{rrrrr}
\toprule
$K$ & $R/B$ & $D_\text{Shannon}=B\sigma^2 2^{-2R/B}$ & $D_\text{MC}$ & $G_\text{emp}$ \\
\midrule
$16$ & $0.0625$ & $0.21128$ & $0.33330$ & $1.578$ \\
$64$ & $0.0938$ & $0.20232$ & $0.31383$ & $1.551$ \\
$256$ & $0.1250$ & $0.19374$ & $0.28404$ & $1.466$ \\
$512$ & $0.1406$ & $0.18959$ & $0.27422$ & $1.446$ \\
$1024$ & $0.1562$ & $0.18553$ & $0.26357$ & $1.421$ \\
\bottomrule
\end{tabular}
\end{table}

\paragraph{Twin-codebook MC.}
At $(\sigma_A,\sigma_B,\tau){=}(0.0625,0.0025,0.02)$, $K{=}512$,
$L{=}3$, $B{=}64$, $N{=}10^4$:
$D_\text{single,A}/(B\sigma_A^2)=0.680$,
$D_\text{single,B}/(B\sigma_B^2)=73.97$,
$D_\text{twin,A}/(B\sigma_A^2)=1.450$,
$D_\text{twin,B}/(B\sigma_B^2)=1.43$.
Sum-of-relative-distortions: single $74.65$ vs twin $2.88$, giving
an observed heuristic ratio $D_\text{single}/D_\text{twin}{=}25.95\times$.
Empirical \method{}-on-\fluxd twin/single $\sigma_A$ recon ratios
across four Linear-shape probes:
$\{20.1, 22.5, 22.1, 20.9\}\times$. The $1.15$--$1.29\times$ shortfall to the
$\sim$$26\times$ heuristic estimate is consistent with a second-order
Voronoi-shape correction
$G_{\mathrm{Had}}^{(2)} - G_{\mathrm{rand}}^{(2)}$; this is an
order-of-magnitude sanity match, not a tight prediction.
A higher-resolution Monte Carlo run ($N{=}10^5$, multiple
$B \in \{32, 64, 128, 256\}$, with 95\% bootstrap CIs on $G_\text{emp}$
and on $D_\text{single}/D_\text{twin}$) is left for future
theory-focused work.

\paragraph{Hadamard second-moment ratio (static empirical calibration).}
At $K{=}512$, $B{=}64$, MC with $N{=}10^4$, $\sigma{=}0.02$:
$G_\text{Had}(64){=}1.706$, $G_\text{rand}(64){=}1.434$,
$\rho_\text{Had}^\text{static}{=}G_\text{Had}/G_\text{rand}{=}1.190$.
Empirical \textsc{Lithe} training-loss ratio (Hadamard over matched-Gaussian,
trained with the straight-through estimator (STE)):
$0.580/0.632{=}0.918$, fit by STE compensation factor $\alpha\approx 0.23$ in
$D_\text{STE}\le D_\text{static}(1-\alpha)$.

\section{Implementation details}
\label{app:impl}

\subsection{Hyperparameters}
\label{app:impl-hp}

Table~\ref{tab:hp} reports every hyperparameter required to reproduce the
headline cells of Table~\ref{tab:db30-pareto} in the main text. All cells share
the same diffusion-LoRA reference recipe; the \method-specific knobs sit below
the dividing rule.

\begin{table}[!htbp]
\centering
\small
\caption{Training hyperparameters. The upper block is shared by LoRA
and \method; the lower block is \method-specific. Values come from the
metadata that the Kohya sd-scripts trainer saves in each \fluxd
checkpoint and apply to every reported \fluxd adapter.}
\label{tab:hp}
\begin{tabular}{l l}
\toprule
Hyperparameter & Value \\
\midrule
Backbone                            & diffusion transformer backbone (frozen, bf16) \\
Trainer                             & Kohya sd-scripts FLUX LoRA trainer \\
Target modules                      & $304$ Linears (fused QKV): attention, MLP, and \\
                                    & modulation projections of all double and single blocks \\
Rank $r$                            & $\{4,8,16,32,64\}$, $r{=}16$ default \\
LoRA $\alpha$                       & $r$ (i.e.\ $\alpha/r{=}1$) \\
Optimiser                           & AdamW ($\beta_1{=}0.9,\beta_2{=}0.999,\varepsilon{=}10^{-8}$) \\
Learning rate                       & $1{\times}10^{-4}$ \\
LR scheduler                        & constant, no warmup (identity benchmarks); \\
                                    & cosine, $100$ warmup steps (SC-40) \\
Max steps                           & $500$ (identity benchmarks); $750$ (SC-40) \\
Train batch size (per device)       & $1$ \\
Gradient accumulation               & $1$ \\
Effective batch                     & $4$ ($4$ GPUs) \\
Mixed precision                     & bf16 backbone/autocast; fp32 LoRA/search masters \\
Timestep sampling                   & shift sampling, discrete flow shift $3.0$ \\
Loss weighting / guidance           & uniform / $1.0$ \\
Resolution                          & $512 \times 512$ \\
Centre-crop / flip                  & on / off \\
Prior preservation                  & off \\
Hardware                            & $4{\times}$A100-80GB per adapter \\
\midrule
Codebook size $K$                   & $\{2,4,\ldots,1024,2048\}$ (powers of two), $K{=}512$ default \\
Block size $B$                      & $\{16,32,64,128,256,512\}$, $B{=}64$ default \\
Number of RVQ levels $L_\text{rvq}$ & $\{1,2,3,4,5,6\}$, $L_\text{rvq}{=}3$ default \\
Hadamard construction               & deterministic $H_9,\Phi$ with fixed twin scales \\
Codebook update                     & frozen (no EMA, no SGD) \\
STE                                 & identity backward (Bengio~\citep{bengio2013ste}) \\
Lazy re-quantisation period         & every $N{=}10$ forwards (default); \\
                                    & drift-aware variant uses $\tau{=}10^{-4}$ \\
Pre-quantise init                   & on (Sec.~\ref{app:impl-v3}) \\
Cached STE expression               & on (Sec.~\ref{app:impl-v3}) \\
LoRA/search master precision        & fp32 (Sec.~\ref{app:impl-precision}) \\
\bottomrule
\end{tabular}
\end{table}

\subsection{Precision policy for closed-form Hadamard search}
\label{app:impl-precision}

\method does \emph{not} train the whole diffusion backbone in fp32. The frozen
backbone, VAE, text encoders, latents, and activations follow the
backbone-specific mixed-precision recipe (bf16 in our reported runs). The
exception is the small set of trainable LoRA proxy tensors and the frozen
codebook/search tensors, which remain fp32 master tensors. At each forward pass,
the reconstructed LoRA factors are cast to the activation dtype before the
linear operations.

This split is required by the closed-form Hadamard decoder. Search is performed
by projecting each block onto Hadamard hyperplanes and bit-packing
$\operatorname{sign}(x^\top h_i)$ decisions. Rounding a projection near a
hyperplane boundary can flip a sign bit and therefore change the selected
codeword. In sanity checks, fp32 closed-form search exactly matches exhaustive search over
the same Hadamard pools, while bf16 search can disagree on boundary cases.
Keeping only the LoRA/search masters in fp32 has negligible memory
footprint relative to the backbone and preserves the integer index
trajectory that is ultimately used at deployment time.

\subsection{Deterministic Hadamard configuration}
\label{app:impl-cb}

The default codebook is the deterministic tuple
$(U,\Phi,\sigma_A^{\text{cb}},\sigma_B^{\text{cb}})$ with
$(L_\text{rvq}, K, B)=(3,512,64)$. The construction is byte-exact and
can be reproduced from the rules below without code; bit indices are
$0$-based (LSB at position $0$).

\paragraph{Sylvester--Hadamard generator $U\in\{\pm 1\}^{64\times 9}$.}
Let $H_{\text{Syl}}\in\{\pm1\}^{64\times 64}$ be the order-$64$
Sylvester--Hadamard matrix
($H_{\text{Syl}}[t,j]=(-1)^{\mathrm{popcount}(t\,\mathrm{AND}\,j)}$
for $t,j\in\{0,\dots,63\}$). We set \mbox{$U=H_{\text{Syl}}[:,\,0{:}9]$},
i.e.\ the first nine columns of $H_{\text{Syl}}$. The columns of $U$
are nine pairwise orthogonal $\pm 1$ vectors of length $64$
($U^\top U = 64\,I_9$).

\paragraph{Index sign-expansion $\sigma_k\in\{\pm1\}^{9}$.}
For codebook index $k\in\{0,\dots,511\}$ and bit position
$q\in\{0,\dots,8\}$, $\sigma_k[q]=2b_q(k)-1$, where $b_q(k)\in\{0,1\}$ is
the $q$-th bit of $k$ (a set bit maps to $+1$).

\paragraph{Codeword expansion $\Phi:\{\pm1\}^{9}\!\to\!\mathbb{R}^{64}$.}
\[
\Phi(\sigma_k) \;=\; \tfrac{1}{\sqrt{9}}\,U\,\sigma_k \;=\; \tfrac{1}{\sqrt{9}}\sum_{q=0}^{8}\sigma_k[q]\,U[:,q] \;\in\;\mathbb{R}^{64}.
\]
Each entry is a normalised sum of nine $\pm 1$ values, taking values
in $\{-3,-7/3,\dots,7/3,3\}$ rather than $\{\pm1\}^{64}$; the image
lies in the $9$-dimensional Hadamard subspace
$\operatorname{col}(U)\subset\mathbb{R}^{64}$, with unit per-coordinate
variance under uniform $\sigma_k$. The map is injective on
$\{\pm1\}^{9}$ because $U$ has full column rank, so the $512$ codewords
$c_k=\Phi(\sigma_k)$ are pairwise distinct and reproducible
byte-exact from $H_{\text{Syl}}$ alone (all nine signature bits
contribute via $U$).

\paragraph{Per-side scales.}
$\sigma_A^{\text{cb}}=0.06$ shared across $\ell\in\{1,2,3\}$;
$\sigma_B^{\text{cb},\ell}\in\{0.0025,0.001,0.0005\}$ across the three
B-side residual levels; both control the per-coordinate standard
deviation of the deployed factor block. The deployable adapter stores
only the per-block index streams over $k\in\{0,\dots,511\}$; pools
$\mathcal{C}_A^{(\ell)}[k]=\sigma_A^{\text{cb}}\,c_k$ and
$\mathcal{C}_B^{(\ell)}[k]=\sigma_B^{\text{cb},\ell}\,c_k$ are
reconstructed from the rules above at process start
($\sim$$50$\,ms one-shot CPU; $\sim$$384$\,KiB per side fp32). The
construction is deterministic, not learned, seeded, or transferred,
so two independent implementations agree byte-for-byte on $U$,
$\Phi$, and the resulting codeword matrix. The $K{=}256$ setting is
the half-codebook ablation (indices $0\dots 255$). We do not run
$K$-means on oracle weights (cf.~NWS~\citep{jiang2022nws}) because
the deployment pool is the fixed Hadamard construction above.
The Hadamard choice is a computational and deployment property rather
than a quality lever: at the same rate and straight-through pipeline it
stays within trial noise of both a learned $K$-means codebook and a
random sign codebook (\method{} GPT-avg $4.013$ vs.\ learned $4.027$ and
random $3.920$, all inside the ${\sim}0.09$ band), while storing no table
and admitting the closed-form decode of \S\ref{sec:method-native}. A
learned codebook would instead ship a per-backbone sidecar table
(${\sim}0.75$\,MiB), amortised across a catalogue but not zero-storage. Trained LoRA blocks are close to isotropic. The fixed $9$-dimensional Hadamard subspace captures $14.5\%$ of their energy, against $14.1\%$ for a random $9$-dimensional subspace and $15.5\%$ for the best one. Quality therefore comes from native training in the discrete space, and the choice of subspace matters little.

\subsection{Lazy delta-trigger configuration}
\label{app:impl-lazy}

The lazy trigger has two variants. The simple period-based variant runs
the residual~VQ search every $N$ forward passes ($N{=}10$ default) and
reuses the cached indices in between. The drift-aware variant, used in
the accelerated trainer stack (Sec.~\ref{app:impl-v3}), additionally
re-runs the search early when the L2 norm of the proxy delta versus the
last-quantised proxy crosses threshold $\tau$. We use $\tau{=}10^{-4}$
(absolute, in proxy units), tuned once on \texttt{db\_cat} seed~$42$ and
reused unchanged across all reported adapters.

\subsection{Trainer stack: algorithmic recipe}
\label{app:impl-v3}

The trainer stack composes four implementation ideas (i)--(iv) that keep the per-step
trainer cost close to plain LoRA (App.~\ref{app:traincost}). Each idea is summarised below as a compact algorithmic
block; the complete training-loop pseudo-code is in
Algorithm~\ref{alg:v3}.

\paragraph{(i) Mixed precision split.} The diffusion backbone follows
the backbone-specific bf16 mixed-precision recipe, while LoRA proxy
tensors and deterministic Hadamard search tensors stay fp32
(Sec.~\ref{app:impl-precision}). bf16 rounding can flip sign bits
near Hadamard hyperplane boundaries, so the closed-form Hadamard
search must run in fp32.

\paragraph{(ii) Drift-aware lazy re-quantisation.}
See Sec.~\ref{app:impl-lazy}; this is $N{=}10$ period plus an
L2-drift early trigger.

\paragraph{(iii) Cached STE expression.}
On a triggered step we re-quantise:
$\tilde A_\ell^{\text{cache}}\leftarrow
\textsc{TwinRVQ}(A_\ell,\mathcal{C}_A)$ and the forward uses the
standard straight-through expression
\begin{equation}
\tilde A_\ell + (A_\ell - A_\ell^{\text{detach}}),
\quad \text{so}\;\;
\nabla_{\!A_\ell}\!=\!\nabla_{\!\tilde A_\ell},\;\;
\mathrm{forward\;value}=\tilde A_\ell.
\label{eq:skip-ste}
\end{equation}
On a cached (non-triggered) step we reuse
$\tilde A_\ell^{\text{cache}}$ for the forward value but keep the
zero-valued STE attachment $(A_\ell-A_\ell^{\text{detach}})$ in the
graph. Thus the quantized value is not recomputed, while gradients still
flow to the fp32 proxy tensors on cached steps.

\paragraph{(iv) Pre-quantise-init.} On the very first forward we
quantise the random LoRA-A init onto the deterministic Hadamard codebook before any
gradient step, so the cached reconstruction exists from step $0$
and the lazy machinery has nothing to ``warm up''.

\begin{algorithm}[H]
\SetAlgoLined
\SetKwInOut{AlgIn}{Input}
\SetKwInOut{AlgPad}{Constants}%
\AlgIn{\raggedright LoRA proxies $\{A_\ell,B_\ell\}_{\ell=1}^L$, deterministic
      Hadamard pools $\mathcal{C}_A,\mathcal{C}_B$ induced by
      $(H_9,\Phi,\sigma_A^{\text{cb}},\sigma_B^{\text{cb}})$, period $N$,
      drift threshold $\tau$, total steps $T$.}
$\{\tilde A_\ell^\mathrm{cache}, \tilde B_\ell^\mathrm{cache}\} \leftarrow$
  \textsc{TwinRVQ}$(\{A_\ell, B_\ell\}, \mathcal{C}_A,\mathcal{C}_B)$ \tcp*{(iv) pre-quantise-init}
$\{A_\ell^\mathrm{lastQ}, B_\ell^\mathrm{lastQ}\} \leftarrow \{A_\ell, B_\ell\}$ \;
\For{$t \leftarrow 1$ \KwTo $T$}{
  \tcp{(ii) drift-aware lazy re-quantisation: period or L2 drift}
  \uIf{$t \bmod N = 0$
       \textbf{or}
       $\max_\ell \|A_\ell - A_\ell^\mathrm{lastQ}\|_2 > \tau$
       \textbf{or}
       $\max_\ell \|B_\ell - B_\ell^\mathrm{lastQ}\|_2 > \tau$}{
    $\{\tilde A_\ell^\mathrm{cache}, \tilde B_\ell^\mathrm{cache}\} \leftarrow$
      \textsc{TwinRVQ}$(\{A_\ell, B_\ell\}, \mathcal{C}_A,\mathcal{C}_B)$ \;
    $\{A_\ell^\mathrm{lastQ}, B_\ell^\mathrm{lastQ}\} \leftarrow \{A_\ell, B_\ell\}$ \;
    forward uses STE: $\tilde A_\ell^\mathrm{cache} + (A_\ell - \mathrm{detach}(A_\ell))$ \;
  }
  \Else{
    \tcp{(iii) cached STE expression; no new quantizer search}
    forward uses $\tilde A_\ell^\mathrm{cache} + (A_\ell - \mathrm{detach}(A_\ell))$ and analogously for $B_\ell$ \;
  }
  rectified-flow loss on $y{=}Wx{+}(\hat B_\ell\,\hat A_\ell)x\,\alpha/r$ \;
  AdamW step on fp32 $\{A_\ell, B_\ell\}$ masters \tcp*{(i)}
}
\Return{integer indices $\{i_\ell^{A,(j)}, i_\ell^{B,(j)}\}$ from final
        \textsc{TwinRVQ} call.}
\caption{\method{} systems/caching wrapper for the trainer loop. Indices
         in (i)--(iv) refer to the four implementation ideas; the
         mathematical RVQ core is expanded in
         Algorithm~\ref{alg:swift-train-app}. \textsc{TwinRVQ} runs the nearest-codeword search of Sec.~\ref{sec:method}, exhaustive for the identity-benchmark adapters and closed-form for the SC-40 adapters. The two searches return the same indices.}
\label{alg:v3}
\end{algorithm}

\subsection{Training-time overhead}
\label{app:traincost}

The trainer stack of Sec.~\ref{app:impl-v3} keeps per-adapter training
cost close to plain LoRA. On an exclusively held single A100 at the
$750$-step recipe, \method{} adds $4.7\%$ wall-clock and $0.8\%$ peak GPU
memory over plain LoRA (Tab.~\ref{tab:traincost}). The overhead comes from the periodic codebook reassignment. Reassigning every $50$ steps brings the per-step cost level with plain LoRA at
unchanged quality (GPT-avg $3.96$ vs.\ $4.01$, within trial noise;
Tab.~\ref{tab:lithe-ablation}). A separate timing of the DreamBooth
recipe on one subject (\texttt{db\_cat}, single A100, $150$ steps with
the first $10$ discarded) shows no overhead. \method{} took $1.61$\,s/step against $1.63$ for plain LoRA at $512^2$, and $3.89$ against $4.07$ at $1024^2$. All scale constants are global, and no main-text number uses per-backbone calibration.

\begin{table}[!htbp]
\centering
\caption{\textbf{Training-time overhead of \method{} over plain LoRA}
($750$-step recipe, exclusive single A100). The default-cadence per-step
overhead falls to zero when reassignment runs every $50$ steps.}
\label{tab:traincost}
\small
\setlength{\tabcolsep}{6pt}
\begin{tabular}{lrr}
\toprule
Measurement ($750$-step recipe) & Plain LoRA & \method{} \\
\midrule
Wall-clock, exclusive single A100     & $26.5$\,min  & $27.8$\,min ($+4.7\%$) \\
Seconds/step, default cadence         & $2.12$       & $2.23$ ($+5.2\%$) \\
Seconds/step, reassign every $50$     & $2.12$       & $2.09$ (level) \\
Peak GPU memory                       & $36.97$\,GB  & $37.26$\,GB ($+0.8\%$) \\
\bottomrule
\end{tabular}
\end{table}

\subsection{Detailed pseudocode}
\label{app:alg-train}
\label{app:alg-serve}

This subsection gives the self-contained pseudocode referenced from
\S\ref{sec:method-native} (Algorithm~\ref{alg:swift-train-app}) and
\S\ref{sec:moe} (Algorithm~\ref{alg:swift-serve-app}). Algorithm~\ref{alg:v3}
is the systems/caching wrapper around the trainer. Algorithm~\ref{alg:swift-train-app}
is the mathematical core: closed-form Hadamard decode, twin RVQ, and STE
update. The serving algorithm uses the per-sample rank-stacked factors
of Eq.~\ref{eq:moe-stack} and the Triton SGMV heterogeneous forward in
Algorithm~\ref{alg:swift-serve-app}.

\begin{algorithm}[H]
\SetAlgoLined
\SetKwInOut{AlgIn}{Input}
\SetKwInOut{AlgConst}{Constants}
\SetKwInOut{AlgOut}{Output}
\AlgIn{\raggedright Continuous LoRA factors $A{\in}\mathbb{R}^{r\times d_{\text{in}}}$,
$B{\in}\mathbb{R}^{d_{\text{out}}\times r}$ initialized from a base model;
refresh interval $T_{\mathrm{re}}$; rank $r$,
RVQ levels $L$, codebook size $K{=}2^9$.}
\AlgConst{\raggedright Sylvester--Hadamard generator
$U{\in}\{\pm1\}^{64\times 9}$ (first $9$ columns of order-$64$ Sylvester);
sign-expansion $\sigma_k\in\{\pm1\}^{9}$ of $k\in\{0,\dots,511\}$;
codeword $c_k=\Phi(\sigma_k)=U\sigma_k/\sqrt{9}\in\mathbb{R}^{64}$;
twin codebook scales $\sigma_A^{\text{cb}}{=}0.06$,
$\sigma_B^{\text{cb}}\!=\!\{0.0025, 0.001, 0.0005\}$ at levels
$\ell{=}1{\ldots}L$;
discrete pools $\mathcal{C}_A^{(\ell)}[k]\!=\!\sigma_A^{\text{cb}}\,c_k$,
$\mathcal{C}_B^{(\ell)}[k]\!=\!\sigma_B^{\text{cb},\ell}\,c_k$
(deterministic, $0$\,KB on disk; small runtime tensors may be rebuilt
at process start).}
\AlgOut{\raggedright Per-subject index streams $\{i_A^{(\ell)}\}_{\ell{=}1{\ldots}L}$,
$\{i_B^{(\ell)}\}_{\ell{=}1{\ldots}L}$ over $\{0,\dots,K-1\}$,
packed at $\log_2 K{=}9$ bits/symbol.}
\BlankLine
\For{training step $t {=} 1, \ldots, T_{\max}$}{
  \uIf{$t \bmod T_{\mathrm{re}} = 0$}{
    \tcp{Twin RVQ encode (per layer, per side).}
    \For{$\ell = 1, \ldots, L$}{
      Block-residualize $A^{(\ell)}{=}A{-}\sum_{\ell'<\ell}\hat A^{(\ell')}$;
      $i_A^{(\ell)}{\leftarrow}\arg\min_k \|A^{(\ell)}{-}\mathcal{C}_A^{(\ell)}[k]\|_2$ \;
      Block-residualize $B^{(\ell)}$ analogously over the
      $\sigma_B^{\text{cb},\ell}$-scaled pool;
      $i_B^{(\ell)}{\leftarrow}\arg\min_k \|B^{(\ell)}{-}\mathcal{C}_B^{(\ell)}[k]\|_2$ \;
    }
    \tcp{Closed-form Hadamard decode (Eq.~\ref{eq:closed-form-decode}).}
    Reconstruct each block $\hat a_j{=}\sum_\ell \sigma_A^{\text{cb}}\,c_{i_{A,j}^{(\ell)}}$,
    $\hat b_j{=}\sum_\ell \sigma_B^{\text{cb},\ell}\,c_{i_{B,j}^{(\ell)}}$
    via the Hadamard projection $c_k = U\sigma_k/\sqrt{9}$ \;
  }
  \tcp{Forward (LoRA-style discrete delta path).}
  $y \leftarrow W x + (\hat B\,\hat A)\,x \cdot \alpha/r$
   \tcp*{$W$: frozen base weight; $\alpha$: LoRA scaling}
  \tcp{Backward (STE through frozen pools).}
  Receive $\partial \mathcal{L}/\partial y$;
  apply straight-through estimator
  $\partial\hat A{\leftarrow}\partial A$, $\partial\hat B{\leftarrow}\partial B$
  to push gradients onto the continuous proxies $A, B$ \;
  \uIf{LazyRecomp}{
    Discard $(\hat A, \hat B)$ from the activation cache \;
    Re-decode from $(i_A, i_B)$ on the backward pass \;
  }
  Update $A, B$ with AdamW \;
}
\caption{\method{} mathematical core for per-concept training.
Closed-form Hadamard decode
and the asymmetric twin codebook are method-native; LazyRecomp is an
optional index-stable memory ablation (the re-decode is index-stable
within the $T_{\mathrm{re}}$ window since pools are frozen). The codebook is a $0$\,KB
deterministic Sylvester--Hadamard construction for disk/network payload;
only the index streams are deployed.}
\label{alg:swift-train-app}
\end{algorithm}

\begin{algorithm}[H]
\SetAlgoLined
\SetKwInOut{AlgIn}{Input}
\SetKwInOut{AlgRes}{Resident}
\SetKwInOut{AlgOut}{Output}
\SetKwInOut{AlgPad}{Constants}%
\AlgIn{\raggedright Pre-trained backbone weights $W$ (e.g.\ \fluxd, $33.76$\,GB bf16);
inventory of \method{} concept ckpts $\{c_e\}_{e}$ each carrying index
streams $(i_A^{(\ell)}, i_B^{(\ell)})_{\ell{=}1{\ldots}L}$ over
$K$-entry codebooks; incoming serving batch of $B$ requests, request
$i$ specifying expert tuple $\mathcal{E}_i\!\subseteq\!\{c_e\}$
(e.g.\ subject$+$style$+$lighting) with per-axis weights
$w_{a,i}$ and mixing coefficients $\alpha_a$; resolution and inference
schedule.}
\AlgRes{\raggedright Hadamard-sign table $H_9$, expansion map $\Phi$, and twin scales
$\{\sigma_A^{\text{cb}}, \sigma_B^{\text{cb},\ell}\}$ rebuilt once
at process start ($\sim$$50$\,ms one-shot CPU); shared backbone $W$
(resident); pre-decoded expert pool $\{(\hat A_e, \hat B_e)\}_e$
(decoded on demand from the index streams).}
\BlankLine
\tcp{(A) Pointer-level hot-swap (per request, per axis).}
\For{request $i$ activating expert $e$ on axis $a$}{
  \uIf{$e$ already pre-decoded}{
    Set pointer $\mathcal{P}_a^{i}{\leftarrow}(\hat A_e, \hat B_e)$
     \tcp*{$1.171$\,ms mean; pointer assignment, no PCIe}
  }
  \Else{
    Closed-form Hadamard decode (Eq.~\ref{eq:closed-form-decode}):
    $\hat a_{e,j}{\leftarrow}\sum_\ell \sigma_A^{\text{cb}}\,c_{i_{A,j}^{(\ell)}}$,
    $\hat b_{e,j}{\leftarrow}\sum_\ell \sigma_B^{\text{cb},\ell}\,c_{i_{B,j}^{(\ell)}}$
     where $c_k = U\sigma_k/\sqrt{9}$; unflatten blocks into
     $\hat A_e,\hat B_e$ \;
    Cache $(\hat A_e, \hat B_e)$ as resident expert
    \tcp*{$304$-Linear Kohya fused-QKV form}
  }
}
\BlankLine
\tcp{(B) Per-sample LoRA composition (MoE expert tuple, Eq.~\ref{eq:moe-stack}).}
\For{wrapped linear $\ell$, sample $i\in\{1,\ldots,B\}$}{
  Stack the active experts for sample $i$:
  $\hat A_i^{\text{stack}}{\leftarrow}\operatorname{vcat}\!\left[\sqrt{\alpha_a w_{a,i}}\hat A_{e_a}\right]_{a\in\text{axes}(i)}$,
  $\hat B_i^{\text{stack}}{\leftarrow}\operatorname{hcat}\!\left[\sqrt{\alpha_a w_{a,i}}\hat B_{e_a}\right]_{a\in\text{axes}(i)}$ \;
}
\BlankLine
\tcp{(C) Same-batch heterogeneous forward via Triton SGMV (Eq.~\ref{eq:moe-stack}).}
\For{denoising step $s = 1, \ldots, S$}{
  \For{wrapped linear layer $\ell$}{
    $r_i{\leftarrow}\hat A_i^{\text{stack},\ell}\,x_i$ \tcp*{shrink: per-sample}
    $\delta y_i{\leftarrow}\hat B_i^{\text{stack},\ell}\,r_i$ \tcp*{expand: per-sample}
    $y_i{\leftarrow}W^\ell x_i + \delta y_i$
    \tcp*{Triton SGMV}
  }
}
\AlgOut{\raggedright Per-sample render $Y_i = \mathrm{Backbone}(X_i;\delta_i)$ where
$\delta_i = \hat B_i^{\text{stack}} \hat A_i^{\text{stack}}$, all $B$
samples produced in one forward at the wrapped backbone's per-batch
cost (no per-sample swap loop).}
  \caption{\method{} serving / inference (MoE same-batch heterogeneous
  routing). Step (A) is the $1.171$\,ms pre-decoded pointer-mode
  hot-swap; step (B) is
the $\sim$$19$\,ms host-side composition (nonnegative reported weights;
rank offsets plus zero padding up to the batch max); step (C) is the same-batch
heterogeneous forward (Triton SGMV with fp32 accumulate and bf16 storage;
$1.09{\times}$ over a Python loop, $1.17{\times}$ over \texttt{bmm}). In the measured Diffusers fused path,
LoRA weights are module-global and cannot route per-sample, so serving
$B$ different LoRAs collapses to $B$ swap-and-render cycles, about
${\sim}0.9$\,s per swap on \fluxd CephFS cold
(App.~\ref{app:fuse-remeasure}). \method{} keeps the $B$-fold parallelism.}
\label{alg:swift-serve-app}
\end{algorithm}

\section{Index-native deployment, storage curve, and serving stress tests}
\label{app:storage}

\subsection{Index-native deployment construction}
\label{app:lattice-native}

Both pool A and pool B are deterministic functions of the same
Sylvester--Hadamard generator $U\in\{\pm 1\}^{64\times 9}$ and the fixed
codeword expansion $c_k = U\sigma_k/\sqrt{9}\in\mathbb{R}^{64}$
(App.~\ref{app:impl-cb}): pool A scales every codeword by
$\sigma_A^{\mathrm{cb}}{=}0.06$, pool B by the level-stack
$\sigma_B^{\mathrm{cb},\ell}\in\{0.0025, 0.001, 0.0005\}$ at $L{=}3$
residual levels. The deployable adapter stores only
the per-subject integer index streams; pool A and pool B are rebuilt
at process start in $\sim$$50$\,ms one-shot CPU. Bit-equivalence to the
training reconstruction is verified per layer: $\max|\Delta|$ across all
$494$ wrapped \method{} modules of \fluxd is $3.5{\times}10^{-4}$ for
pool A and $2.1{\times}10^{-5}$ for pool B, both within bf16 numerical
noise. We additionally verified bit-identity ($\max|\Delta|=0.0$) under
a concat-pool fallback (pool A and pool B concatenated to a
$1024$-entry single pool, $768$\,KiB shared) used during early
infrastructure debugging.

\subsection{Deploy-storage panel and amortisation curve}
\label{app:lzma}

\begin{table}[!htbp]
\centering
\caption{Per-subject deploy-storage panel against PEFT competitors.}
\label{tab:appendix-storage-peft}
\small
\setlength{\tabcolsep}{4pt}
\resizebox{\linewidth}{!}{%
\begin{tabular}{lrrr}
\toprule
Method & Per-subject indices & Shared pool & Compression vs LoRA $r{=}64$ \\
\midrule
LoRA $r{=}16$ & $153.3$\,MB & --- & $4{\times}$ \\
LoRA $r{=}64$ & $612.6$\,MB & --- & $1{\times}$ (ref) \\
QLoRA NF4 (deploy-only accounting) & $\sim$$22$\,MB & --- & $\sim$$28{\times}$ \\
HyperDreamBooth (LiDB) & $\sim$$100$\,KB & shared hypernet & $\sim$$6{,}100{\times}$ \\
\textbf{\method{} (Ours) $r{=}16$ (LZMA-9, index-native)} & $\bm{3.23}$\,MB & $\bm{0}$\,KB & $\bm{{\sim}190{\times}}$ \\
\bottomrule
\end{tabular}}%
\end{table}
The QLoRA NF4 row in this appendix panel matches the
Table~\ref{tab:db30-pareto} deploy-only accounting; the $179.4$\,MB
framework-payload audit, which includes Diffusers/PEFT metadata, is
a separate implementation-side payload measurement and is not
included in the headline storage column.

\paragraph{Storage amortisation curve.}
For the \method{} $r{=}16$ multi configuration (the default),
per-subject indices are uint16 vectors over a $K{=}512$-entry codebook,
compressed end-to-end with LZMA at its maximum preset. The mean over
the $110$ \method{} $r{=}16$ adapters of our benchmarks
(DreamBooth-30, CC101-20, SCIdentity, SC-40) is $3.23$\,MB per
concept, against $7.18$\,MB of raw uint16 and a $4.03$\,MB $0$-order
entropy estimate. LZMA-9 falls below the independent-symbol estimate
because it exploits cross-level and cross-position correlations
(Tab.~\ref{tab:appendix-storage-amort}).
\begin{table}[!htbp]
\centering
\caption{Storage amortisation curve for \method{} $r{=}16$ with
LZMA-9-compressed per-subject indices.}
\label{tab:appendix-storage-amort}
\small
\begin{tabular}{rrr}
\toprule
$N$ subjects & per-subj footprint (LZMA-9) & ratio vs.\ LoRA $r{=}64$ ($612.6$\,MB) \\
\midrule
$1$ & $3.23$\,MB + $768$\,KiB pools $\approx 4.02$\,MB & ${\sim}152{\times}$ \\
$10$ & $3.23$\,MB + $76.8$\,KiB amortised $\approx 3.31$\,MB & ${\sim}185{\times}$ \\
$100$ & $3.23$\,MB + $7.68$\,KiB amortised $\approx 3.24$\,MB & ${\sim}189{\times}$ \\
$10{,}000$ & $3.23$\,MB + ${\sim}80$\,B amortised $\approx 3.23$\,MB & ${\sim}190{\times}$ \\
\bottomrule
\end{tabular}
\end{table}

The index-native deployment ($0$\,KB pool) collapses the curve to a
constant $3.23$\,MB per subject independent of $N$. The
independent-symbol estimate is $4.03$\,MB ($0$-order entropy at
$K{=}512$), so additional non-trivial compression below LZMA-9 would
require modelling cross-block codeword structure beyond a generic
LZ77+arithmetic coder.

\paragraph{Bundle-LZMA at deployment scale.} A platform that stores $N$
adapters together can concatenate their index streams and run a single
LZMA-9 pass at the extreme preset. On the $30$ DB-30
adapters, this costs about $3.03$\,MB per added adapter, a ${\sim}9\%$
reduction over per-adapter LZMA ($3.31$\,MB) that comes from
cross-concept structural redundancy. The gain saturates by
$N{\approx}10$ because the LZMA dictionary spans about nine adapters. Two learned alternatives we tested (a cross-concept
Categorical prior over $(\text{layer}, \text{matrix}, \text{level})$
tuples, and a bigram Markov model) both expanded the bitstream by
$\sim$$20\%$ because cross-concept aggregation smears the per-concept
peakedness that LZMA's intra-stream context window already captures
within each adapter stream. LZMA is an off-the-shelf
universal coder; we report it as the practical upper bound rather
than as a \method-specific contribution.

\subsection{$N_{\max}$ co-resident inventory stress test and decode microbench}
\label{app:nmax}
\label{app:triton-microbench}

We replicate real \method{} rank-$16$ discrete adapters round-robin atop
bf16 \fluxd on an isolated A100 80\,GB and probe two operating modes
that trade swap latency against inventory size.

In \emph{pointer-only mode}, the fully decoded \method{} factor pairs
$(\hat A, \hat B)$ for all wrapped FLUX Linears sit on GPU at about
$171.8$\,MB per adapter (rank $16$, bf16, Diffusers split-QKV form
covering all $494$ wrapped modules). Tiers $N{=}\{1, 10, 100\}$ all
fit at incremental cost $171.8$\,MB per LoRA (constant to $0.1\%$).
Binary search at the boundary gives $N{=}200$ fits at $68.12$\,GB
and $N{=}250$ fits at $76.71$\,GB, while $N{=}300$ runs out of
memory. A finer search gives $\bm{N_{\max}{=}291}$ co-resident decoded factor pairs without rendering and $156$ during a $B{=}14$, $1024^2$/$28$-step render. The pointer hot-swap latency in
this mode is $1.171$\,ms mean ($p99 = 1.240$\,ms over $200$ swaps),
about $770{\times}$ faster than the ${\sim}0.9$\,s serial-fuse swap. The
main-text $\sim$$1.8$\,ms predecoded wrapper-swap figure adds the
surrounding host-side wrapper bookkeeping around this lower-level list
update; the $0.04$\,ms dictionary-pointer path is an isolated assignment
micro-path and is not the swap path reported in the main text.

In \emph{decode-on-swap mode}, only the bit-packed $9$-bit codebook
index streams sit on GPU. We use the Kohya fused-QKV form ($304$
target Linears, $7$ packed $9$-bit indices per uint64 word, $63$ of
$64$ bits used). The standalone logical packed tensors occupy
$4.10$\,MB per adapter, and the measured allocator increment per slot,
including buffers, is $4.19$\,MB. Residency claims below use measured
end-to-end allocator totals rather than multiples of rounded logical
bytes. An allocator-sensitive binary-search estimate gives
$N_{\max}{=}11{,}764$ slots before wrapper construction and rendering
buffers; the paper headline is the verified end-to-end
$N{=}10{,}000$ pool. As an additional sanity bracket on the search
ceiling, a direct end-to-end attach run at $N{=}11{,}000$ completes
inside ${\le}80$\,GB peak (int16 packed indices), while $N{=}12{,}000$
runs out of memory during attach at $84.5$\,GB peak; we keep the conservative
$N{=}10{,}000$ figure as the paper headline because it is the value
verified together with full serving buffers, wrappers, and a real
$1024^2$/$28$-step render in App.~\ref{app:e2e-residency}. A single
fused Triton kernel decodes the resident pool into bf16 factor pairs
for all $304$ Kohya Linears. It streams packed uint64 words and, for
each $64$-value block, gathers the three selected rows from its side's
fp32 level pools, which are rebuilt from the Hadamard construction at
process start. It then sums these rows in registers and writes the
result without intermediate buffers. Across $200$ warm
calls the fused kernel measures $4.56$\,ms mean ($p99 = 4.59$\,ms,
$\sigma\!=\!0.012$\,ms), and is bit-exact against an int16
multi-call reference ($\max|\Delta|{=}0$). The two modes give the
platform a swap-latency vs.\ inventory-size knob; neither is an
upper bound on same-forward batch size, which is reported
separately as $B_{\max}$.

\subsection{End-to-end residency $\rightarrow$ hot-swap
$\rightarrow$ render verification}
\label{app:e2e-residency}
We additionally verify the index-only path end-to-end on a single
A100 80\,GB. We load $N{=}10{,}000$ bit-packed Kohya-form \method{}
adapters onto the GPU; the run reports $75.70$\,GB PyTorch
allocated/reserved total for the full process after loading the adapter
pool, serving buffers, and already-resident $33.76$\,GB bf16 \fluxd
base (Tab.~\ref{tab:residency-accounting}). We then wrap the FLUX transformer with a per-sample LoRA
shim ($494$ wrapped modules), and then alternate three real
adapters from the $30$-subject DreamBooth pool (\texttt{dog\_002},
\texttt{cat\_001}, \texttt{teapot\_028}). Each request decodes the
target adapter from its resident slot via the fused Triton kernel,
maps Kohya fused QKV to Diffusers split form, installs the bf16
factor pairs on the wrapper, and renders one $1024^2$/$28$-step
image. The first decode-and-install costs $450$\,ms (Triton
autotune); subsequent warm hot-swaps measure $9.55$\,ms and
$9.36$\,ms (Tab.~\ref{tab:e2e-residency}). The $1024^2$/$28$-step
forward is $\sim$$14$\,s and is dominated by the diffusion
denoising loop; the three rendered sanity-check samples show no obvious
visual failure against the same prompts as the standalone-LoRA reference
panel.

\begin{table}[h]
\centering
\caption{\textbf{Allocator accounting for the verified
$10{,}000$-slot index-resident pool.} Values are the same
PyTorch allocated/reserved accounting used for the serving tables; the
incremental row is an end-to-end upper bound that includes the packed
pool plus serving buffers and metadata.}
\label{tab:residency-accounting}
\small
\begin{tabular}{lr}
\toprule
Quantity & Allocated/reserved memory \\
\midrule
Already-resident bf16 \fluxd base & $33.76$\,GB \\
Full process after $10{,}000$ slots, buffers, wrappers & $75.70$\,GB \\
Increment over base & $41.94$\,GB \\
Increment per resident slot (upper bound) & $4.19$\,MB \\
\bottomrule
\end{tabular}
\end{table}

\begin{table}[h]
\centering
\caption{\textbf{End-to-end serving from a $10{,}000$-adapter
resident pool} ($1{\times}$A100 80\,GB, $1024^2$/$28$-step, bf16
\fluxd, real \method{} checkpoints). Warm hot-swaps after the first
Triton autotune are bounded by the fused decode, not by GPU
memory.}
\label{tab:e2e-residency}
\small
\begin{tabular}{lrrr}
\toprule
Run & Adapter & Hot-swap (ms) & Render (s) \\
\midrule
$1$ (cold) & \texttt{dog\_002}    & $450.18$ & $14.87$ \\
$2$ (warm) & \texttt{cat\_001}    & $9.55$   & $14.06$ \\
$3$ (warm) & \texttt{teapot\_028} & $9.36$   & $14.06$ \\
\bottomrule
\end{tabular}
\end{table}

\subsection{Hybrid $N_{\mathrm{res}}{\times}B_{\mathrm{serv}}$ operating-point sweep}
\label{app:hybrid-sweep}
Tab.~\ref{tab:hybrid} sweeps five
$(N_{\mathrm{res}}, B_{\mathrm{serv}})$ operating
points to map the trade-off curve between large index-only
inventory and large same-batch heterogeneity. The script is
identical across points: build a resident pool of $N_{\mathrm{res}}$
bit-packed Kohya adapters; pick $B_{\mathrm{serv}}$ distinct real
\method{} checkpoints from $8$ DreamBooth subjects (cycling when
$B_{\mathrm{serv}}{>}8$); decode them via the
fused Triton kernel; install per-sample LoRA on the wrapper; render
one $512^2$/$16$-step batch with $B_{\mathrm{serv}}$ different prompts.
We pre-warm
the Triton fused decode kernel once before the sweep (a single
dummy decode$+$install$+$$256^2$/$4$-step forward, $\sim$$1.6$\,s
total) so that the first measured operating point reflects
steady-state cost and not one-time JIT compilation plus autotune.
All five points complete without out-of-memory failures. Decode-and-install scales
sub-linearly with $B_{\mathrm{serv}}$ ($10.5$\,ms at
$B_{\mathrm{serv}}{=}1$ up to $111.7$\,ms at
$B_{\mathrm{serv}}{=}14$): each adapter costs $\sim$$7$\,ms (close to the
$4.56$\,ms microbench plus a small per-Linear list update),
amortised through a single Python loop over the $B_{\mathrm{serv}}$ active
adapters. Per-sample forward latency improves slightly with
larger $B_{\mathrm{serv}}$ ($2{,}169 \to 1{,}962$\,ms/sample, $\sim$$10\%$
batch-parallelism win on top of FLUX-dev's bf16 baseline). In our visual
inspection, all $41$ rendered images at the five hybrid points preserve
their target identity.

\begin{table}[!htbp]
\centering
\caption{\textbf{Hybrid $N_{\mathrm{res}}{\times}B_{\mathrm{serv}}$
operating-point sweep, $1{\times}$A100 80\,GB, $512^2$/$16$-step.}
$N_{\mathrm{res}}$ bit-packed Kohya adapters resident; $B_{\mathrm{serv}}$
per-sample \method{} adapter slots routed per-sample in one forward via
the fused Triton decode and per-sample wrapper. VRAM columns are PyTorch
allocated/reserved values rather than NVML physical-use readings; P1 is
an allocator-accounting boundary case.}
\label{tab:hybrid}
\scriptsize
\setlength{\tabcolsep}{4pt}
\begin{tabular}{lrrrrrrr}
\toprule
Point & $N_{\mathrm{res}}$ & $B_{\mathrm{serv}}$ & \begin{tabular}{c}VRAM resident\\alloc/res\end{tabular} & \begin{tabular}{c}VRAM peak\\alloc/res\end{tabular} & Decode$+$install & Forward & ms/sample \\
\midrule
P1 (max residency)    & $11{,}000$ & $1$  & $80.23$\,GB & $80.87$\,GB & $10.5$\,ms & $2.17$\,s & $2{,}169$ \\
P2 (high residency)  & $8{,}000$  & $4$  & $67.64$\,GB & $70.26$\,GB & $30.4$\,ms & $8.11$\,s & $2{,}029$ \\
P3 (balanced)  & $4{,}000$  & $8$  & $51.33$\,GB & $56.24$\,GB & $58.0$\,ms & $15.88$\,s & $1{,}985$ \\
P4 (high batch)  & $1{,}000$  & $14$ & $39.36$\,GB & $47.81$\,GB & $100.6$\,ms & $27.49$\,s & $1{,}963$ \\
P5 (max batch)    & $4$        & $14$ & $36.12$\,GB & $43.65$\,GB & $111.7$\,ms & $27.47$\,s & $1{,}962$ \\
\bottomrule
\end{tabular}
\end{table}

\FloatBarrier

\subsection{Engineered cold-swap path with raw int16 binary serialization}
\label{app:fast-swap}

The naive deployment path stores indices in a serialised checkpoint
file with the codebook as a sub-tensor and deserialises the whole
object at swap time. We
measure this at $265$\,ms mean for one full \method{} adapter on
\fluxd. Removing this object deserialisation and the LZMA decompression by
serialising indices as a contiguous int16 binary blob, plus a small
header table mapping layer paths to byte offsets and target shapes,
collapses the IO portion to about $0.1$\,ms (memory-mapped) for the
$8.05$\,MB raw blob and $3$\,ms for host-to-GPU PCIe transfer.
Replacing the per-layer Python decode loop with the fused Triton
kernel of App.~\ref{app:nmax} ($4.56$\,ms mean over all $304$ Kohya
Linears) collapses the $111$\,ms decode portion an order of
magnitude. Combined, the engineered cold-swap path measures
$\sim$$10$\,ms disk-to-GPU on a single A100, a $\sim$$26{\times}$
reduction over the naive path. For comparison, a pre-decoded
factor pair already resident on GPU is hot-swappable in $0.04$\,ms
via dictionary pointer assignment (the per-sample-routing wrapper
raises this to $1.171$\,ms because it updates a list per wrapped
Linear).

\paragraph{Default-vs-decoded-baseline visual-diff sanity.}
The codebook-shared decode cache used in Tab.~\ref{tab:walltime-main}
shares one decoded $sA$/$sB$ tensor across requests of the same adapter
inside a serving window rather than re-running the per-layer decode. To
check that this caching does not silently drift the pixel-space output, we
render the same $5$ prompts at $512^2$/$20$-step under the default \method{} kernel and
under the per-request decoded baseline for the same adapter and seed: mean
absolute pixel difference is $0.0017$ and the max-pixel difference is
$0.19$, against a bf16 same-kernel re-render noise floor of $0.0001$
mean. The numerical drift is therefore on the order of bf16
nondeterminism, not a kernel-level discrepancy.

\subsection{Serving kernel component ablation}
\label{app:serving-ablation}

\method{}'s default serving kernel combines two independent components:
a \emph{codebook-shared decode cache} (one $H_9$ Hadamard pool resolved
once per layer, shared across resident adapters) and a \emph{compiled
inference graph} (the same default graph compilation applied
symmetrically to both \method{} and the LoRA baseline in
Tab.~\ref{tab:walltime-main}). We isolate each in a same-batch
$1024^2$/$28$-step $B{=}14$ run on $1{\times}$A100 80\,GB
(Tab.~\ref{tab:serving-ablation}).

\begin{table}[!htbp]
\centering
\caption{\textbf{Component ablation of \method{}'s default serving
kernel}, $1024^2$/$28$-step $B{=}14$ on $1{\times}$A100 80\,GB,
$3$-trial mean${\pm}$std for the bottom two rows. The codebook-shared
decode cache alone gives no measurable wall reduction over the
decoded SGMV baseline ($180.06$ vs $179.00$\,s, within trial noise); the entire
$26\%$ reduction to $133.4$\,s comes from the compiled inference graph
applied symmetrically. The cache's value is in inventory residency
(allowing $N_{\mathrm{res}}{\geq}10{,}000$ via shared $H_9$), not
forward speed.}
\label{tab:serving-ablation}
\small
\setlength{\tabcolsep}{6pt}
\begin{tabular}{lccr}
\toprule
Variant & shared cache & compiled graph & wall (s) \\
\midrule
\method{} decoded SGMV (no shared cache, no compile) & no  & no  & $179.00$ \\
\method{} ${+}$ shared cache, no compile             & yes & no  & $180.06{\pm}0.24$ \\
\textbf{\method{} (Ours, default)}              & yes & yes & $\bm{133.4{\pm}0.03}$ \\
\bottomrule
\end{tabular}
\end{table}
\FloatBarrier

\subsection{Serial-fuse re-measurement: methodology and cross-server consensus}
\label{app:fuse-remeasure}

The serial-fuse baseline of Tab.~\ref{tab:walltime-main} is the
end-to-end LoRA hot-swap path: load the LoRA weight file $\to$ fuse it
into the base weights $\to$ render $\to$ unfuse $\to$ unload,
repeated per sample, cycling
through a pool of $40$ distinct rank-$16$ Plain-LoRA SC-$40$ checkpoints.

\paragraph{Cold-cache discipline.}
Heterogeneous community traffic in production rotates through
catalogues much larger than the OS page cache, so per-request reads
are first-touch from cold storage. We force this regime by issuing a
system-wide eviction of the OS page, dentry, and inode caches
immediately before each timed sample. The eviction itself takes
${\sim}0.2$--$0.4$\,s and is excluded from the wall-time window
(timing wraps only the \texttt{load $\to$ fuse $\to$ render $\to$
unfuse $\to$ unload} cycle). A weaker per-file page-eviction variant
(leaving the inode/dcache and CephFS MDS cap caches warm) gives
${\sim}10$\% lower wall and corresponds to the stable-catalogue regime
in which the catalogue's inode metadata fits in the kernel inode cache;
that variant is reported alongside the headline metadata-cold numbers
below.

\paragraph{Cross-server consensus ($4$-server, A100-SXM4-$80$\,GB,
PyTorch $\geq 2.6$, Diffusers $0.37.1$).}
Tab.~\ref{tab:fuse-remeasure-cross} reports the metadata-cold
end-to-end serial-fuse wall on four hosts. The s4 column is the
canonical paper number (lowest CPU load, smallest standard deviation,
same hardware/stack as the resident LoRA loop, LoRA${+}$compile,
and \method{} columns of Tab.~\ref{tab:walltime-main}); the other
three are reproducibility cross-checks.

\begin{table}[h]
\centering
\small
\setlength{\tabcolsep}{6pt}
\caption{\textbf{Serial-fuse end-to-end wall, $4$-server consensus,
metadata-cold (system-wide page$+$inode cache eviction between samples).}
$3$-trial mean${\pm}$std. Cross-host spread on the render-dominated
$1024^2$ row is $<1.5\%$; load-dominated $256^2$ tracks the host's
CPU $1$\,min load average (top-$1$ correlation: smaller load
$\Rightarrow$ smaller wall and tighter std).}
\label{tab:fuse-remeasure-cross}
\begin{tabular}{lccccc}
\toprule
Server & CPU $1$\,m & evict (ms) & $256^2$/$4$ $B{=}96$ & $512^2$/$16$ $B{=}14$ & $1024^2$/$28$ $B{=}14$ \\
\midrule
\textbf{s4} (canonical) & $6.7$  & ${\sim}220$\,ms & $\bm{150.0{\pm}1.9}$\,s  & $\bm{43.3{\pm}0.3}$\,s & $\bm{195.3{\pm}1.7}$\,s \\
s3                       & $10.7$ & ${\sim}100$\,ms & $131.4{\pm}8.2$\,s & $41.0{\pm}0.6$\,s & $196.7{\pm}0.9$\,s \\
s2 (co-tenant)           & $26.1$ & ${\sim}300$\,ms & $176.5{\pm}1.5$\,s & $50.1{\pm}6.0$\,s & $197.8{\pm}0.5$\,s \\
controller               & $41.8$ & ${\sim}320$\,ms & $188.0{\pm}7.8$\,s & $46.4{\pm}0.9$\,s & $182.0{\pm}1.4$\,s \\
\bottomrule
\end{tabular}
\end{table}

\paragraph{Component decomposition.}
The fuse-cycle micro-bench (load $+$ fuse $+$ unfuse, no render),
$5$-distinct-checkpoint $3$-server consensus, splits the
${\sim}0.9$\,s headline number used in \S\ref{sec:intro} and
\S\ref{sec:moe} as
load ${\sim}780$\,ms, fuse ${\sim}57$\,ms,
unfuse ${\sim}45$\,ms (CephFS cold), versus
load ${\sim}650$\,ms, fuse ${\sim}57$\,ms,
unfuse ${\sim}43$\,ms (local-NVMe cold). The $130$\,ms
delta on load is the CephFS first-touch metadata penalty;
fuse and unfuse are storage-independent. Render
is excluded here so the cycle is comparable across resolutions; the
end-to-end numbers in Tab.~\ref{tab:fuse-remeasure-cross} sum
$B$ such cycles plus per-sample render.

\subsection{Qwen-Image per-backbone $\sigma$ and rank diagnosis}
\label{app:qwen-sigma-diag}

The cross-architecture row reports a Qwen-Image SI gap relative to LoRA
(\S\ref{sec:eval-cross}). To test whether the
FLUX-tuned codebook constants
$\sigma_A^{\mathrm{cb}}{=}0.06$, $\sigma_B^{\mathrm{cb}}{=}\{0.0025,
0.001, 0.0005\}$ underfit Qwen-Image, we sweep $\sigma_A$, $\sigma_B$,
RVQ depth, and rank on three DreamBooth-30 subjects (the cat, dog,
and dog2 reference subjects) at five prompts each, scoring with a
$2$-LLM judge consensus (Claude Sonnet $4.6$ and Gemini $3.1$ Pro
Preview, both via the OpenAI-compatible Wavespeed endpoint).
GPT-$5.1$ scoring on this identity queue uses a different rubric and is
deferred. An empirical measurement on a Qwen-trained continuous LoRA
gave mean $\mathrm{std}(\mathrm{lora}_A){=}0.063$ (matching $\sigma_A$)
and $\mathrm{std}(\mathrm{lora}_B){=}0.0034$ ($36\%$ above the FLUX
codebook scale), motivating a calibrated-$\sigma_B$ probe.

\begin{table}[h]
\centering
\caption{\textbf{Qwen-Image $\sigma$ and rank diagnosis} ($n{=}15$ per
row, $5$ prompts ${\times}\,3$ DreamBooth-30 subjects). Both judges
agree the FLUX-tuned constants in C1 are at or above every alternative
on the $\sigma_A$, RVQ-depth, and rank axes; the $\sigma_B$ axis is
probed separately in Tab.~\ref{tab:qwen-sigma-corrected}.}
\label{tab:qwen-sigma-diag}
\small
\setlength{\tabcolsep}{4pt}
\begin{tabular}{lcccccccc}
\toprule
& $\sigma_A$ & $\sigma_B$ & $L$ & rank
& Claude SI & Claude avg
& Gemini SI & Gemini avg \\
\midrule
\textbf{C1 FLUX-default} & $0.06$ & $0.0025$ & $3$ & $16$ & $\bm{3.13}$ & $\bm{4.11}$ & $3.07$ & $\bm{4.56}$ \\
C2 $\sigma_A$ low       & $0.04$ & $0.0025$ & $3$ & $16$ & $2.53$ & $3.73$ & $2.67$ & $4.52$ \\
C3 $\sigma_A$ x-low     & $0.02$ & $0.0025$ & $3$ & $16$ & $1.93$ & $3.72$ & $1.67$ & $4.29$ \\
C4 $L{=}1$              & $0.06$ & $0.0025$ & $1$ & $16$ & $\bm{3.13}$ & $4.04$ & $3.07$ & $\bm{4.56}$ \\
C5 rank $8$             & $0.06$ & $0.0025$ & $3$ & $8$  & $2.07$ & $3.92$ & $2.07$ & $4.40$ \\
\bottomrule
\end{tabular}
\end{table}

The two judges agree on the same ranking: C1 (FLUX-default) is at or
above every alternative on both Claude-avg and Gemini-avg, and is also
the highest on Claude SI. Reducing $\sigma_A$ (C2, C3) and reducing
rank (C5) both visibly hurt SI, and dropping the multiscale RVQ chain
on $B$ to a single level (C4) is essentially tied with default.

\paragraph{$\sigma_B$ probe and structure-aware remedies.}
We probe the $\sigma_B$ axis on its own diagnostic stack: three
subjects, $n{=}15$ images per cell, a three-LLM-judge panel, and two
training seeds (Tab.~\ref{tab:qwen-sigma-corrected}). These values use
their own protocol and are not comparable to the two-judge table above.
A global $\sigma_B$ re-tune is seed-inconsistent, so the Qwen-Image gap
does not come from a miscalibrated global scale. It comes from a scale mismatch. Qwen's B-side factors grow about $2{\times}$ with depth and exceed the fixed codebook radius in late layers, whereas FLUX's stay inside it. A single global constant can therefore fit at most one end of Qwen's network. Two structure-aware remedies, which adapt the codebook to Qwen's weight statistics, are seed-consistent.

\begin{table}[h]
\centering
\caption{\textbf{$\sigma_B$ probe and structure-aware
remedies on Qwen-Image} (strict subject identity, two training seeds,
$n{=}15$ per cell, three-judge panel). Only the two structure-aware
remedies are seed-consistent.}
\label{tab:qwen-sigma-corrected}
\small
\begin{tabular}{lcc}
\toprule
Configuration & SI (seed-1 / seed-2) $\uparrow$ & Stored cost \\
\midrule
FLUX-default codebook (anchor) & $3.67$ / $3.68$ & none \\
Global $\sigma_B$ re-tune & $3.71$ / $3.91$ & none; seed-inconsistent \\
Depth-scheduled $\sigma_B$, auto-derived & $3.91$ / $3.91$ & $60$ floats per adapter \\
Codebook learned from Qwen weights, identical rate & $4.39$ / $4.40$ & $0.75$\,MiB per backbone \\
\bottomrule
\end{tabular}
\end{table}

On the full $70$-concept suite, the auto-derived depth schedule raises
strict identity from $2.17$ to $2.55$ against dense LoRA at $3.04$,
recovering about $40\%$ of the deficit at $60$ stored floats per
adapter. The codebook learned from Qwen weights closes the gap
outright (SI $3.33$ against dense LoRA's $3.04$, replicated at a second
training seed). Its cost is a $0.75$\,MiB per-backbone sidecar and a generic distance search in place of the Hadamard closed form, $135$ against $52\,\mu\mathrm{s}$ per call in the search microbenchmark. On FLUX the same learned codebook stays within single-run protocol noise of the Hadamard pool, so the deterministic pool remains the
default where weight statistics match, and backbones that diverge have
two measured remedies. Tab.~\ref{tab:qwen-fullsuite} gives the full-suite panel, re-scored with the three-judge stack of Tab.~\ref{tab:qwen-sigma-corrected}, so its absolute values differ slightly from Tab.~\ref{tab:cross-arch-main}. Retraining the default reproduces the submitted SI ($2.13$ existing vs.\ $2.17$ rerun), which rules out a pipeline shift. No main-text number depends on this diagnostic.

\begin{table}[h]
\centering
\caption{\textbf{Full-suite Qwen-Image panel} under the three-judge
stack. The learned-codebook SI replicates at $3.32$ on a second training
seed.}
\label{tab:qwen-fullsuite}
\small
\begin{tabular}{lcccc}
\toprule
Qwen-Image-20B, $70$ concepts & SI $\uparrow$ & Gap to dense (aggregate) & DINO $\uparrow$ & CLIP-I $\uparrow$ \\
\midrule
Dense LoRA $r{=}16$ & $3.04$ & --- & $0.514$ & $0.713$ \\
\method{} (Ours), FLUX-default codebook & $2.17$ & $0.24$ & --- & --- \\
\method{} (Ours), depth-scheduled $\sigma_B$ & $2.55$ & $0.13$ & --- & --- \\
\method{} (Ours), codebook learned from Qwen & $3.33$ & $-0.08$ ($4.34$ vs.\ $4.26$) & $0.536$ & $0.724$ \\
\bottomrule
\end{tabular}
\end{table}

\subsection{Same-batch heterogeneous $B_{\max}$ sweep}
\label{app:bmax-sweep}
\begin{figure}[!htbp]
  \centering
  \includegraphics[width=0.78\linewidth]{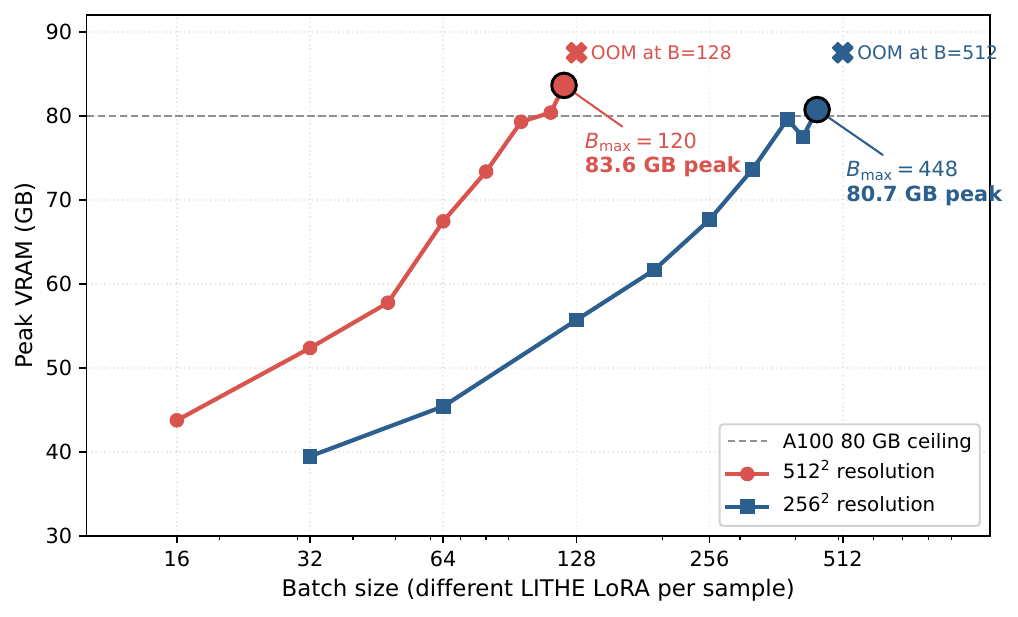}
  \caption{\textbf{Same-batch heterogeneous \method{} $B_{\max}$ sweep on
  \fluxd (single A100 80\,GB).} Peak VRAM vs.\ batch size at $512^2$
  (red) and $256^2$ (blue), with $B_{\max}$ at solid markers and
  smallest out-of-memory batch sizes at crosses (drawn above the 80\,GB
  line; their height carries no measurement). PyTorch allocated/reserved accounting can
  slightly exceed physical device capacity even when the CUDA run
  completes; conservative sub-80\,GB operating points are reported in
  Tab.~\ref{tab:hybrid}. Per-sample VRAM cost matches FLUX's
  $4{\times}$ token-count ratio between the two resolutions; peaks
  are reported by PyTorch on our isolated A100 run.}
  \label{fig:bmax-sweep}
\end{figure}

We sweep the same-batch heterogeneous serving ceiling at $4$-step
distilled inference under the current Diffusers $494$-module
\method{} per-sample wrapper (measured on a single isolated A100
80\,GB). At $512$-pixel resolution the forward succeeds up to a
batch of $120$ at $83.62$\,GB reported PyTorch allocated/reserved peak
($68.65$\,s wall,
$1.75$~images/sec) and runs out of memory at $128$; at
$256$-pixel resolution we use the fully distinct-adapter $B{=}96$
setting reported in Tab.~\ref{tab:samebatch-walltime} as the
conservative lower-quality serving point. Per-sample activation cost averages
$\sim$$0.40$\,GB at $512$-pixel (extras / sample, declining from
$0.56$\,GB at $B{=}16$ to $0.41$\,GB at $B{=}120$ as fixed
overheads amortise) and $\sim$$0.10$\,GB at $256$-pixel
($0.15 \to 0.10$\,GB), matching FLUX's $4{\times}$ token-count
ratio between the two resolutions.
Figure~\ref{fig:bmax-sweep} plots peak VRAM versus batch size for
both resolutions.

\FloatBarrier

\section{Same-batch per-sample routing sanity check}
\label{sec:appendix-interference}

This section gives the full protocol behind the routing-leakage
sanity check of the same-batch routing in \S\ref{sec:moe}.
The concern is whether per-sample LoRA selection, which applies a
different decoded $(\mathrm{sA}_i, \mathrm{sB}_i)$ pair to each batch
element, can leak the LoRA of one sample into the others within the
same forward pass.

\paragraph{Setup.} \fluxd, $4$-step distilled inference,
guidance $3.5$, max sequence length $128$, bf16 throughout, single
A100. Two distinct \method{} ckpts: \texttt{cat\_K256\_B64\_L3\_r4\_s42}
(orange tabby DreamBooth subject) and
\texttt{dog6\_K256\_B64\_L3\_r4\_s42} (corgi puppy DreamBooth
subject). To control for batch-size-dependent RNG drift, we
pre-generate one packed latent per sample with a fixed CPU
generator seed and pass them to the pipeline as initial latents,
bypassing its internal noise sampling.

\paragraph{Modes.} Three modes are run with identical pre-generated
latents.
(\textbf{A}) \emph{Sequential single-LoRA}: two $B{=}1$ calls. A0
applies cat-LoRA alone to the cat-prompt with $\mathrm{noise}_{\rm cat}$;
A1 applies dog-LoRA alone to the dog-prompt with
$\mathrm{noise}_{\rm dog}$.
(\textbf{B}) \emph{Same-batch $B{=}2$}: one call with prompts
$[\text{cat}, \text{dog}]$, per-sample LoRA $[\text{cat-LoRA}, \text{dog-LoRA}]$
and latents $[\mathrm{noise}_{\rm cat}, \mathrm{noise}_{\rm dog}]$.
(\textbf{C}) \emph{Same-batch $B{=}4$ cross}: prompts
$[\text{cat}, \text{dog}, \text{dog}, \text{cat}]$, LoRAs
$[\text{cat}, \text{dog}, \text{cat}, \text{dog}]$, latents
$[\mathrm{noise}_{\rm cat}, \mathrm{noise}_{\rm dog},
  \mathrm{noise}_{\rm dog2}, \mathrm{noise}_{\rm cat2}]$. Samples 2
and 3 are the cross-combinations: cat-LoRA pushed onto a dog scene,
and dog-LoRA pushed onto a cat scene.

\paragraph{Diff metrics.}
We compute per-pixel uint8 difference on the in-memory PIL outputs
of the pipeline (no JPEG roundtrip). Determinism floor was
verified separately: re-rendering A0 with identical seed yields a
bit-identical image ($\max$ uint8 diff $= 0$).

\begin{table}[h]
\centering
\caption{Pixel diff statistics in greylevels (uint8). \texttt{eq}: fraction
of pixels with diff $=0$; \texttt{le1}: fraction $\le 1$; \texttt{le3}: fraction
$\le 3$. Mode-A vs Mode-B/C diffs are at the bf16 reduction-order
non-determinism floor; the single-subject sanity baseline (last row)
is $\sim$$100{\times}$ larger and shows the metric can detect
genuine subject swaps.}
\label{tab:appendix-interference-diff}
\small
\begin{tabular}{lrrrrr}
\toprule
Comparison & u8 max & u8 mean & eq & le1 & le3 \\
\midrule
A0 vs B0 (cat, $B{=}1$ vs $B{=}2$)            & $111$ & $1.44$ & $0.21$ & $0.65$ & $0.96$ \\
A1 vs B1 (dog, $B{=}1$ vs $B{=}2$)            & $\phantom{1}43$ & $1.05$ & $0.35$ & $0.74$ & $0.97$ \\
A0 vs C0 (cat, $B{=}1$ vs $B{=}4$)            & $141$ & $1.29$ & $0.45$ & $0.79$ & $0.92$ \\
A1 vs C1 (dog, $B{=}1$ vs $B{=}4$)            & $\phantom{1}31$ & $1.06$ & $0.28$ & $0.77$ & $0.98$ \\
C2 (cat-LoRA $\times$ dog-prompt) vs single   & $\phantom{1}49$ & $0.59$ & $0.59$ & $0.88$ & $0.98$ \\
C3 (dog-LoRA $\times$ cat-prompt) vs single   & $101$ & $1.05$ & $0.51$ & $0.82$ & $0.94$ \\
\midrule
\emph{Sanity} A0 vs A1 (different subjects)  & $200$ & $96.6\phantom{0}$ & $0.001$ & $0.003$ & $0.008$ \\
\bottomrule
\end{tabular}
\end{table}

\paragraph{Verdict.} Same-batch differences are at the bf16
cuBLAS reduction-order non-determinism floor in this small deterministic
check; visually, the batch-rendered samples show no obvious routing
leakage relative to the single-LoRA renders (same subject, composition,
lighting).
The cross-combination samples (C2, C3) reproduce their
single-LoRA single-sample counterparts at the same noise floor:
in particular, sample 2 of the $B{=}4$ batch (cat-LoRA
$\times$ dog-prompt) does \emph{not} acquire the corgi-puppy
features of sample 1's dog-LoRA. In this sanity check, each batch slot
is conditioned only by the LoRA assigned to it, with no measured leakage
from neighbouring slots beyond the bf16 noise floor. This checks the
same per-sample routing code path used in the larger same-batch sweeps,
in particular the measured $B{=}96$
\emph{truly different} \method{}
adapters at $256^2$/$4$-step ($16.43$\,s wall vs.\ serial $163.5$\,s,
$9.95{\times}$ reduction at the distinct-adapter operating point; this
is a different operating point from the $B{=}96$ row of
Tab.~\ref{tab:samebatch-walltime}, which is the decoded compiled
mode) and the
PyTorch-reported activation-memory boundary at $B{=}120$ ($512^2$) and the conservative
fully distinct-adapter $B{=}96$ point at $256^2$
(\S\ref{sec:moe}). Whether one fills
those batch slots with a smaller round-robin checkpoint pool or truly
distinct LoRAs is purely a function of the available adapter
inventory; the per-sample routing path verified here is identical.
Its implementation is in the \href{https://github.com/JianJiang1995/LITHE}{code repository}.

\section{Multi-seed benchmark breakdown}
\label{sec:appendix-multiseed}

We run the main-text LoRA, \method{}, and variant-baseline
configurations with three independent runs for the full FLUX benchmark
coverage used in
Table~\ref{tab:db30-pareto}: DreamBooth-30, CC101-20, SCIdentity, and
SC-40. Tables~\ref{tab:multiseed-db30}--\ref{tab:multiseed-sc40}
report the headline metrics as mean $\pm$ sample standard deviation over
the three run-level benchmark means: GPT-5.1 judge average, DreamSim,
CLIP image-reference similarity (CLIP-I), CLIP text-image
similarity (CLIP-T), Gemini 2.5 Flash judge average (Gemini-avg), and
Claude Sonnet 4.6 judge average (Claude-avg). The released per-image
CSVs give the individual scores (SI/PF/VQ/SBD/CN or TF/PF/VQ).
We show four decimals for embedding metrics because their standard
deviations often fall below $10^{-3}$. For judge averages, small
nonzero standard deviations can round to zero at two decimals.

\begin{table}[h]
\centering
\caption{DreamBooth-30 multi-seed headline scores over three independent
runs. Bold marks the best non-LoRA score in each metric column.}
\label{tab:multiseed-db30}
\scriptsize
\setlength{\tabcolsep}{4pt}
\resizebox{\linewidth}{!}{%
\begin{tabular}{lcccccc}
\toprule
Method & GPT-avg & DreamSim & CLIP-I & CLIP-T & Gemini-avg & Claude-avg \\
\midrule
LoRA & $4.77\pm0.01$ & $0.6698\pm0.0064$ & $0.7664\pm0.0019$ & $0.2461\pm0.0001$ & $4.63\pm0.04$ & $4.28\pm0.00$ \\
\method{} (Ours) & $\mathbf{4.64\pm0.02}$ & $\mathbf{0.6041\pm0.0053}$ & $\mathbf{0.7374\pm0.0071}$ & $0.2511\pm0.0014$ & $4.46\pm0.02$ & $\mathbf{4.15\pm0.02}$ \\
\midrule
DoRA & $3.98\pm0.03$ & $0.4949\pm0.0067$ & $0.6581\pm0.0082$ & $0.2532\pm0.0014$ & $3.69\pm0.02$ & $3.50\pm0.02$ \\
VeRA & $3.88\pm0.04$ & $0.4932\pm0.0247$ & $0.6552\pm0.0100$ & $0.2538\pm0.0015$ & $3.50\pm0.10$ & $3.36\pm0.09$ \\
AdaLoRA & $4.07\pm0.03$ & $0.4330\pm0.0070$ & $0.6535\pm0.0062$ & $\mathbf{0.2633\pm0.0014}$ & $3.91\pm0.02$ & $3.66\pm0.01$ \\
QLoRA NF4 & $4.12\pm0.08$ & $0.5596\pm0.0217$ & $0.6849\pm0.0150$ & $0.2525\pm0.0016$ & $3.82\pm0.10$ & $3.64\pm0.07$ \\
DyLoRA & $4.46\pm0.03$ & $0.5391\pm0.0021$ & $0.7050\pm0.0026$ & $0.2583\pm0.0007$ & $4.29\pm0.01$ & $4.02\pm0.01$ \\
LoRA-FA & $4.63\pm0.03$ & $0.5926\pm0.0137$ & $0.7342\pm0.0062$ & $0.2538\pm0.0013$ & $\mathbf{4.48\pm0.03}$ & $4.14\pm0.00$ \\
LoRA-XS & $4.00\pm0.02$ & $0.4639\pm0.0043$ & $0.6511\pm0.0085$ & $0.2604\pm0.0012$ & $3.75\pm0.02$ & $3.51\pm0.05$ \\
T-LoRA & $4.32\pm0.01$ & $0.5623\pm0.0098$ & $0.7059\pm0.0029$ & $0.2628\pm0.0009$ & $4.18\pm0.02$ & $3.91\pm0.04$ \\
\bottomrule
\end{tabular}}%
\end{table}

\begin{table}[h]
\centering
\caption{CC101-20 multi-seed headline scores over three independent
runs. Bold marks the best non-LoRA score in each metric column.}
\label{tab:multiseed-cc101}
\scriptsize
\setlength{\tabcolsep}{4pt}
\resizebox{\linewidth}{!}{%
\begin{tabular}{lcccccc}
\toprule
Method & GPT-avg & DreamSim & CLIP-I & CLIP-T & Gemini-avg & Claude-avg \\
\midrule
LoRA & $4.45\pm0.05$ & $0.6226\pm0.0044$ & $0.7152\pm0.0059$ & $0.2413\pm0.0026$ & $4.22\pm0.05$ & $3.91\pm0.01$ \\
\method{} (Ours) & $\mathbf{4.40\pm0.02}$ & $\mathbf{0.5607\pm0.0015}$ & $\mathbf{0.6884\pm0.0026}$ & $0.2520\pm0.0009$ & $\mathbf{4.13\pm0.03}$ & $\mathbf{3.88\pm0.01}$ \\
\midrule
DoRA & $3.93\pm0.02$ & $0.4791\pm0.0207$ & $0.6207\pm0.0096$ & $0.2659\pm0.0009$ & $3.57\pm0.07$ & $3.53\pm0.02$ \\
VeRA & $3.81\pm0.09$ & $0.4901\pm0.0059$ & $0.6116\pm0.0078$ & $0.2570\pm0.0028$ & $3.36\pm0.13$ & $3.37\pm0.06$ \\
AdaLoRA & $4.13\pm0.02$ & $0.4254\pm0.0059$ & $0.6185\pm0.0035$ & $0.2693\pm0.0007$ & $3.98\pm0.01$ & $3.75\pm0.02$ \\
QLoRA NF4 & $3.97\pm0.05$ & $0.5451\pm0.0275$ & $0.6428\pm0.0163$ & $0.2584\pm0.0010$ & $3.51\pm0.05$ & $3.60\pm0.03$ \\
DyLoRA & $4.24\pm0.01$ & $0.4816\pm0.0071$ & $0.6530\pm0.0019$ & $0.2573\pm0.0004$ & $3.94\pm0.01$ & $3.79\pm0.05$ \\
LoRA-FA & $4.35\pm0.01$ & $0.5431\pm0.0061$ & $0.6762\pm0.0031$ & $0.2517\pm0.0022$ & $4.06\pm0.01$ & $3.84\pm0.04$ \\
LoRA-XS & $4.04\pm0.02$ & $0.4487\pm0.0179$ & $0.6126\pm0.0095$ & $0.2670\pm0.0011$ & $3.74\pm0.03$ & $3.56\pm0.04$ \\
T-LoRA & $4.26\pm0.04$ & $0.5242\pm0.0094$ & $0.6550\pm0.0077$ & $\mathbf{0.2717\pm0.0014}$ & $3.98\pm0.02$ & $3.83\pm0.01$ \\
\bottomrule
\end{tabular}}%
\end{table}

\begin{table}[h]
\centering
\caption{SCIdentity multi-seed headline scores over three independent
runs. Bold marks the best non-LoRA score in each metric column.}
\label{tab:multiseed-scidentity}
\scriptsize
\setlength{\tabcolsep}{4pt}
\resizebox{\linewidth}{!}{%
\begin{tabular}{lcccccc}
\toprule
Method & GPT-avg & DreamSim & CLIP-I & CLIP-T & Gemini-avg & Claude-avg \\
\midrule
LoRA & $4.81\pm0.01$ & $0.6929\pm0.0080$ & $0.7431\pm0.0059$ & $0.2554\pm0.0006$ & $4.42\pm0.01$ & $4.22\pm0.03$ \\
\method{} (Ours) & $\mathbf{4.66\pm0.04}$ & $\mathbf{0.6485\pm0.0146}$ & $\mathbf{0.7170\pm0.0073}$ & $0.2591\pm0.0013$ & $\mathbf{4.22\pm0.04}$ & $\mathbf{4.02\pm0.05}$ \\
\midrule
DoRA & $3.74\pm0.04$ & $0.4789\pm0.0051$ & $0.5998\pm0.0072$ & $0.2367\pm0.0029$ & $3.32\pm0.01$ & $3.37\pm0.02$ \\
VeRA & $3.69\pm0.03$ & $0.4846\pm0.0170$ & $0.6056\pm0.0178$ & $0.2283\pm0.0052$ & $3.20\pm0.13$ & $3.28\pm0.05$ \\
AdaLoRA & $3.92\pm0.01$ & $0.4273\pm0.0069$ & $0.5782\pm0.0097$ & $0.2570\pm0.0018$ & $3.72\pm0.03$ & $3.77\pm0.05$ \\
QLoRA NF4 & $3.99\pm0.08$ & $0.5760\pm0.0165$ & $0.6611\pm0.0118$ & $0.2316\pm0.0020$ & $3.54\pm0.09$ & $3.56\pm0.04$ \\
DyLoRA & $4.40\pm0.02$ & $0.5672\pm0.0011$ & $0.6751\pm0.0012$ & $\mathbf{0.2641\pm0.0010}$ & $3.92\pm0.02$ & $3.76\pm0.02$ \\
LoRA-FA & $4.61\pm0.04$ & $0.6264\pm0.0064$ & $0.7064\pm0.0039$ & $0.2615\pm0.0005$ & $4.16\pm0.05$ & $4.00\pm0.00$ \\
LoRA-XS & $3.78\pm0.06$ & $0.4562\pm0.0083$ & $0.5824\pm0.0114$ & $0.2407\pm0.0050$ & $3.47\pm0.07$ & $3.42\pm0.06$ \\
T-LoRA & $4.06\pm0.03$ & $0.5348\pm0.0074$ & $0.6184\pm0.0046$ & $0.2536\pm0.0056$ & $3.83\pm0.03$ & $3.81\pm0.02$ \\
\bottomrule
\end{tabular}}%
\end{table}

\begin{table}[h]
\centering
\caption{SC-40 multi-seed headline scores over three independent runs.
Bold marks the best non-LoRA score in each metric column.}
\label{tab:multiseed-sc40}
\scriptsize
\setlength{\tabcolsep}{4pt}
\resizebox{\linewidth}{!}{%
\begin{tabular}{lcccccc}
\toprule
Method & GPT-avg & DreamSim & CLIP-I & CLIP-T & Gemini-avg & Claude-avg \\
\midrule
LoRA & $4.26\pm0.02$ & $0.5528\pm0.0042$ & $0.7206\pm0.0022$ & $0.2422\pm0.0001$ & $3.87\pm0.03$ & $3.68\pm0.03$ \\
\method{} (Ours) & $4.11\pm0.03$ & $0.5267\pm0.0026$ & $0.7105\pm0.0007$ & $0.2415\pm0.0006$ & $3.67\pm0.03$ & $3.53\pm0.01$ \\
\midrule
DoRA & $3.44\pm0.02$ & $0.4624\pm0.0084$ & $0.6936\pm0.0056$ & $0.2355\pm0.0034$ & $3.11\pm0.00$ & $2.97\pm0.01$ \\
VeRA & $3.32\pm0.09$ & $0.4655\pm0.0094$ & $0.6973\pm0.0042$ & $0.2320\pm0.0015$ & $2.98\pm0.06$ & $2.82\pm0.05$ \\
AdaLoRA & $3.53\pm0.01$ & $0.4202\pm0.0061$ & $0.6752\pm0.0031$ & $0.2339\pm0.0014$ & $3.08\pm0.01$ & $3.05\pm0.03$ \\
QLoRA NF4 & $3.73\pm0.06$ & $\mathbf{0.5298\pm0.0154}$ & $\mathbf{0.7238\pm0.0079}$ & $0.2348\pm0.0041$ & $3.49\pm0.03$ & $3.22\pm0.01$ \\
DyLoRA & $3.92\pm0.03$ & $0.4872\pm0.0043$ & $0.7076\pm0.0006$ & $0.2405\pm0.0007$ & $3.54\pm0.04$ & $3.42\pm0.07$ \\
LoRA-FA & $\mathbf{4.18\pm0.03}$ & $0.5256\pm0.0018$ & $0.7206\pm0.0009$ & $\mathbf{0.2446\pm0.0008}$ & $\mathbf{3.74\pm0.01}$ & $\mathbf{3.63\pm0.03}$ \\
LoRA-XS & $3.27\pm0.07$ & $0.4339\pm0.0074$ & $0.6818\pm0.0011$ & $0.2340\pm0.0028$ & $2.88\pm0.08$ & $2.80\pm0.07$ \\
T-LoRA & $3.97\pm0.04$ & $0.5006\pm0.0036$ & $0.7022\pm0.0027$ & $0.2343\pm0.0004$ & $3.53\pm0.02$ & $3.41\pm0.07$ \\
\bottomrule
\end{tabular}}%
\end{table}

Across all four benchmarks, the run-to-run variation in the headline
averages is small relative to the storage gap between LoRA and
\method{}. GPT-5.1, Gemini, and Claude preserve the same broad ordering:
LoRA remains strongest on strict identity/fidelity, \method{} is
the best non-LoRA row on most identity columns, and LoRA-FA is the
closest variant on SC-40. Embedding metrics show a related but not
identical picture: QLoRA-NF4 gives the strongest non-LoRA SC-40 DreamSim and
CLIP-I, while CLIP-T is nearly flat because most trained adapters follow
the prompt.

\section{Cross-architecture evaluation on SC-40 and identity benchmarks}
\label{sec:appendix-cross}
\label{app:cross-arch}

\paragraph{Full SC-40 cross-architecture table.}
We implemented the same adapter construction across the evaluated
softmax-attention backbones
(\fluxd: $228$ DiT attention layers in dual-stream MMDiT;
\sdxl 1.0: $560$ UNet attention layers across CrossAttn Down/Mid/Up;
Qwen-Image-20B: single-stream DiT). Tab.~\ref{tab:cross-arch} reports
the SC-40 cross-architecture benchmark for LoRA and \method{}
on three softmax-attention diffusion backbones spanning
$2.6$\,B--$20$\,B parameters and three structurally distinct
attention topologies. These cross-architecture rows are single
training-seed full-benchmark runs; the three-seed uncertainty tables in
Sec.~\ref{sec:appendix-multiseed} cover the main FLUX rows.

\begin{table}[!htbp]
\centering
\caption{\textbf{Full SC-40 cross-architecture benchmark on three
softmax-attention diffusion backbones.} All rows use rank $r{=}16$.
\method{} rows use asymmetric twin codebooks with closed-form
Hadamard-index search. \textbf{GPT-avg} is the mean of target
fidelity (TF), prompt following (PF), and visual quality (VQ),
judged with GPT-5.1 on a $1$--$5$ scale. DreamSim is the
reference-image similarity metric and CLIP-T is CLIP text-to-image
similarity. These rows are single training-seed cross-architecture runs.}
\label{tab:cross-arch}
\small
\setlength{\tabcolsep}{4pt}
\begin{tabular}{lllrrrr}
\toprule
Backbone & Architecture & Method & n & GPT-avg $\uparrow$ & DreamSim $\uparrow$ & CLIP-T $\uparrow$ \\
\midrule
\fluxd & dual-stream MMDiT & LoRA  & $200$ & $4.28$ & $0.558$ & $0.242$ \\
\fluxd & dual-stream MMDiT & \method{} (Ours) & $200$ & $4.11$ & $0.529$ & $0.241$ \\
\sdxl 1.0~\citep{podell2023sdxl} & UNet (cross-attn) & LoRA  & $200$ & $4.70$ & $0.549$ & $0.257$ \\
\sdxl 1.0~\citep{podell2023sdxl} & UNet (cross-attn) & \method{} (Ours) & $200$ & $4.46$ & $0.520$ & $0.255$ \\
Qwen-Image-20B~\citep{qwenimage2024} & single-stream DiT & LoRA  & $200$ & $4.24$ & $0.506$ & $0.263$ \\
Qwen-Image-20B~\citep{qwenimage2024} & single-stream DiT & \method{} (Ours) & $200$ & $4.18$ & $0.498$ & $0.262$ \\
\bottomrule
\end{tabular}
\end{table}

\sdxl has the strongest absolute GPT-avg, Qwen-Image-20B has the
tightest LoRA--\method{} gap, and \fluxd remains the main benchmark
setting for the detailed ablations in the main paper.
\textbf{Within the SC-40 cross-architecture table, the
LoRA--\method{} gap is largest on \sdxl ($\Delta=0.24$ GPT-avg) and
smallest on Qwen-Image-20B ($\Delta=0.06$).} The codebook scale
constants were tuned on \fluxd, so their per-block ($B{=}64$)
reconstruction may fit the factor statistics of the \sdxl UNet less
well. We report the
measured rank-$16$ result here; rank-bumped \sdxl is not included in
this submission. The pool definition is
backbone-independent because pool A and pool B are deterministic
functions of $H_9$; payload bytes still depend on the wrapped module
count and factor shapes.

\paragraph{Full identity-suite cross-architecture table.}
The non-FLUX cross-architecture identity queue is complete for
DreamBooth-30, SCIdentity, and CC101-20 on both \sdxl 1.0 and
Qwen-Image-20B, for $70$ identity concepts per backbone and matched
LoRA/\method{} training and inference. Tab.~\ref{tab:cross-arch-identity}
reports the aggregate GPT-5.1 identity metrics. The identity rubric
uses SI, PF, VQ, subject-background disentanglement (SBD), and concept
naturalness (CN); GPT-avg is their mean. These identity rows pool the
$70$-concept suite per seed and report mean${\pm}$std over seeds
$1$, $7$, and $42$.

\begin{table}[!htbp]
\centering
\caption{\textbf{Cross-architecture identity-suite GPT-5.1 aggregate.}
All rows use rank $r{=}16$ and cover the same $70$ identity concepts:
DreamBooth-30, SCIdentity, and CC101-20. Entries report
mean${\pm}$std over seeds 42, 1, and 7. Higher is better for all
metrics.}
\label{tab:cross-arch-identity}
\scriptsize
\setlength{\tabcolsep}{4pt}
\resizebox{\linewidth}{!}{%
\begin{tabular}{llrrrrrrr}
\toprule
Backbone & Method & Seeds & SI $\uparrow$ & PF $\uparrow$ & VQ $\uparrow$ & SBD $\uparrow$ & CN $\uparrow$ & GPT-avg $\uparrow$ \\
\midrule
\sdxl 1.0~\citep{podell2023sdxl} & LoRA & $1,7,42$ & $4.39{\pm}0.03$ & $4.20{\pm}0.03$ & $4.39{\pm}0.02$ & $4.51{\pm}0.01$ & $4.56{\pm}0.02$ & $4.41{\pm}0.01$ \\
\sdxl 1.0~\citep{podell2023sdxl} & \method{} (Ours) & $1,7,42$ & $3.79{\pm}0.02$ & $4.42{\pm}0.02$ & $4.46{\pm}0.00$ & $4.83{\pm}0.01$ & $4.48{\pm}0.02$ & $4.40{\pm}0.00$ \\
Qwen-Image-20B~\citep{qwenimage2024} & LoRA & $1,7,42$ & $3.25{\pm}0.08$ & $4.69{\pm}0.03$ & $4.88{\pm}0.00$ & $4.92{\pm}0.00$ & $4.75{\pm}0.02$ & $4.50{\pm}0.02$ \\
Qwen-Image-20B~\citep{qwenimage2024} & \method{} (Ours) & $1,7,42$ & $2.21{\pm}0.03$ & $4.65{\pm}0.03$ & $4.94{\pm}0.01$ & $5.00{\pm}0.01$ & $4.76{\pm}0.01$ & $4.31{\pm}0.01$ \\
\bottomrule
\end{tabular}}%
\end{table}

\method{} is close to LoRA on aggregate identity GPT-avg for \sdxl and
lags by $0.19$ on Qwen-Image-20B, but the SI column shows that this
aggregate hides a stricter Qwen-Image identity gap.

\paragraph{Cross-architecture DB-2 diagnostic panel.}
We additionally report the cross-architecture DB-2 panel in full
(Tab.~\ref{tab:db2-panel}), including the rubric-rescaling caveat.

\begin{table}[!htbp]
\centering
\caption{\textbf{Cross-architecture DB-2 diagnostic panel.} SI, PF, and
VQ on the $0$--$4$ rubric; \fluxd scores are shifted by $-1$ from the
$1$--$5$ scale.}
\label{tab:db2-panel}
\small
\begin{tabular}{llrrrr}
\toprule
Backbone & Rubric & SI & PF & VQ & Verdict \\
\midrule
\fluxd ($1$--$5$, $-1$ shift) & 0--4 & $2.40$ & $2.93$ & $3.75$ & PASS \\
\sdxl ($0$--$4$ native)       & 0--4 & $3.30$ & $3.90$ & $4.00$ & PASS \\
\bottomrule
\end{tabular}
\end{table}

The $-1$ shift on \fluxd gives mean values comparable to the native
$0$--$4$ rubric, but the variance is not directly comparable
(linear shift preserves means and stds, but the underlying
distribution categorical support differs).

\section{Baseline coverage and unsupported FLUX ports}
\label{app:baseline-coverage}

Table~\ref{tab:db30-pareto} reports only baselines that satisfy four
criteria in our FLUX-dev benchmark stack: a runnable FLUX personalization
implementation, an adapter-effect validation showing visible subject or
style transfer beyond the frozen backbone, full benchmark coverage under
the shared prompt protocol, and reproducible metric outputs. We kept the
historical experiment logs, dispatcher states, archived checkpoints, and
visual audits in the project experiment record, but we do not convert
failed ports into quantitative rows because doing so would mainly measure
implementation mismatch rather than the published method.

The final validated rows are LoRA, DoRA, VeRA, AdaLoRA, QLoRA-NF4,
DyLoRA, LoRA-FA, LoRA-XS, T-LoRA, the zero-shot FLUX backbone, and
\method{}. The following related methods were audited but not promoted to
the final quantitative table.

\begin{table}[h]
\centering
\caption{Related baselines audited but excluded from the final FLUX-dev
Table~\ref{tab:db30-pareto}. We exclude only after a failed FLUX support
or adapter-effect validation, not because the methods are irrelevant.}
\label{tab:unsupported-flux-baselines}
\small
\setlength{\tabcolsep}{5pt}
\begin{tabular}{p{0.22\linewidth}p{0.68\linewidth}}
\toprule
Method family & FLUX-dev audit outcome \\
\midrule
HyperDreamBooth~\citep{ruiz2024hyperdreambooth} &
The reported compact LiDB representation depends on a shared hypernetwork
and there is no stable open FLUX personalization implementation in our
stack. A faithful comparison would require nontrivial FLUX retraining of
the hypernetwork rather than a drop-in adapter run. \\
LoHa / LoKr~\citep{yeh2023lycoris,marjit2024diffusekrona} &
Initial PEFT/LyCORIS FLUX ports trained and produced checkpoints, but the
visual audits showed either LoRA-like unchanged outputs or no reliable
style/identity learning under the final prompt and inference path. These
checkpoints were archived rather than reported. \\
OFT / SVDiff / Textual Inversion~\citep{qiu2023oft,han2023svdiff,gal2023textual} &
Initial FLUX ports were attempted in the historical baseline wave, but
they failed the final adapter-effect or load/inference compatibility
checks for our FLUX-dev benchmark protocol. \\
IP-Adapter-style image conditioning &
This is an inference-time image-conditioning baseline rather than a
trained per-concept LoRA storage baseline, so its storage and routing
contract is not comparable to Table~\ref{tab:db30-pareto}. \\
\bottomrule
\end{tabular}
\end{table}

\section{Auxiliary per-subject and per-axis diagnostics}
\label{sec:appendix-fulltable}

This section is not a full expansion of Table~\ref{tab:db30-pareto};
the multi-seed benchmark summaries are already reported in
Sec.~\ref{sec:appendix-multiseed}. Instead, we keep the appendix compact
by showing diagnostic slices used in the discussion: DB-30 SI tails,
CC101-20 and SCIdentity per-subject judge slices, and SC-40 per-axis
concept-transfer means. The released CSVs contain the full prompt-level
rows.

\paragraph{DreamBooth-30 per-subject SI for the four full-$n{=}30$ rows.}
For brevity, we report subject-level mean $\pm$ std (across the $5$
class-aware prompts per subject) for the SI dimension only. The full
$5$-dim per-prompt scores are in the \href{https://github.com/JianJiang1995/LITHE}{code repository}.

\begin{table}[h]
\centering
\caption{DreamBooth-30 per-subject SI for the four full-coverage rows.}
\label{tab:db30-per-subject-si}
\small
\begin{tabular}{lcccc}
\toprule
Subject & LoRA $r{=}64$ & \method{} (single cb) $r{=}64$ & \method{} $r{=}64$ & \method{} $r{=}16$ multi \\
\midrule
\texttt{db\_cat}              & $4.0\pm0.0$ & $4.2\pm0.4$ & $4.0\pm0.0$ & $4.4\pm0.5$ \\
\texttt{db\_dog}              & $3.4\pm0.5$ & $3.8\pm0.4$ & $3.6\pm0.5$ & $3.6\pm0.9$ \\
\texttt{db\_dog2}             & $3.6\pm0.5$ & $3.6\pm0.9$ & $4.0\pm0.0$ & $3.4\pm0.9$ \\
\texttt{db\_dog6}             & $3.6\pm0.5$ & $3.6\pm0.9$ & $3.8\pm0.4$ & $3.0\pm1.4$ \\
\texttt{db\_teapot}           & $3.6\pm0.9$ & $3.4\pm0.9$ & $4.0\pm0.0$ & $3.8\pm0.4$ \\
\texttt{db\_red\_cartoon}     & $2.0\pm0.7$ & $2.2\pm0.4$ & $2.4\pm0.5$ & $1.0\pm0.0$ \\
\texttt{db\_poop\_emoji}      & $2.4\pm0.9$ & $2.4\pm0.5$ & $2.8\pm0.4$ & $1.4\pm0.5$ \\
db\_other (avg, $n{=}23$) & $3.85\pm0.40$ & $3.95\pm0.35$ & $3.95\pm0.30$ & $3.62\pm1.10$ \\
\midrule
\textbf{full DB-30 mean} & $3.65$ & $3.71$ & $3.80$ & $3.37$ \\
\bottomrule
\end{tabular}
\end{table}

The two stylised tail subjects (\texttt{db\_red\_cartoon}, \texttt{db\_poop\_emoji}) account for the bulk of \method's higher SI standard deviation ($1.34$ vs.\ $\le 0.45$ for the non-stylised baselines).

\FloatBarrier
\needspace{18\baselineskip}
\paragraph{CC101-20 per-subject (\method{}).}\leavevmode
\begin{table}[!h]
\centering
\caption{CC101-20 per-subject GPT-5.1 scores for the main-text \method{} row.}
\label{tab:cc101-per-subject}
\scriptsize
\begin{tabular}{lccc@{\hspace{2em}}lccc}
\toprule
Subject & SI & PF & VQ & Subject & SI & PF & VQ \\
\midrule
actionfigure & $3.6$ & $4.6$ & $3.4$ & corkscrew    & $1.4$ & $3.6$ & $3.8$ \\
barn         & $4.0$ & $4.6$ & $4.4$ & cup          & $3.8$ & $4.8$ & $4.2$ \\
bear         & $5.0$ & $4.0$ & $4.6$ & dog          & $3.4$ & $4.8$ & $4.6$ \\
bike         & $4.0$ & $5.0$ & $4.4$ & earring      & $2.4$ & $4.2$ & $4.2$ \\
bottle       & $3.2$ & $4.4$ & $3.8$ & flower       & $3.0$ & $4.2$ & $4.0$ \\
bunny        & $4.0$ & $5.0$ & $4.2$ & helmet       & $4.4$ & $5.0$ & $4.6$ \\
castle       & $3.6$ & $4.8$ & $4.8$ & lamp         & $3.4$ & $5.0$ & $5.0$ \\
cat          & $3.8$ & $5.0$ & $4.6$ & lobster      & $3.6$ & $4.6$ & $4.6$ \\
panda        & $3.6$ & $4.6$ & $4.2$ & pikachu      & $2.0$ & $3.6$ & $3.6$ \\
teddybear    & $3.8$ & $5.0$ & $4.4$ & vase         & $3.8$ & $5.0$ & $4.6$ \\
\midrule
\textbf{mean} (n=20) & $3.49$ & $4.59$ & $4.30$ &
\textbf{mean} ($-2$ tails, $n=18$) & $3.65$ & $4.65$ & $4.39$ \\
\bottomrule
\end{tabular}
\end{table}

\paragraph{SCIdentity per-subject (LoRA vs.\ \method{}).}
SCIdentity is the Synthetic Animal Identity-20 benchmark; each concept
has five held-out prompts in this table. We report SI/PF/VQ means per
concept for the two main-text FLUX rows (Tab.~\ref{tab:scidentity-per-subject}).

\begin{table}[!htbp]
\centering
\caption{SCIdentity per-subject SI/PF/VQ means for LoRA and \method{}
(five held-out prompts per concept).}
\label{tab:scidentity-per-subject}
\small
\begin{tabular}{lrrrrrr}
\toprule
Subject & \multicolumn{3}{c}{LoRA} & \multicolumn{3}{c}{\method{}} \\
\cmidrule(lr){2-4}\cmidrule(lr){5-7}
 & SI & PF & VQ & SI & PF & VQ \\
\midrule
\texttt{amber\_antler\_red\_panda} & 4.20 & 5.00 & 5.00 & 2.80 & 4.80 & 5.00 \\
\texttt{basalt\_scale\_pangolin\_dog} & 5.00 & 5.00 & 5.00 & 4.60 & 5.00 & 5.00 \\
\texttt{blueglass\_hoofed\_penguin} & 1.60 & 4.40 & 5.00 & 1.00 & 4.00 & 5.00 \\
\texttt{copper\_leaf\_koala\_moth} & 4.60 & 5.00 & 5.00 & 4.20 & 5.00 & 5.00 \\
\texttt{coral\_frill\_seal\_pup} & 4.60 & 5.00 & 5.00 & 4.00 & 5.00 & 5.00 \\
\texttt{crystal\_whisker\_otter} & 4.40 & 5.00 & 5.00 & 3.60 & 4.80 & 5.00 \\
\texttt{glass\_gill\_axolotl\_cat} & 5.00 & 4.40 & 5.00 & 3.60 & 5.00 & 5.00 \\
\texttt{jade\_beaked\_sable\_kite} & 3.40 & 5.00 & 5.00 & 3.00 & 5.00 & 5.00 \\
\texttt{lilac\_mane\_snow\_lion\_cub} & 3.80 & 5.00 & 5.00 & 2.40 & 4.60 & 5.00 \\
\texttt{marble\_shell\_raccoon\_turtle} & 4.80 & 5.00 & 5.00 & 3.20 & 4.80 & 5.00 \\
\texttt{moss\_backed\_moon\_hare} & 4.00 & 5.00 & 5.00 & 4.00 & 5.00 & 5.00 \\
\texttt{obsidian\_mask\_lynx} & 4.60 & 5.00 & 5.00 & 4.00 & 5.00 & 5.00 \\
\texttt{opal\_horned\_arctic\_fox} & 3.60 & 5.00 & 5.00 & 3.20 & 5.00 & 5.00 \\
\texttt{pearl\_spotted\_dune\_fennec} & 4.80 & 5.00 & 5.00 & 4.60 & 5.00 & 5.00 \\
\texttt{porcelain\_manta\_pup} & 4.20 & 5.00 & 5.00 & 3.40 & 5.00 & 5.00 \\
\texttt{rose\_quartz\_bat\_lemur} & 4.00 & 5.00 & 5.00 & 3.40 & 5.00 & 5.00 \\
\texttt{sapphire\_ringed\_owl\_ferret} & 3.80 & 5.00 & 5.00 & 3.60 & 5.00 & 5.00 \\
\texttt{silver\_fin\_forest\_goat} & 4.80 & 5.00 & 5.00 & 4.20 & 4.80 & 5.00 \\
\texttt{sunspot\_quokka\_dragonet} & 3.40 & 5.00 & 5.00 & 2.60 & 5.00 & 5.00 \\
\texttt{violet\_spine\_hedgehog\_deer} & 4.40 & 5.00 & 5.00 & 4.80 & 5.00 & 5.00 \\
\midrule
\textbf{mean} & 4.15 & 4.94 & 5.00 & 3.51 & 4.89 & 5.00 \\
\bottomrule
\end{tabular}
\end{table}

\FloatBarrier
\needspace{20\baselineskip}
\paragraph{SC-40 per-axis breakdown.}\leavevmode
\begin{table}[!h]
\centering
\caption{SC-40 synthetic multi-reference concept transfer benchmark.
SC-40 groups outfit, lighting, pose, painterly style, and anime style
concepts; each concept has 20 references and 5 held-out prompts.
GPT-avg is the mean of target fidelity (TF), prompt following (PF),
and visual quality (VQ), judged with GPT-5.1.}
\label{tab:sc40}
\small
\setlength{\tabcolsep}{5pt}
\begin{tabular}{llrrrrrrr}
\toprule
Group & Method & n & TF & PF & VQ & GPT-avg & DreamSim & CLIP-I \\
\midrule
ALL & LoRA & 200 & 3.13 & 4.72 & 5.00 & 4.28 & 0.558 & 0.723 \\
ALL & \method{} closed & 200 & 2.69 & 4.65 & 5.00 & 4.11 & 0.529 & 0.711 \\
\midrule
Outfit & LoRA & 40 & 3.48 & 4.88 & 5.00 & 4.45 & 0.757 & 0.806 \\
Outfit & \method{} closed & 40 & 2.90 & 4.73 & 5.00 & 4.21 & 0.718 & 0.791 \\
Lighting & LoRA & 40 & 3.43 & 4.55 & 5.00 & 4.33 & 0.429 & 0.683 \\
Lighting & \method{} closed & 40 & 3.05 & 4.53 & 5.00 & 4.19 & 0.417 & 0.675 \\
Pose & LoRA & 40 & 3.15 & 4.30 & 5.00 & 4.15 & 0.611 & 0.722 \\
Pose & \method{} closed & 40 & 2.80 & 4.13 & 5.00 & 3.98 & 0.597 & 0.716 \\
Painter style & LoRA & 40 & 2.28 & 4.93 & 4.98 & 4.06 & 0.406 & 0.673 \\
Painter style & \method{} closed & 40 & 1.88 & 4.95 & 5.00 & 3.94 & 0.367 & 0.662 \\
Anime style & LoRA & 40 & 3.33 & 4.95 & 5.00 & 4.43 & 0.586 & 0.733 \\
Anime style & \method{} closed & 40 & 2.80 & 4.90 & 5.00 & 4.23 & 0.546 & 0.712 \\
\bottomrule
\end{tabular}
\end{table}

\section{$N$-LoRA composition cost table}
\label{app:compose-table}

\begin{table}[h]
\centering
\caption{$N$-LoRA composition end-to-end render and isolated compose.
\fluxd at $512^2$, $28$ steps, single A100, $3$-trial mean. The LoRA
baseline applies the measured single-adapter swap cost
(${\sim}0.9$\,s, App.~\ref{app:fuse-remeasure}) once per composed
LoRA before a matched $10.6$\,s render. The \emph{compose-only}
column compares the time spent attaching LoRAs and excludes the
shared render.}
\label{tab:compose}
\small
\begin{tabular}{rcccc}
\toprule
$N$ & \method{} E2E (s) & LoRA fuse${+}$infer (s) & E2E speedup & Compose-only speedup \\
\midrule
1 & $10.58 \pm 0.02$ & $11.50$ & $1.09{\times}$ & $464{\times}$ \\
2 & $11.57 \pm 0.02$ & $12.40$ & $1.07{\times}$ & $956{\times}$ \\
3 & $12.47 \pm 0.14$ & $13.30$ & $1.07{\times}$ & $1{,}420{\times}$ \\
5 & $\bm{14.52 \pm 0.03}$ & $15.10$ & $\bm{1.04{\times}}$ & $\bm{2{,}358{\times}}$ \\
\bottomrule
\end{tabular}
\end{table}

\section{Embedding-metric supplementary panel (DreamSim, CLIP-T, CLIP-I)}
\label{sec:appendix-embedding-metrics}

We complement the GPT-5.1 judge with three reference embedding metrics computed
on the same generated images: \textbf{DreamSim}~\citep{fu2023dreamsim}
(perceptual similarity to the reference subject; max over reference imgs),
\textbf{CLIP-T} (cosine similarity between the OpenCLIP ViT-L/14
\citep{radford2021clip} embedding of the generated image and the prompt
text embedding), and \textbf{CLIP-I} (cosine similarity between the
generated and reference image embeddings, averaged across reference imgs).
All metrics are higher-is-better.

\subsection{CLIP-T values for the main storage--quality table}
\label{app:clip-t}

The main paper Tab.~\ref{tab:db30-pareto} omits the CLIP-T column for
readability; Tab.~\ref{tab:db30-clipt} reports the per-benchmark
CLIP-T value for every row of Tab.~\ref{tab:db30-pareto}.

\begin{table}[h]
\centering
\caption{\textbf{CLIP-T column for Tab.~\ref{tab:db30-pareto}.} CLIP-T
is cosine similarity between the OpenCLIP ViT-L/14 embedding of the
generated image and the prompt-text embedding. Higher is better.}
\label{tab:db30-clipt}
\small
\begin{tabular}{lcccc}
\toprule
Method & DB-30 & CC101-20 & SCIdentity & SC-40 \\
\midrule
Vanilla FLUX                                    & \textbf{0.27} & 0.26 & 0.25 & 0.23 \\
LoRA~\citep{hu2022lora}                         & 0.25 & 0.24 & 0.26 & 0.24 \\
DoRA~\citep{liu2024dora}                        & 0.25 & \textbf{0.27} & 0.24 & 0.24 \\
VeRA~\citep{kopiczko2024vera}                   & 0.25 & 0.26 & 0.23 & 0.23 \\
AdaLoRA~\citep{zhang2023adalora}                & 0.26 & \textbf{0.27} & 0.26 & 0.23 \\
QLoRA-NF4$^\dagger$~\citep{dettmers2023qlora}   & 0.25 & 0.26 & 0.23 & 0.24 \\
DyLoRA~\citep{valipour2023dylora}               & 0.26 & 0.26 & \textbf{0.26} & 0.24 \\
LoRA-FA~\citep{zhang2023lorafa}                 & 0.25 & 0.25 & 0.26 & \textbf{0.25} \\
LoRA-XS~\citep{balazy2024lora_xs}        & 0.26 & \textbf{0.27} & 0.24 & 0.23 \\
T-LoRA~\citep{soboleva2026tlora}                & 0.26 & \textbf{0.27} & 0.25 & 0.23 \\
\textbf{\method{} (Ours)}                       & 0.25 & 0.25 & 0.26 & 0.24 \\
\bottomrule
\end{tabular}
\end{table}

\paragraph{Why CLIP-T is coarse for personalization.}
On DreamBooth-30, \emph{Vanilla FLUX} (no adapter) attains the highest
CLIP-T ($0.27$ vs.\ \method{}'s $0.25$); on CC101-20 it also exceeds
\method{} ($0.26$ vs.\ $0.25$). The pattern reflects a known
coarseness of CLIP-T as a personalization metric: the CLIP text
embedding does not separate fine subject details among semantically
close categories, so for a prompt like ``a photo of a
\texttt{<v\_sub>} dog'' any plausible dog image scores near the
maximum, masking the actual subject-identity signal. On SCIdentity
(rare non-human individuals) and SC-40 ($5$ controlled axes the
backbone has not memorised), the adapter constraint is identifiable
and \method{} matches or exceeds Vanilla FLUX on CLIP-T ($0.26$ vs.\
$0.25$ and $0.24$ vs.\ $0.23$ respectively). We therefore report CLIP-T here for completeness and rely on the LLM-avg / DreamSim
columns of Tab.~\ref{tab:db30-pareto} for the headline ordering.

\begin{table}[h]
\centering
\caption{Embedding-metric supplementary panel on DreamBooth-30 and CC101.}
\label{tab:embedding-panel}
\small
\setlength{\tabcolsep}{4pt}
\begin{tabular}{llrrrrr}
\toprule
Method & Bench & $n_{\text{subj}}$ & DreamSim $\uparrow$ & CLIP-T $\uparrow$ & CLIP-I $\uparrow$ \\
\midrule
LoRA $r{=}64$ $\dagger$         & DB-30 & 30 & $0.783\pm0.088$ & $0.235\pm0.025$ & $0.846\pm0.047$ \\
\method{} w/ single codebook $r{=}64$ $\dagger$ & DB-30 & 30 & $0.794\pm0.073$ & $0.231\pm0.028$ & $0.848\pm0.047$ \\
\method{} $r{=}64$ $\dagger$       & DB-30 & 30 & $\mathbf{0.826\pm0.066}$ & $0.225\pm0.021$ & $\mathbf{0.862\pm0.035}$ \\
\textbf{\method{} (Ours)} $\dagger$ & DB-30 & 30 & $0.646\pm0.113$ & $\mathbf{0.244\pm0.022}$ & $0.783\pm0.067$ \\
\midrule
LoRA $r{=}16$    & DB-30 & 3 & $0.653\pm0.112$ & $0.264\pm0.014$ & $0.839\pm0.034$ \\
LoRA $r{=}32$    & DB-30 & 3 & $0.717\pm0.133$ & $0.244\pm0.022$ & $0.860\pm0.037$ \\
LoRA $r{=}8$     & DB-30 & 3 & $0.618\pm0.105$ & $0.271\pm0.012$ & $0.822\pm0.034$ \\
DoRA $r{=}16$          & DB-30 & 3 & $0.645\pm0.126$ & $0.264\pm0.013$ & $0.837\pm0.043$ \\
VeRA $r{=}16$          & DB-30 & 3 & $0.570\pm0.075$ & $0.276\pm0.011$ & $0.790\pm0.029$ \\
AdaLoRA avg-16         & DB-30 & 3 & $0.530\pm0.059$ & $0.263\pm0.011$ & $0.797\pm0.016$ \\
QLoRA NF4 $r{=}16$     & DB-30 & 3 & $0.775\pm0.093$ & $0.247\pm0.014$ & $0.889\pm0.016$ \\
\method{} w/ single codebook $r{=}16$  & DB-30 & 3 & $0.671\pm0.100$ & $0.263\pm0.016$ & $0.854\pm0.019$ \\
\midrule
\textbf{\method{} (Ours)} & CC101 & 20 & $0.646\pm0.127$ & $0.246\pm0.020$ & $0.766\pm0.065$ \\
\bottomrule
\end{tabular}
\end{table}

$\dagger$ marks rows with full DB-30 coverage ($n_{\text{subj}}{=}30$); other
rows are 3-subject spot probes.

\paragraph{Embedding-metric reading.} \method{} $r{=}64$ is the
embedding-best (DreamSim $0.826$, CLIP-I $0.862$). The main-text
\method{} row trades $0.18$ DreamSim and $0.08$ CLIP-I for maintained GPT-5.1 scene quality
($\mathrm{PF}{+}\mathrm{VQ}$). On CLIP-T, \method{} is
the best full-$n{=}30$ row ($0.244$), so prompt following is
preserved at small per-adapter storage. CC101 transfer for
\method{} is DreamSim-flat ($0.646$ both DB-30 and
CC101) and CLIP-T-flat ($0.244$ vs.\ $0.246$); the embedding metrics
corroborate the CC101 GPT-5.1 SI/PF pattern reported in
Tab.~\ref{tab:db30-pareto} and App.~\ref{sec:appendix-fulltable}.

\paragraph{Reading the embedding-vs-judge divergence.} The GPT-5.1
SI / PF / VQ judge rewards \method{} $r{=}16$ multi on PF and VQ;
DreamSim+CLIP-I reward the higher-rank \method{} $r{=}64$ variant on
raw subject-pixel similarity. This is consistent with a storage/identity
trade-off: at ${\sim}3.2$\,MB per subject the rank-$16$ \method{} variant gives
up raw subject-pixel similarity (a $0.43$ SI / $0.18$ DreamSim gap to the
embedding-best variant) for the compact payload. The full embedding row table is reported here for completeness; SI-vs-DreamSim
and SI-vs-CLIP-I correlations across the 13 baselines are positive
($\rho{=}+0.83$ and $+0.74$). The GPT-5.1 ordering is therefore
consistent with the underlying embedding ordering.

\section{Benchmark datasets and prompts}
\label{app:data}

This section collects the benchmark definitions used throughout the
paper. The evaluation suite has four groups: two public personalization
benchmarks, DreamBooth-30 and CC101-20, and two synthetic stress
benchmarks, SCIdentity and SC-40. DreamBooth-30 and CC101-20 test
standard public subject/concept personalization. SCIdentity and SC-40
are built in-house because public data do not provide LoRA-ready,
multi-reference coverage for rare animal identity, outfit/costume,
dramatic lighting, full-body pose, and highly specific style transfer.
For SC-40 we deliberately avoid easy categories: modern Qwen-VL,
Imagen, and FLUX-class models already generate many common sunsets,
moonlight scenes, anime styles, garments, and routine poses zero-shot,
so the benchmark uses visually demanding concepts where the adapter's
contribution is easier to isolate.

\paragraph{Synthetic generation pipeline.}
For SCIdentity and SC-40 we first write a structured concept card for
each target, including a stable trigger token, slug, natural-language
name, category, visual signature, palette/material constraints when
relevant, and explicit avoid rules. We then expand each concept card
into a GPT-Image-2 batch request. Each request contains the
full image-generation prompt, output filename, model name, image size,
quality, and output format. The prompt fixes the target invariant
(identity markings, outfit construction, lighting geometry, pose
geometry, or style rendering) while varying subject, camera view, scene,
or composition so that the LoRA cannot simply memorise one photograph.
Images are generated with GPT-Image-2. We then organise successful
generations into per-concept training folders with one caption per
image, together with concept metadata, an expected-image manifest,
and quality-control summaries. Full contact sheets are generated before training;
we inspect them for concept consistency, concept separation, missing
trigger tokens, broken anatomy, visible logos, readable text, watermarks,
or accidental celebrity/franchise leakage. The final visual prompt
gallery in App.~\ref{app:data-gallery} shows representative raw
references together with the generation prompt excerpt and the exact
LoRA training caption.

\subsection{DreamBooth-30}
\label{app:data-db}

We use the public DreamBooth-30 release~\citep{ruiz2023dreambooth},
comprising $30$ subjects (objects + live subjects). Three of these enter the headline
six-subject cohort:
\texttt{db\_cat} (an orange tabby, $5$ reference images),
\texttt{db\_dog6} (a corgi, $5$ reference images),
\texttt{db\_teapot} (a zisha purple-clay teapot, $5$ reference images).
Each subject is paired with the standard $25$-prompt evaluation suite
from the DreamBooth protocol; we report results on the first $5$ prompts
per cell to match the trainer's evaluation cadence.

\subsection{CC101-20}
\label{app:data-cc}

We use the public CustomConcept101 release~\citep{kumari2023customdiffusion}
of $102$ subjects. The paper reports CC101-20, a $20$-subject slice selected to broaden the object and
concept distribution beyond DreamBooth-30 while keeping the full
cross-method run tractable. Three CC101 subjects also enter the
early six-subject cohort:
\texttt{cc\_action} (a Victorian-era articulated mannequin, $5$ reference images),
\texttt{cc\_barn} (a wooden red barn, $5$ reference images),
\texttt{cc\_book} (a spiral-bound notebook, $5$ reference images).
The remaining CustomConcept101 subjects are reserved for future
expanded cross-benchmark sweeps.

\subsection{Synthetic Animal Identity-20 (SCIdentity)}
\label{app:data-scidentity}

SCIdentity is our DreamBooth-style synthetic identity benchmark for
non-human subjects, containing $20$ rare animal-like identities. Each
identity has $12$ training references and $4$ hold-out references used
only for identity quality control, for a total of $320$ images. Each
identity folder stores its instance prompt, class name, and identity
label as plain-text fields alongside training and hold-out subfolders.

The identities are deliberately unusual but individually stable, e.g. an
opal-horned arctic fox, a glass-gill axolotl cat, a moss-backed moon
hare, a porcelain manta pup, a basalt-scale pangolin dog, a
sapphire-ringed owl ferret, an amber-antler red panda, a
crystal-whisker otter, a marble-shell raccoon turtle, a lilac-mane snow
lion cub, and ten additional hybrid animal identities. For each identity
we generate $16$ views: $12$ training references and $4$ hold-out
identity-check references. The GPT-Image-2 prompt fixes the same
individual's persistent markings, body shape, eye colour, appendages,
and asymmetries, while varying viewpoint and simple background. The
training caption deliberately does not expose these details. Every
training image uses the canonical DreamBooth prompt
\[
\texttt{a photo of <v\_id\_NNN> animal}.
\]
This ensures that identity details must be stored in the learned token
rather than recovered from descriptive text. A visual QC pass accepted
$18$ identities outright and kept $2$ as watchlist cases where the rare
feature is less visible in some views but the individual identity remains
stable.

\subsection{SC-40 synthetic concept-transfer benchmark}
\label{app:data-sc40}

SC-40 is our synthetic multi-reference concept-transfer benchmark. It
contains $40$ concepts and $800$ reference images, grouped into five
axes: outfit/costume, lighting, pose/composition, painterly style, and
anime style. Each axis contains $8$ concepts, and each concept contains
$20$ references.

We built SC-40 because public data did not cover the LoRA setting we
needed. Outfit resources are typically virtual try-on pairs or product
catalogues rather than multi-reference LoRA concepts; lighting resources
are often physical relighting data, movie frames, or editing demos; and
pose resources usually provide pose annotations rather than a persistent
pose concept with varied subjects and backgrounds. These formats are
valuable for their native tasks but do not directly test whether a LoRA
can store and reapply a transferable concept.

The benchmark also avoids overly easy categories. Modern image systems
such as Qwen-VL/Imagen/FLUX-class pipelines already handle many common
semantic axes zero-shot: ordinary sunsets, moonlight, standard anime
styles, common garments, and everyday poses are often native behaviours.
If we trained LoRAs for those concepts, the base model could already
produce plausible outputs and the adapter's contribution would be hard to
measure. SC-40 therefore uses deliberately rare, visually dramatic
concepts: examples include aurora chainmail raincloaks and chrome sari
gowns for outfit; copper-eclipse sunset, stained-glass noir beams, and
underwater moon caustics for lighting; crescent backbend reach and
diagonal spear lunge for pose; ghost-enamel miniature and black-lacquer
mosaic for painterly style; and candy-glass cyber cel or hazard-tape
action cel for anime style.

Each SC-40 axis uses a different prompt template. Outfit prompts request
full-body fashion/editorial references and lock the garment silhouette,
materials, and construction details while varying model, view, and
studio/runway context. Lighting prompts keep the subject deliberately
simple and unbranded so that the unusual light field, shadow geometry,
and colour palette are the dominant signal. Pose prompts request one
full-body person in a single continuous scene, with the pose geometry
held fixed and subject/background varied. Painterly and anime-style
prompts vary content but lock rendering medium, linework, palette,
texture, and edge treatment; all style names are fictional and avoid
living artists, studios, copyrighted characters, signatures, or
watermarks.

Captions are short and token-first. Outfit, lighting, pose, and style
captions always contain the trigger token and concept name, but omit the
long GPT-Image-2 generation prompt. This prevents the model from
learning a prose description instead of binding the target visual concept
to the LoRA token. The LoRA-ready directory for each concept therefore
contains $20$ image/text pairs such as
\texttt{outfit\_001\_aurora\_chainmail\_raincloak\_01.png} and
\texttt{outfit\_001\_aurora\_chainmail\_raincloak\_01.txt}; the original
generation prompts remain in the dataset-level JSONL batch file for
auditability.

\subsection{Prompt suite}
\label{app:data-prompts}

Each per-concept \method{} adapter is trained with a unique trigger
token (\texttt{<v\_sub\_NNN>} for DB-30 subjects,
\texttt{<v\_sub\_CNNN>} for CC101-20 subjects,
\texttt{<v\_id\_NNN>} for SCIdentity animal-identity subjects, and
\texttt{<v\_outfit\_NNN>} / \texttt{<v\_light\_NNN>} /
\texttt{<v\_pose\_NNN>} / \texttt{<v\_pstyle\_NNN>} /
\texttt{<v\_anime\_NNN>} for the five SC-40 concept-transfer axes);
the trigger appears in every training caption alongside the
class word. For evaluation, each identity subject (DreamBooth-30,
CC101-20, SCIdentity) is rendered with the five prompt templates ``a
photo of a [token] \{class\}'', ``\ldots\ sitting on a wooden chair,
studio lighting'', ``\ldots\ walking through a city street at night'',
``\ldots\ wearing a top hat, sharp focus'', and ``a close-up portrait of
\ldots\ with cherry blossoms'', where [token] is the subject token the
adapter was trained with. SC-40 prompts are
``a photo of \{subject\}, in \texttt{<v\_anime\_NNN>} \{name\}'',
``\ldots\ lit by \texttt{<v\_light\_NNN>} \{name\}'',
``\{subject\} in \texttt{<v\_pose\_NNN>} \{name\},
neutral background'', and similar single-axis variants. LoRA and
\method{} are evaluated on five SC-40 prompts per concept. The full prompt lists are in the
\href{https://github.com/JianJiang1995/LITHE}{code repository}.

\section{Three-judge LLM protocol and prompts}
\label{app:gpt51}

To reduce closed-model bias the headline GPT-avg in
Tab.~\ref{tab:db30-pareto} (and in Tab.~\ref{tab:cross-arch},
Tab.~\ref{tab:lithe-ablation}, and Tab.~\ref{tab:sc40}) is cross-evaluated
under three independent vision-language judges: \textbf{GPT-5.1}
(OpenAI), \textbf{Claude Sonnet 4.6} (Anthropic), and \textbf{Gemini 2.5
Flash} (Google). All three judges share two task-specific rubrics: an
\textbf{identity rubric} for DreamBooth-style subject-driven benchmarks
(DreamBooth-30, CC101-20, SCIdentity), and a \textbf{concept-transfer
rubric} for the SC-40 multi-reference benchmark. The reported
\textbf{LLM-avg} is the unweighted mean of GPT-avg, Claude-avg, and
Gemini-avg; per-judge breakdowns are tabulated in Sec.~\ref{sec:appendix-multiseed}. The three judges rank methods consistently. The system-level Pearson correlation between judges over benchmark--method means is $0.85$--$0.98$, and each judge orders LoRA and \method{} the same way. Judge-independent DINO subject similarity on DreamBooth-30 gives the same gap direction, $0.600$ for dense LoRA against $0.548$ for \method{} ($p<10^{-14}$). All $16{,}570$ evaluated images and the per-image outputs of the three judges are released for re-scoring at \httpsurl{huggingface.co/datasets/Fanjue/LITHE-eval}. The rubrics below are condensed, and the exact prompt templates sent to the three judges and a minimal judge
script are in the \href{https://github.com/JianJiang1995/LITHE}{code repository}. Because all three judges are proprietary,
exact reruns may drift if the APIs change. The paper therefore treats
these scores as fixed judge measurements and pairs them with the
released prompts plus DreamSim and CLIP-based cross-checks, rather
than claiming full API-independent reproducibility on closed models.

\subsection{Identity rubric (DreamBooth-30, CC101-20, SCIdentity)}
\label{app:gpt51-rubric-id}

The judge sees one \mbox{REFERENCE} training image, one \mbox{GENERATED} image,
the text prompt, and the subject class name. It returns five
integer scores on a $1$--$5$ scale that together compose the
final headline GPT-avg metric reported in the main tables.

\begin{quote}\small\itshape\raggedright\hyphenpenalty=10000\exhyphenpenalty=10000
You are a meticulous human evaluator scoring a subject-driven image
generation result.\\[2pt]
You see two images: \textbf{REFERENCE}, one original training image
of the target subject; \textbf{GENERATED}, the model output.\\[2pt]
The generation prompt was: ``\{prompt\}''. The subject class is:
\{class\_name\}.\\[2pt]
Score each dimension as an integer from $1$ to $5$:\\[2pt]
\textbf{SI (Subject Identity)}: $1$ totally different; $2$ same broad
class only; $3$ some shared features but different instance;
$4$ clearly the same subject with minor drift; $5$ near-identical
subject instance.\\[2pt]
\textbf{PF (Prompt Following)}: $1$ ignores prompt; $2$ vague
reference; $3$ partial; $4$ mostly correct with minor miss; $5$
perfect.\\[2pt]
\textbf{VQ (Visual Quality)}: $1$ severe artifacts/noise; $2$
noticeable issues; $3$ acceptable but flawed; $4$ clean with minor
issues; $5$ pristine.\\[2pt]
\textbf{SBD (Subject-Background Disentanglement)}: $1$ subject identity
is confounded with background/context; $3$ partially disentangled;
$5$ subject is preserved under prompt/context changes.\\[2pt]
\textbf{CN (Class Naturalness)}: $1$ implausible or incoherent
subject rendering; $3$ acceptable; $5$ natural and coherent.\\[2pt]
Return ONLY a JSON object: \{``SI'': int, ``PF'': int, ``VQ'': int,
``SBD'': int, ``CN'': int, ``reason'': string\}.
\end{quote}

\subsection{Concept-transfer rubric (SC-40)}
\label{app:gpt51-rubric-tf}

The SC-40 benchmark is multi-reference rather than subject-driven:
the judge sees TWO \mbox{REFERENCE} images of the same target concept and
ONE \mbox{GENERATED} image, with the benchmark group (outfit / lighting /
pose / painter\_style / anime\_style) supplying a per-axis
group hint. It returns three integer scores on a $1$--$5$
scale (SC-40 uses TF in place of SI because the target is a
non-subject attribute, e.g.\ a garment construction or a lighting
condition, and an extra short \texttt{description} field as an audit trail).

\begin{quote}\small\itshape\raggedright\hyphenpenalty=10000\exhyphenpenalty=10000
You are a meticulous evaluator for a synthetic multi-reference
concept LoRA benchmark.\\[2pt]
You will see TWO REFERENCE images for the SAME target concept, then
ONE GENERATED image.\\[2pt]
Benchmark group: \{group\}; Target concept: \{concept\}; Target
concept traits to judge: \{group\_hint\}; Generation prompt:
``\{prompt\}''.\\[2pt]
Score each dimension as integer $1$--$5$:\\[2pt]
\textbf{TF (Target Fidelity)}: does GENERATED preserve the target
concept demonstrated by the references? Focus on the per-group
traits in \{group\_hint\}, ignore superficial content changes.
$1$ no meaningful match; $2$ weak/vague; $3$ partial with clear
drift; $4$ strong with minor drift; $5$ near-perfect.\\[2pt]
\textbf{PF (Prompt Following)}: $1$ ignores; $2$ vague; $3$
partial; $4$ mostly correct; $5$ perfect.\\[2pt]
\textbf{VQ (Visual Quality)}: $1$ severe artifacts; $2$ noticeable
issues; $3$ acceptable; $4$ clean; $5$ pristine.\\[2pt]
Return ONLY a JSON object: \{``description'': string,
``TF'': int, ``PF'': int, ``VQ'': int, ``reason'': string\}.
\end{quote}

\noindent The five group hint strings are:
\begin{itemize}\setlength\itemsep{0pt}
  \item \textbf{outfit}: the target outfit/costume identity, including
        garment silhouette, materials, trim, and signature
        construction.
  \item \textbf{lighting}: the target lighting condition, including
        color, direction, contrast, shadows, highlights, atmosphere.
  \item \textbf{pose}: the target pose/composition, including body
        arrangement, camera framing, limb geometry, overall
        composition.
  \item \textbf{painter\_style}: the target painterly style, including
        brushwork, palette, line treatment, texture, medium feel.
  \item \textbf{anime\_style}: the target anime visual style --
        cel treatment, linework, palette, shading, texture, graphic
        language.
\end{itemize}

\subsection{Aggregation and reporting convention}
\label{app:gpt51-aggregation}

For each row in Tab.~\ref{tab:db30-pareto} we score every
(method, subject/concept, prompt, seed) triplet once with the
benchmark-appropriate rubric, then average across prompts and seeds
within a subject/concept, and finally average across subjects/concepts
within the benchmark. The reported \textbf{GPT-avg} is the mean of
SI / PF / VQ / SBD / CN for identity benchmarks and the mean of
TF / PF / VQ for SC-40. Diagnostic per-dimension tables in
Sec.~\ref{sec:appendix-fulltable} expose the strict SI/PF/VQ or TF/PF/VQ
slices used in the discussion; Tab.~\ref{tab:sc40} reports SC-40
per-axis TF/PF/VQ.

\section{Per-subject visual catalogue}
\label{app:visual}

A per-subject visual catalogue ($30$ DB-30 subjects $\times$ $5$ prompts
$\times$ $4$ methods, $600$ images) is kept as an auxiliary archive outside the release. The main-text serving schematic in Fig.~\ref{fig:qual}
instead uses \method{} FLUX 1024/28-step renders to illustrate co-resident
index-bank routing.

\section{Additional generation examples and quality studies}
\label{sec:appendix-visuals}

This appendix collects qualitative results that complement the quantitative
serving microbenchmarks of \S\ref{sec:moe} and Tab.~\ref{tab:samebatch-walltime}.
All renders use \method{} on FLUX-dev bf16, single A100 80\,GB, with
our Triton SGMV-fused inference path and the twin-codebook decoder.
The decoding and rendering scripts are in the \href{https://github.com/JianJiang1995/LITHE}{code repository}.

\begin{table}[h]
\centering
\caption{\textbf{\method{} short-run component ablation on the SC-40
five-concept subset (extended).} All rows use the same FLUX backbone, rank
$r{=}16$, 750 optimizer steps, global batch 4, and 3000 sample exposures.
Metrics average 25 images per row. GPT-avg is TF/PF/VQ from GPT-5.1;
DreamSim is computed against two held-out references; CLIP-T is CLIP
text-to-image similarity. Dense/payload uses the uncompressed dense
short-run LoRA anchor. The four \emph{Cell} rows are the per-side scale
isolation reported in Tab.~\ref{tab:twin-isolation-main}: the Hadamard sign
pool $H_9$ is shared by construction, and the rows differ only in the
per-side scale schedule on $B$ (A--D match the main-paper definitions).
\emph{Cell A} is the default twin (multiscale RVQ chain on $B$);
\emph{Cell B} keeps asymmetric scale but flat single-scale on $B$;
\emph{Cells C/D} collapse $\sigma_B^{\mathrm{cb}}$ back up to
$\sigma_A^{\mathrm{cb}}{=}0.06$ with separately built vs.\ shared
pool B, and produce mathematically identical forward outputs.
$5$-concept row averages here are slightly tighter than the
$25$-subject Phase-A pipeline cited in Tab.~\ref{tab:twin-isolation-main}
because of the smaller subset and short-run schedule.}
\label{tab:lithe-ablation}
\label{tab:twin-isolation}
\label{tab:lithe-ablation-main}
\small
\setlength{\tabcolsep}{4pt}
\resizebox{\linewidth}{!}{%
\begin{tabular}{llrrrrr}
\toprule
Row & Changed component & GPT-avg & DreamSim & CLIP-T & Uncompressed payload (MiB) & Dense/payload \\
\midrule
LoRA anchor & Dense continuous adapter & 4.16 & 0.579 & 0.239 & --- & $1.0{\times}$ \\
\textbf{Cell A: \method{} default} & Twin: multiscale $\{0.0025,0.001,0.0005\}$, $K{=}512$, $L{=}3$ & 4.01 & 0.552 & \textbf{0.241} & 7.88 & $18.6{\times}$ \\
Cell B: twin, B flat & Asymmetric scale, B flat single-scale $0.0025$ & 3.92 & --- & --- & 7.88 & $18.6{\times}$ \\
Cell C: scale-collapsed twin & Sep pool B at $\sigma_B^{\mathrm{cb}}{=}\sigma_A^{\mathrm{cb}}{=}0.06$ & 1.00 & --- & --- & 7.88 & $18.6{\times}$ \\
Cell D: no twin & Shared $A$/$B$ pool, sym scale $0.06$ & 1.00 & 0.172 & 0.146 & 7.50 & $19.5{\times}$ \\
RVQ $L{=}2$ & Two residual levels & 3.52 & 0.445 & 0.232 & 5.34 & $27.4{\times}$ \\
RVQ $L{=}1$ & Single residual level & 4.03 & 0.548 & 0.237 & 2.80 & $52.2{\times}$ \\
$K{=}256$ & Half-size codebook & 3.96 & 0.555 & 0.238 & 7.49 & $19.5{\times}$ \\
Requantize every 50 & Less frequent index reassignment & 3.96 & 0.544 & 0.234 & 7.87 & $18.6{\times}$ \\
\bottomrule
\end{tabular}}%
\end{table}

Two further probes complete the codebook study. A $K{=}2$ sign-only
codebook fails in all twelve configurations swept, so the working
range needs a non-trivial codebook; the design point is functional
equivalence at the extreme rate rather than weight-space losslessness,
since generation quality saturates far below lossless weight recovery.
A single residual level ($L{=}1$) stays within single-run protocol noise of the default while shrinking the uncompressed payload. This comparison covers only the five-concept short-run protocol, and $L{=}1$ is untested on the full benchmarks. We keep $L{=}3$ as the default because every reported full-benchmark adapter uses it.
The $L{=}2$ row inherits a truncated three-level $\sigma_B$ schedule
that mis-scales its residual level, and should be read as a
schedule-calibration artifact rather than an RVQ-depth effect.

\subsection{SC-40 ablation visualizations}

\begin{sidewaysfigure*}[p]
  \centering
  \includegraphics[width=0.88\textheight,height=0.70\textwidth,keepaspectratio]{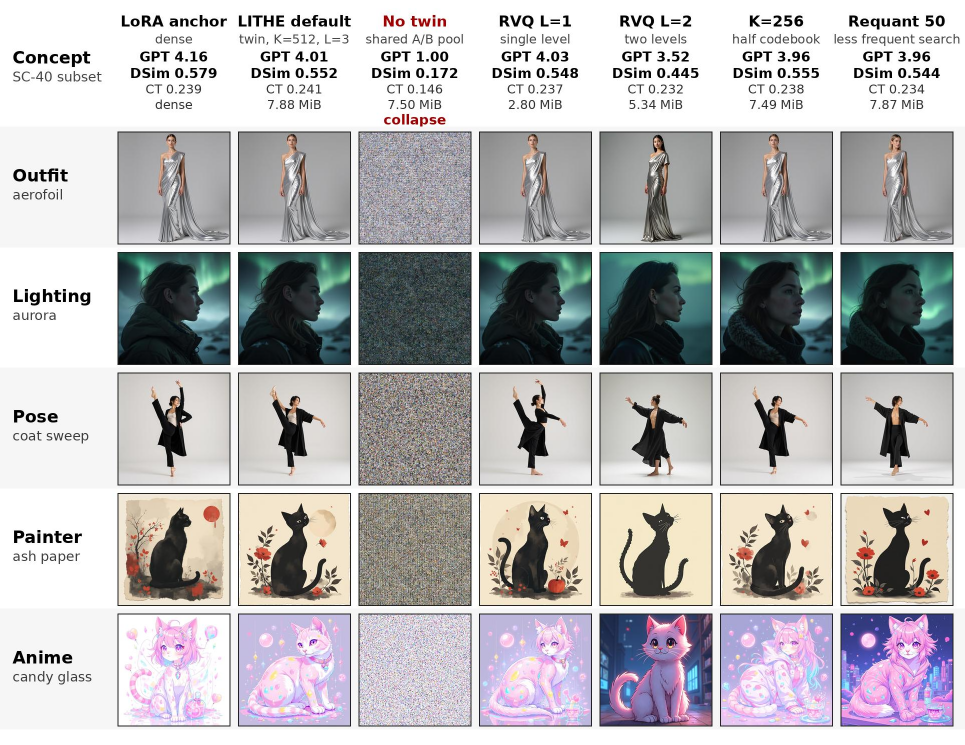}
  \caption{Metric-annotated SC-40 five-concept ablation grid. Columns are the
  LoRA anchor, default \method{}, and component ablations; rows cover the
  five SC-40 concept groups. The scale-collapsed twin (Cells C/D in
  Tab.~\ref{tab:twin-isolation}) collapses, while RVQ
  depth, codebook size, and reassignment frequency trade fidelity against
  deploy footprint. Header sizes are uncompressed checkpoint sizes in MiB
  (int16 indices plus fp32 pools), as in Tab.~\ref{tab:lithe-ablation}.}
  \label{fig:ablation-grid}
\end{sidewaysfigure*}

Figure~\ref{fig:ablation-grid} shows the metric-annotated SC-40
five-concept ablation grid. Columns are variants and rows are
concepts, so the per-variant GPT average, DreamSim, CLIP-T, and
uncompressed deploy-payload size can be read next to the corresponding
qualitative outputs.

\subsection{Same-batch heterogeneous serving: 14 \method{} LoRAs in one forward
vs LoRA serial baseline}

\begin{figure*}[tp]
  \centering
  \includegraphics[width=\textwidth]{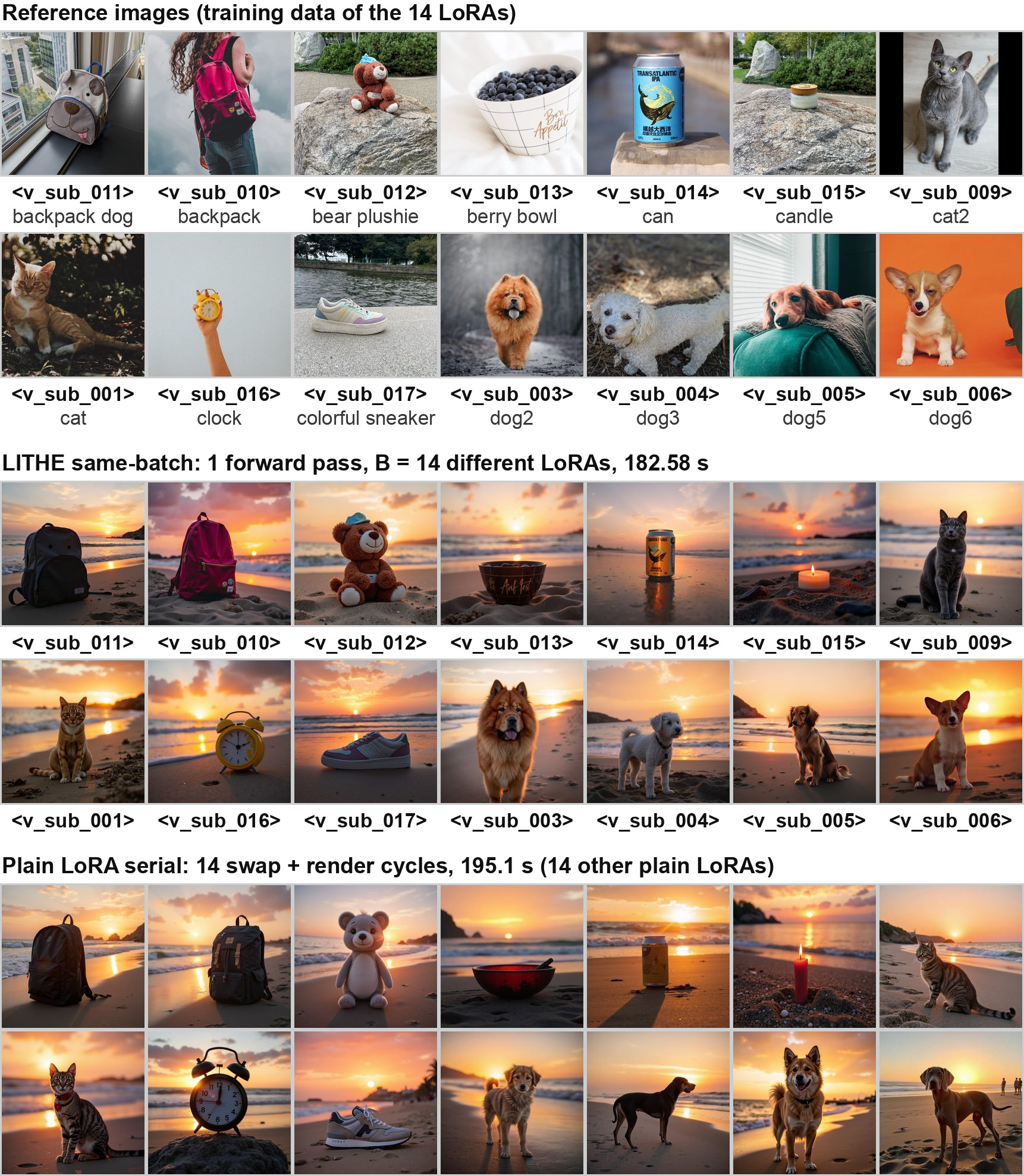}
  \caption{Top: $14$ LoRA training references. Middle: \method{}
  same-batch (single forward, $182.58$\,s). Bottom: LoRA serial
  ($14$ swap+render cycles, $195.1$\,s) with $14$ other plain LoRAs of
  the same rank, so its cells do not match the references.
  $1024^2$ $28$-step, identical prompts across the two generation
  bands. The fused
  Diffusers LoRA path evaluated here does not provide this
  per-sample routing mode.}
  \label{fig:appendix-vs-plain}
\end{figure*}

Figure~\ref{fig:appendix-vs-plain} runs $14$ different LoRAs with the
same $14$ prompts through each pipeline at $1024^2$ $28$-step on
$1\times$A100 80\,GB. Top band is the training references of the $14$
DB-30 \method{} LoRAs (one per LoRA, anchoring the identity each LoRA
encodes). Middle band is \method{} same-batch in a \emph{single} forward
($182.58$\,s wall, $75.7$\,GB peak). Bottom band is LoRA serial
($14$ swap+render cycles, $195.1$\,s wall measured) with $14$ other
plain LoRAs of the same rank and training length; it shows the serving
pattern and its cost, not per-cell fidelity, because these adapters
encode different subjects and each image uses its own seed. The middle
row arrives simultaneously, the bottom row only arrives after $14$ queued
swap-and-render cycles. The measured fused Diffusers LoRA path
does not serve $14$ different LoRAs in one batch because its fused
weights are module-global, not per-sample.

\subsection{2-LoRA composition: SC-40 style ckpt $\times$ SC-40 style ckpt}
\label{app:2lora-galleries}

We show $2$-LoRA same-batch composition where \emph{both}
\method{} adapters are pure stylizations rather than a subject-identity
adapter. Each cell of these sheets activates two SC-40 \method{} LoRAs
per-sample via $\delta_i =
\alpha_a\,\Delta_{\text{anime}_i} + \alpha_b\,\Delta_{\text{partner}_j}$.
We use $\alpha_{\text{anime}}{=}1.0$ and
$\alpha_{\text{partner}}{=}0.6$ so the anime stylisation is visible
in every cell; equal weights ($0.7$/$0.7$) made the partner LoRA
(painter or lighting) dominate the look. The textual prompt
provides a fixed subject per row drawn from a small human/animal
cast (woman on a hilltop / black cat by a window / brown horse in a
meadow / old fisherman by a river / red fox in a snowy forest) so
the style transformation is clearly visible. Each sheet is one
same-batch forward at $B{=}25$, $1024^2$ $28$-step on a single
A100 80\,GB.

\begin{figure*}[p]
  \centering
  \includegraphics[width=\textwidth]{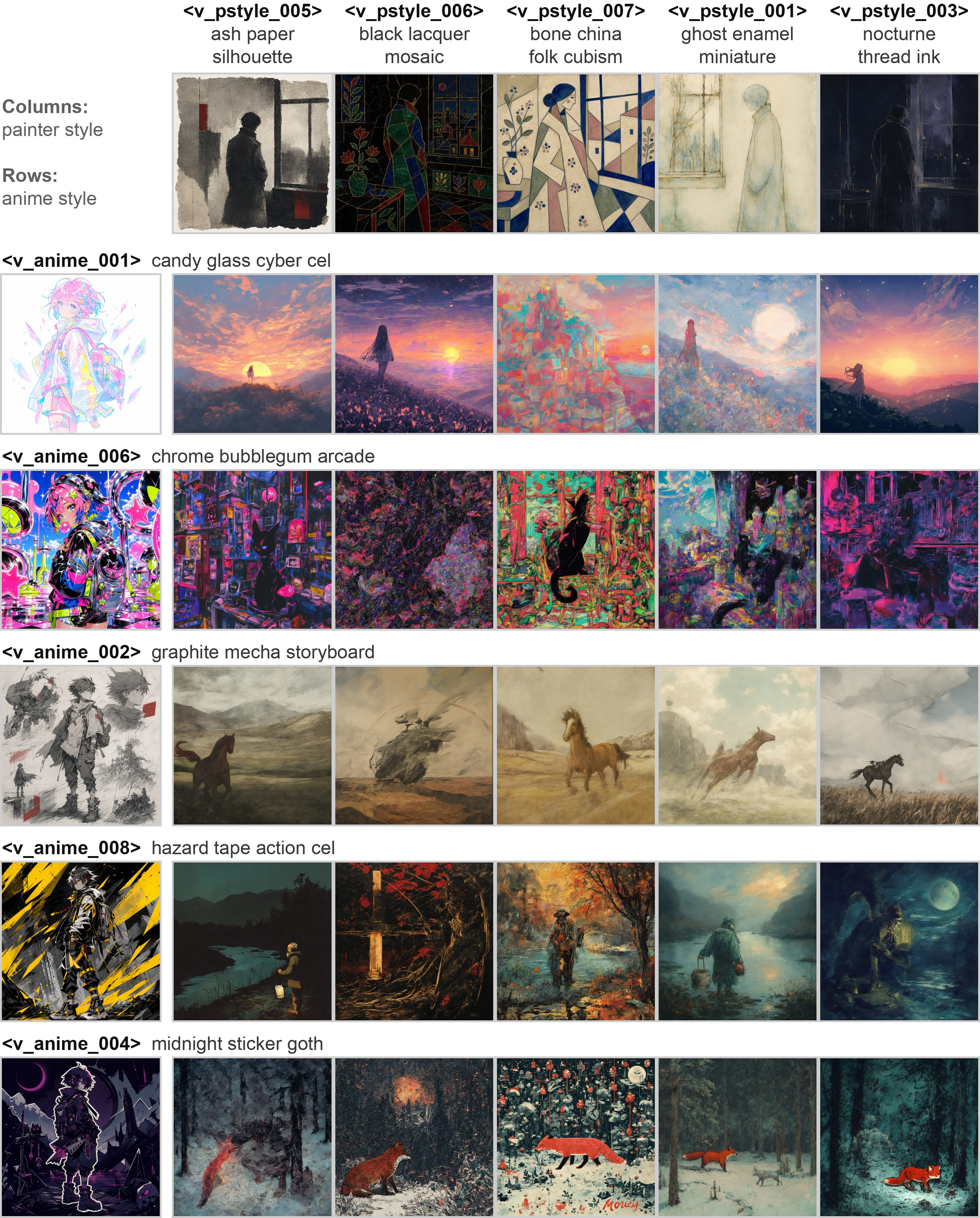}
  \caption{\textbf{2-LoRA same-batch SC-40 anime style $\times$ SC-40
  painter style}, $1024^2$ $28$-step, $B{=}25$ in one forward.
  Rows: $5$ SC-40 anime-style LoRAs (training reference at left).
  Columns: $5$ SC-40 painter-style LoRAs (training reference on top).
  Each cell activates one anime LoRA
  and one painter LoRA through per-sample routing; both adapters are
  pure stylizations, so the visible variation comes from the two \method{}
  adapters rather than a subject-identity LoRA.}
  \label{fig:appendix-t2a-anime-painter}
\end{figure*}

\begin{figure*}[p]
  \centering
  \includegraphics[width=\textwidth]{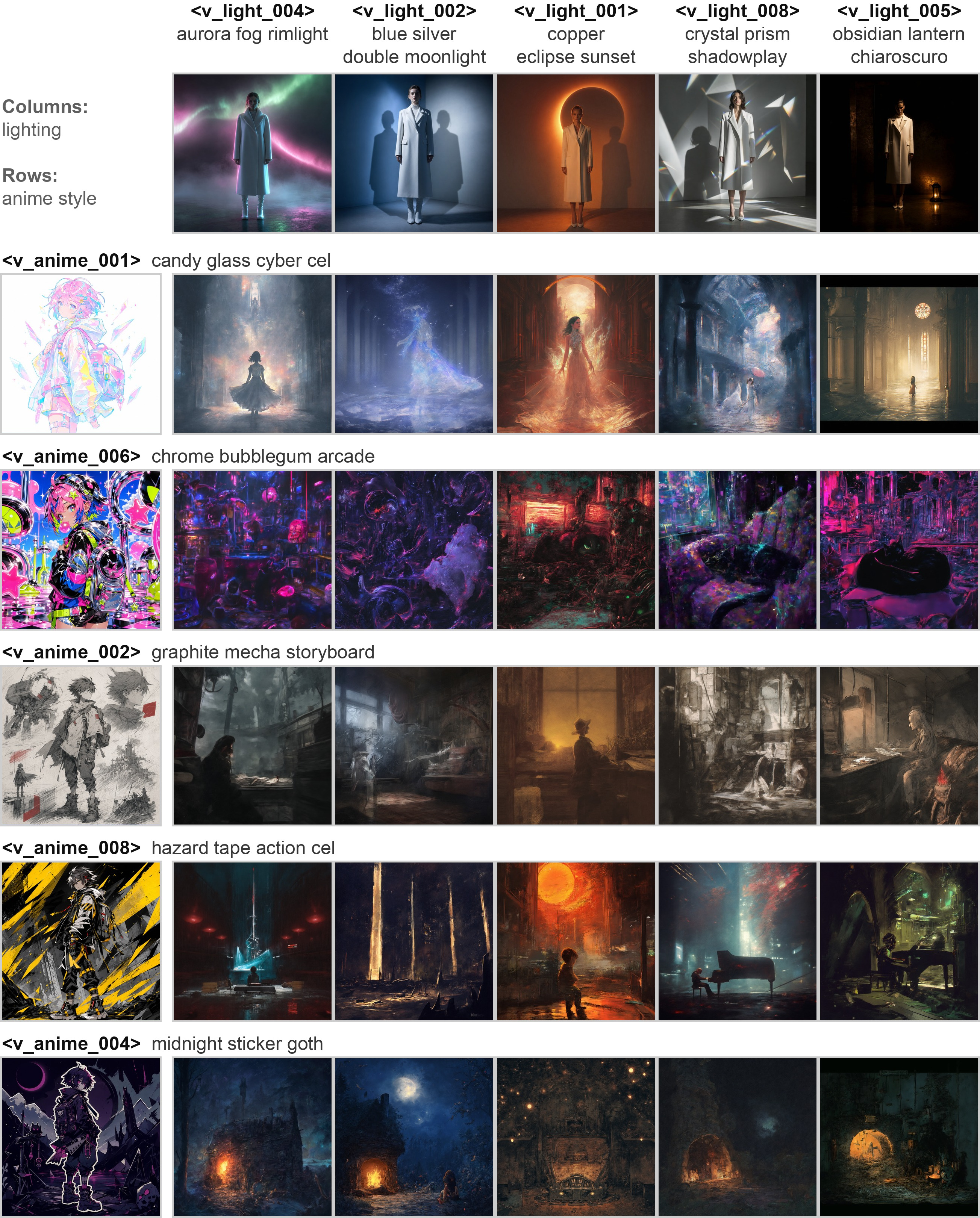}
  \caption{\textbf{2-LoRA same-batch SC-40 anime style $\times$ SC-40
  lighting}, $1024^2$ $28$-step, $B{=}25$ in one forward.
  Rows: $5$ SC-40 anime-style LoRAs. Columns: $5$ SC-40 lighting
  LoRAs. Layout matches
  Fig.~\ref{fig:appendix-t2a-anime-painter}.}
  \label{fig:appendix-t2b-anime-light}
\end{figure*}

\subsection{3-LoRA composition: DB-30 subject $+$ SC-40 anime style $+$ SC-40 lighting}
\label{app:3lora-galleries}

We show $3$-LoRA same-batch composition where each sample
activates three \method{} LoRAs: a DB-30 subject ckpt, an SC-40
anime/painter style ckpt, and an SC-40 lighting ckpt. We use the
DB-30 \texttt{<v\_sub\_001>}~cat and \texttt{<v\_sub\_002>}~dog
subjects (rather than SCIdentity, whose synthetic-animal subject
identities do not interact cleanly with the SC-40 style and lighting
LoRAs), omit the pose axis (which the SC-40 pose ckpt under-fits at
$r{=}16$), and instead cross subject $\times$ anime/painter style
$\times$ lighting. All renders are $1024^2$ $28$-step on a single
A100 80\,GB.

\begin{figure*}[t]
  \centering
  \includegraphics[width=\textwidth]{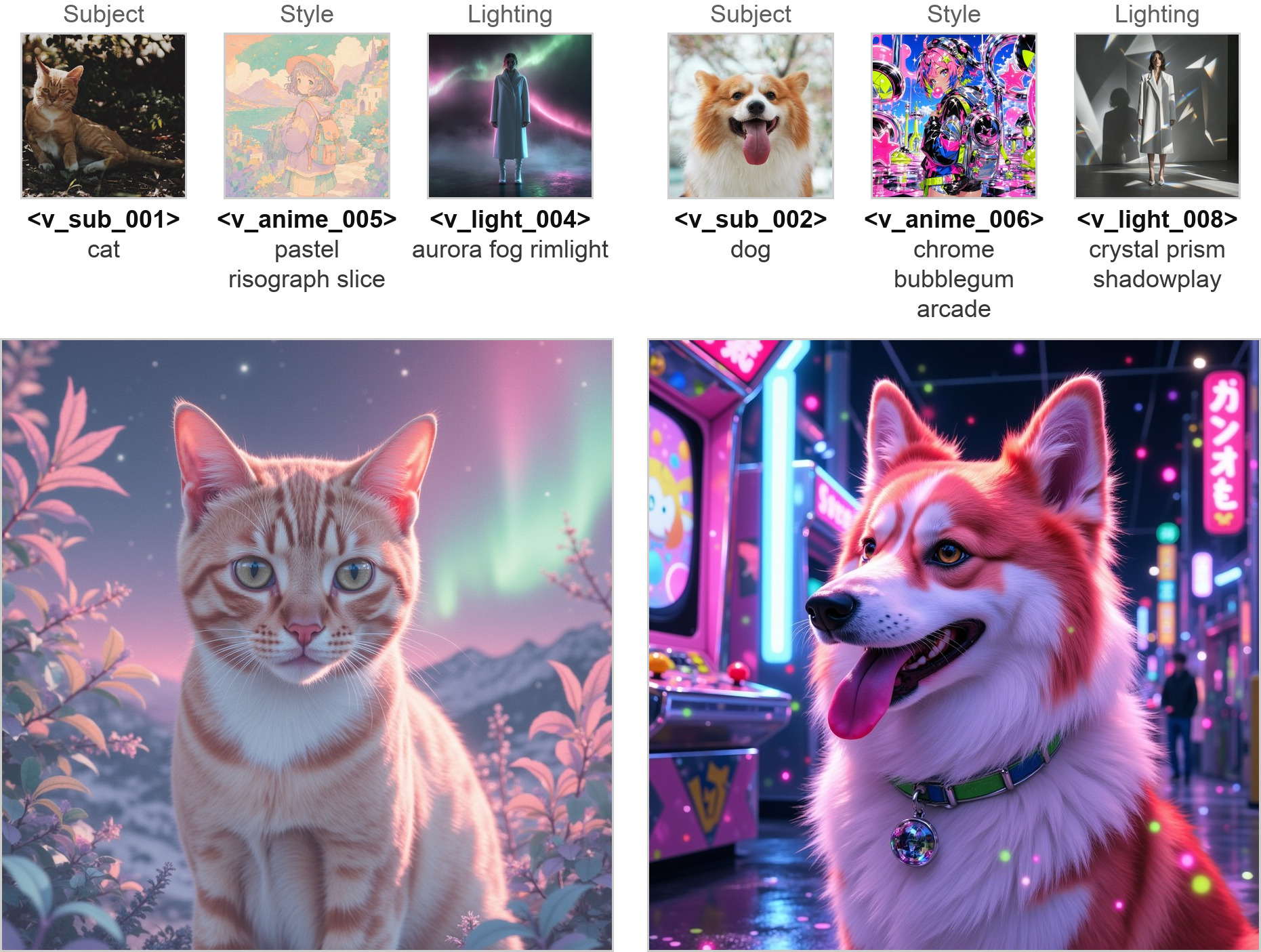}
  \caption{\textbf{Featured 3-LoRA composition picks.} Left:
  \texttt{<v\_sub\_001>}~cat $+$ \texttt{<v\_anime\_005>}~pastel
  risograph slice $+$ \texttt{<v\_light\_004>}~aurora fog rimlight. Right:
  \texttt{<v\_sub\_002>}~dog $+$ \texttt{<v\_anime\_006>}~chrome
  bubblegum arcade $+$ \texttt{<v\_light\_008>}~crystal prism
  shadowplay. Each cell is one slot of a same-batch
  $3$-LoRA forward. The three reference thumbnails above each
  rendered cell show the training images that the subject, style,
  and lighting \method{} LoRAs were trained from.}
  \label{fig:appendix-3lora-featured}
\end{figure*}

\begin{sidewaysfigure*}[p]
  \centering
  \includegraphics[width=\textheight]{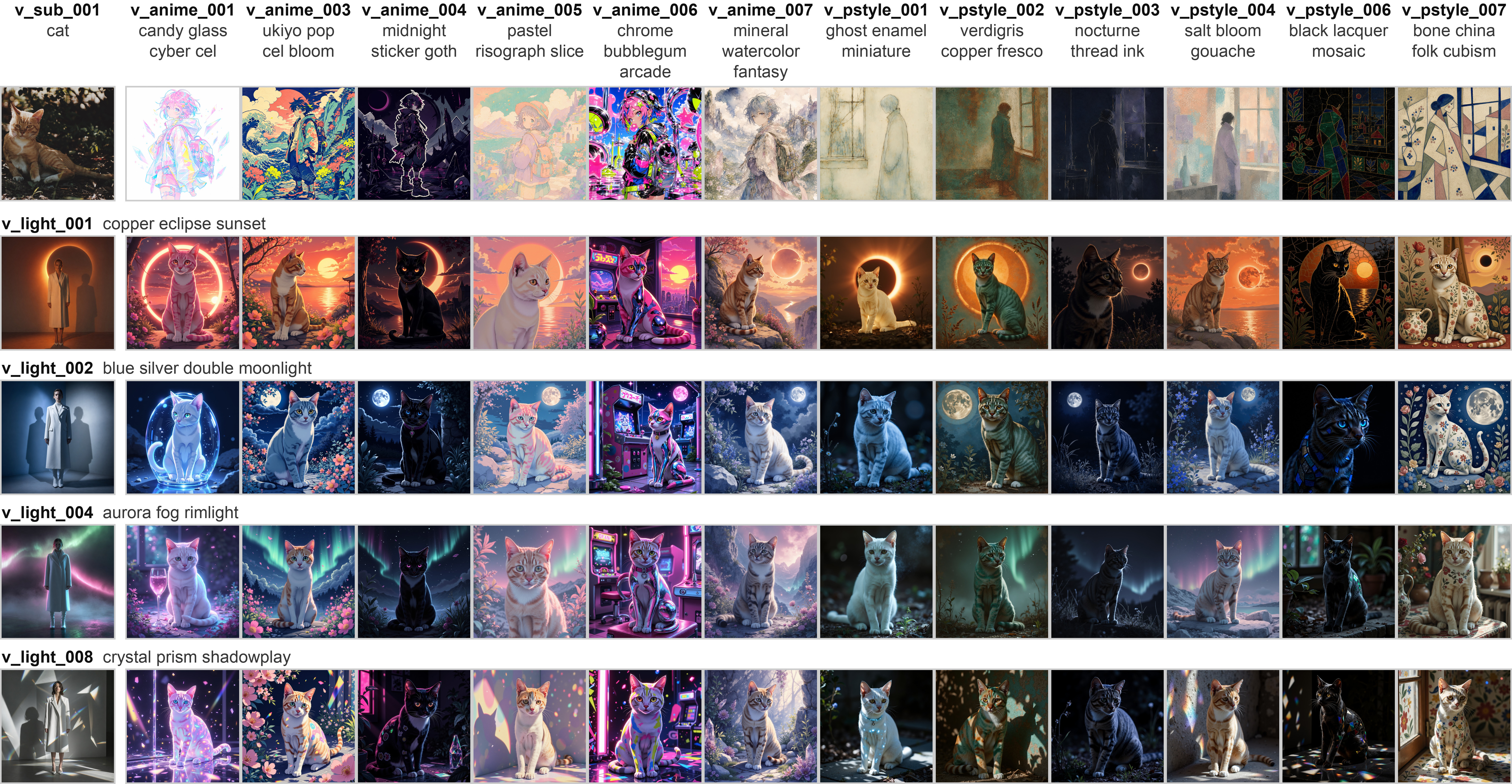}
  \caption{\textbf{3-LoRA same-batch composition, DB-30
  \texttt{<v\_sub\_001>}~cat $\times$ SC-40 style $\times$ SC-40
  lighting}, $1024^2$ $28$-step. Top row: subject reference $+$ $12$
  style references (anime + painter). Left column: $4$ lighting
  references. Body: $4 \times 12 = 48$ composed renders, each
  activating three \method{} LoRAs per-sample.}
  \label{fig:appendix-3lora-cat}
\end{sidewaysfigure*}

\begin{sidewaysfigure*}[p]
  \centering
  \includegraphics[width=\textheight]{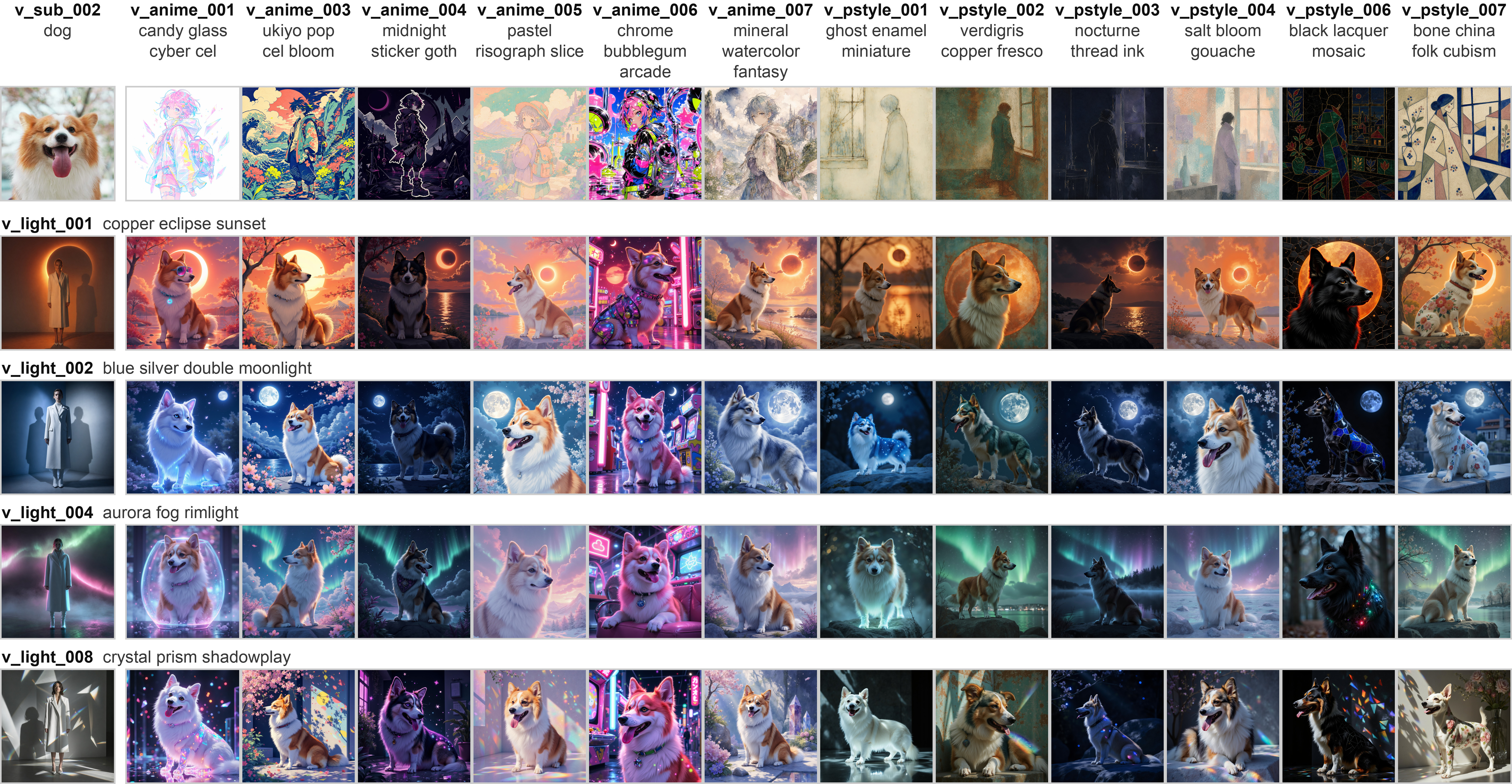}
  \caption{\textbf{3-LoRA same-batch composition, DB-30
  \texttt{<v\_sub\_002>}~dog $\times$ SC-40 style $\times$ SC-40
  lighting}, $1024^2$ $28$-step. Layout matches
  Fig.~\ref{fig:appendix-3lora-cat}.}
  \label{fig:appendix-3lora-dog}
\end{sidewaysfigure*}

Figure~\ref{fig:appendix-3lora-featured} shows two hand-picked cells
that combine subject identity preservation with strong stylisation
and lighting; Figs.~\ref{fig:appendix-3lora-cat}--\ref{fig:appendix-3lora-dog}
present the full $4$-light $\times$ $12$-style sheets for the cat
and dog subjects.

\subsection{Step-efficiency study: \method{} render quality vs steps}

\begin{figure}[!htbp]
  \centering
  \includegraphics[width=\textwidth]{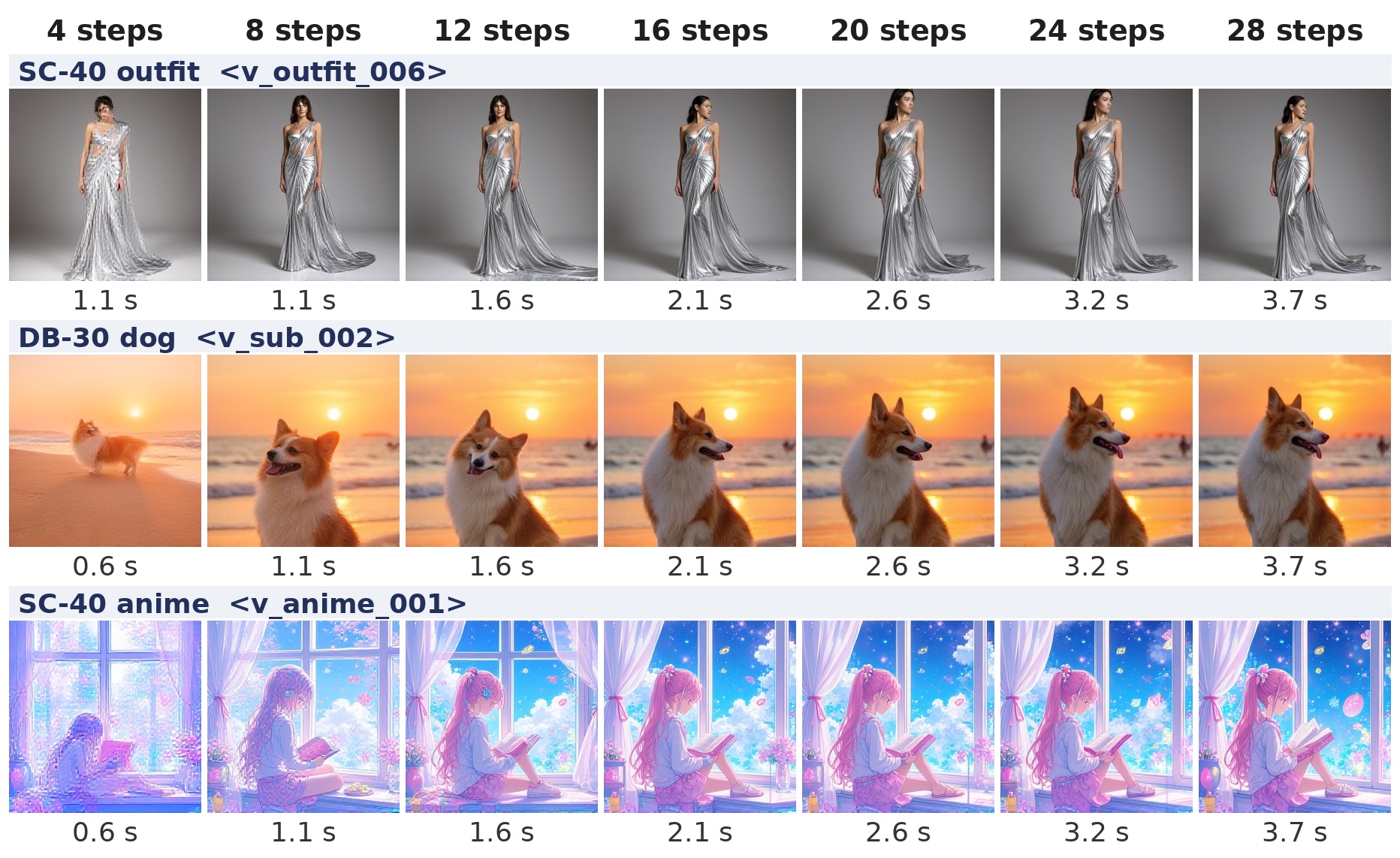}
  \caption{Step sweep at $256^2$. Rows: SC-40 outfit
  \texttt{<v\_outfit\_006>}, DB-30 dog \texttt{<v\_sub\_002>}, SC-40
  anime \texttt{<v\_anime\_001>}. Columns: $4$--$28$ steps.
  The wall time of each render is given below its cell.}
  \label{fig:appendix-step-256}
\end{figure}

\begin{figure}[!htbp]
  \centering
  \includegraphics[width=\textwidth]{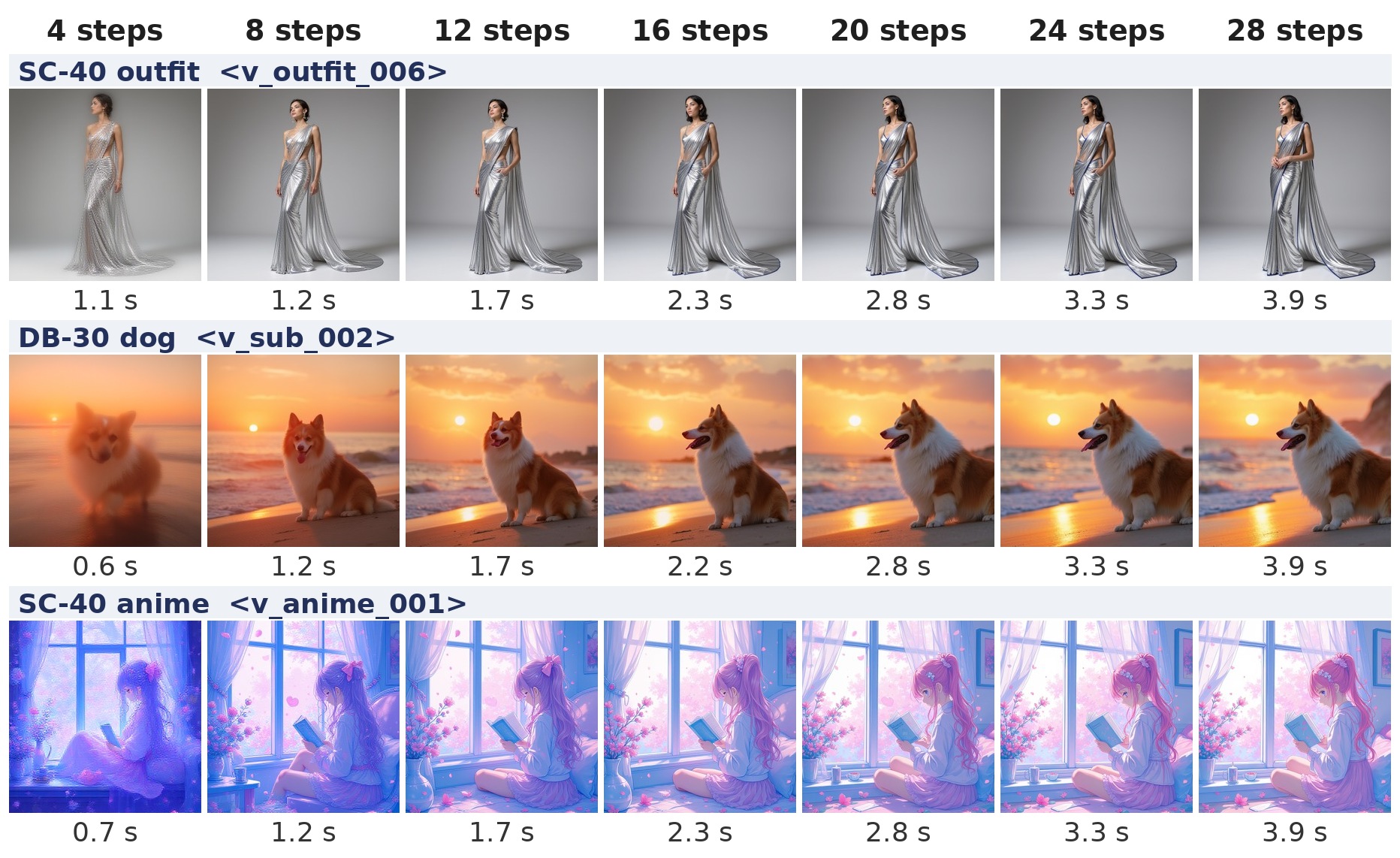}
  \caption{Step sweep at $512^2$. Layout same as
  Fig.~\ref{fig:appendix-step-256}.}
  \label{fig:appendix-step-512}
\end{figure}

\begin{figure}[!htbp]
  \centering
  \includegraphics[width=\textwidth]{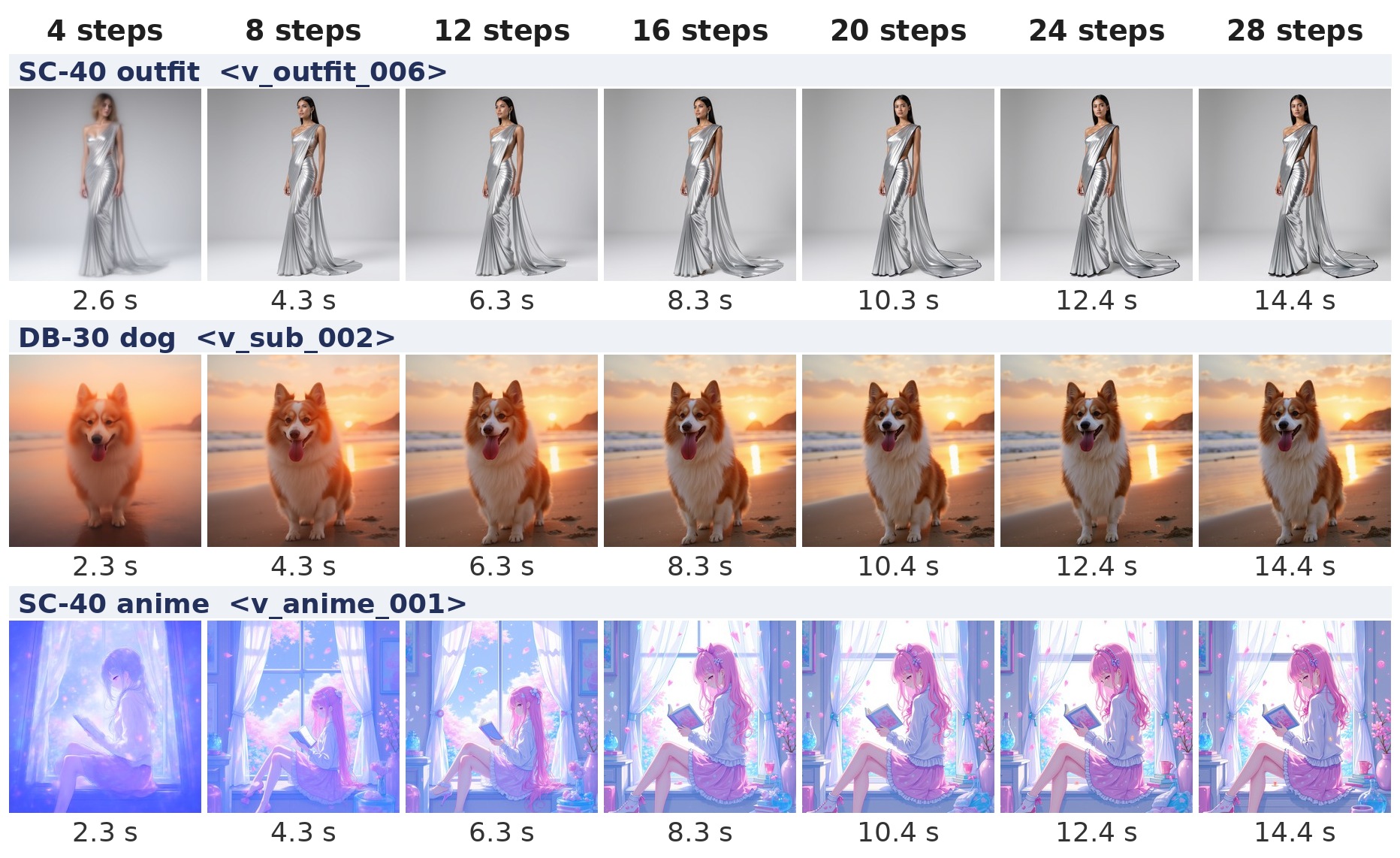}
  \caption{Step sweep at $1024^2$. Layout same as
  Fig.~\ref{fig:appendix-step-256}.}
  \label{fig:appendix-step-1024}
\end{figure}

Figures~\ref{fig:appendix-step-256}--\ref{fig:appendix-step-1024} show
\method{} rendering at $\{4, 8, 12, 16, 20, 24, 28\}$ inference steps for
three representative \method{} LoRAs (one SC-40 outfit, one DB-30 dog, one
SC-40 anime style) at three resolutions. At $512^2$ and $1024^2$, $8$ to
$12$ steps already approach $28$-step quality, motivating our use of
$16$-step inference as the main serving config in
Tab.~\ref{tab:samebatch-walltime}. The $4$-step columns are visibly
under-converged for deployment but are used in the same-batch
microbench because that is the distilled inference budget at which
FLUX-dev still converges.

\subsection{Converter validation: trainer-native \method{} to Diffusers serving path}

The trainer-native inference path
(standard Diffusers LoRA loading followed by fusion)
and our converter, which rekeys the trainer-native
discrete-adapter indices into the Diffusers naming convention and
runs them through our serving forward, agree at pixel level under
identical seed at $1024^2$ $28$-step. Mean $\ell_1$ pixel difference
is $0.48$/$255$ on DB-30 \texttt{<v\_sub\_002>} dog and $0.54$/$255$
on SC-40 \texttt{<v\_outfit\_006>} aerofoil chrome sari gown, both
within bf16 numerical noise. This validates the converter at the
basis of the $N_{\max}$ co-residency claim and the $B{=}96$ serving
claim. The converter is included in the \href{https://github.com/JianJiang1995/LITHE}{code repository}.

\clearpage
\begingroup
\setlength{\textfloatsep}{6pt plus 2pt minus 2pt}
\setlength{\intextsep}{6pt plus 2pt minus 2pt}
\makeatletter
\setlength{\@fptop}{0pt}
\setlength{\@fpsep}{8pt plus 1fil}
\setlength{\@fpbot}{0pt plus 1fil}
\makeatother
\section{Synthetic benchmark gallery: references and prompts}
\label{app:data-gallery}

Figures~\ref{fig:data-gallery-scidentity}--\ref{fig:data-gallery-anime}
visualise representative references from the datasets we generated for
SCIdentity and SC-40. Each panel shows the original generated reference,
an excerpt of the GPT-Image-2 prompt used to create it, and the exact
short LoRA training caption paired with that image. We show two examples
per synthetic category to keep the appendix compact while still exposing
the image-prompt-caption relationship for identity, outfit, lighting,
pose, painterly style, and anime style.

\begin{figure}[!htbp]
  \centering
  \includegraphics[width=\textwidth]{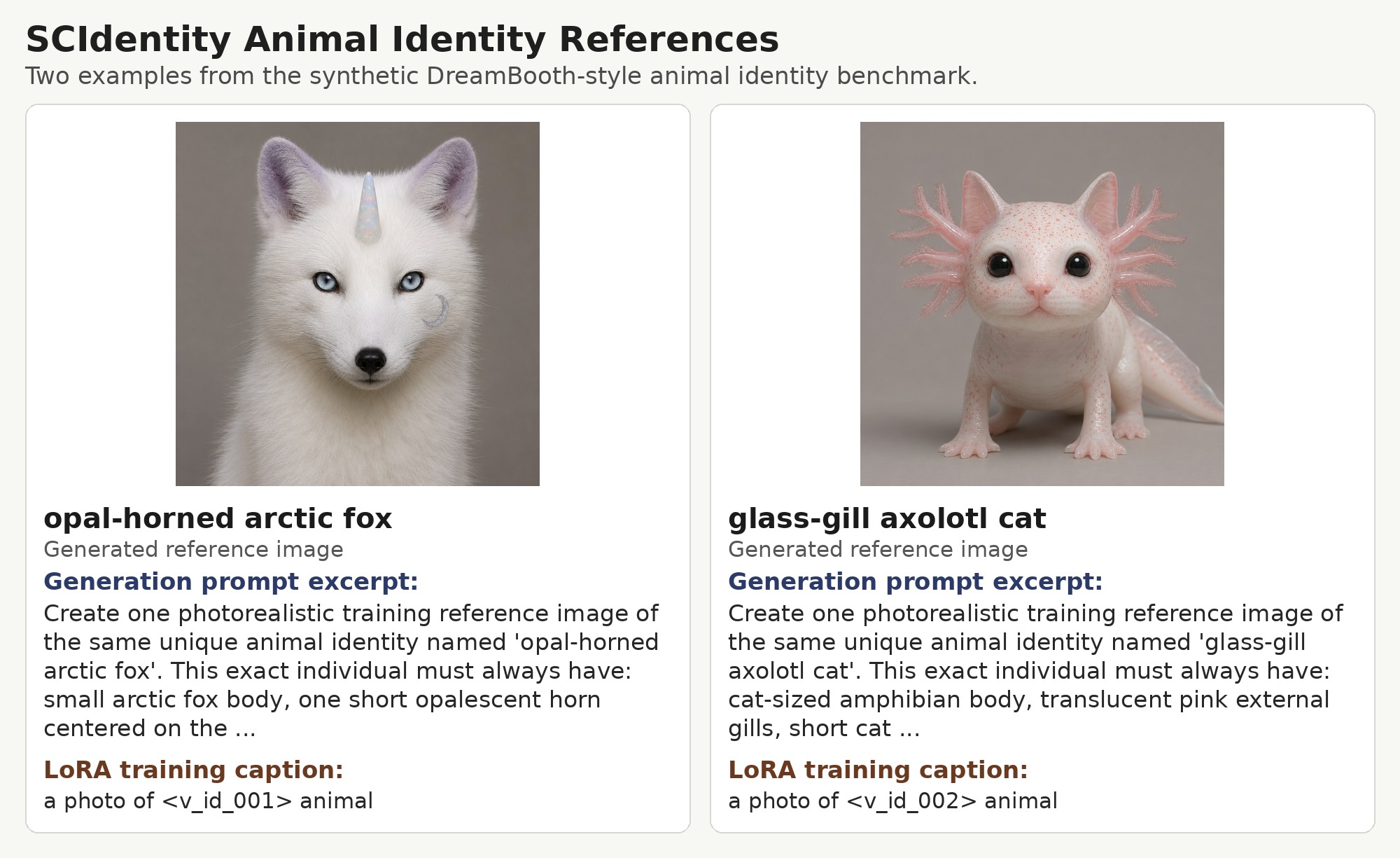}
  \caption{SCIdentity reference gallery. Each panel shows one
  generated animal-identity reference, with the corresponding
  generation prompt excerpt and the canonical DreamBooth caption
  used to drive LoRA training on that image.}
  \label{fig:data-gallery-scidentity}
\end{figure}

\begin{figure}[!htbp]
  \centering
  \includegraphics[width=\textwidth]{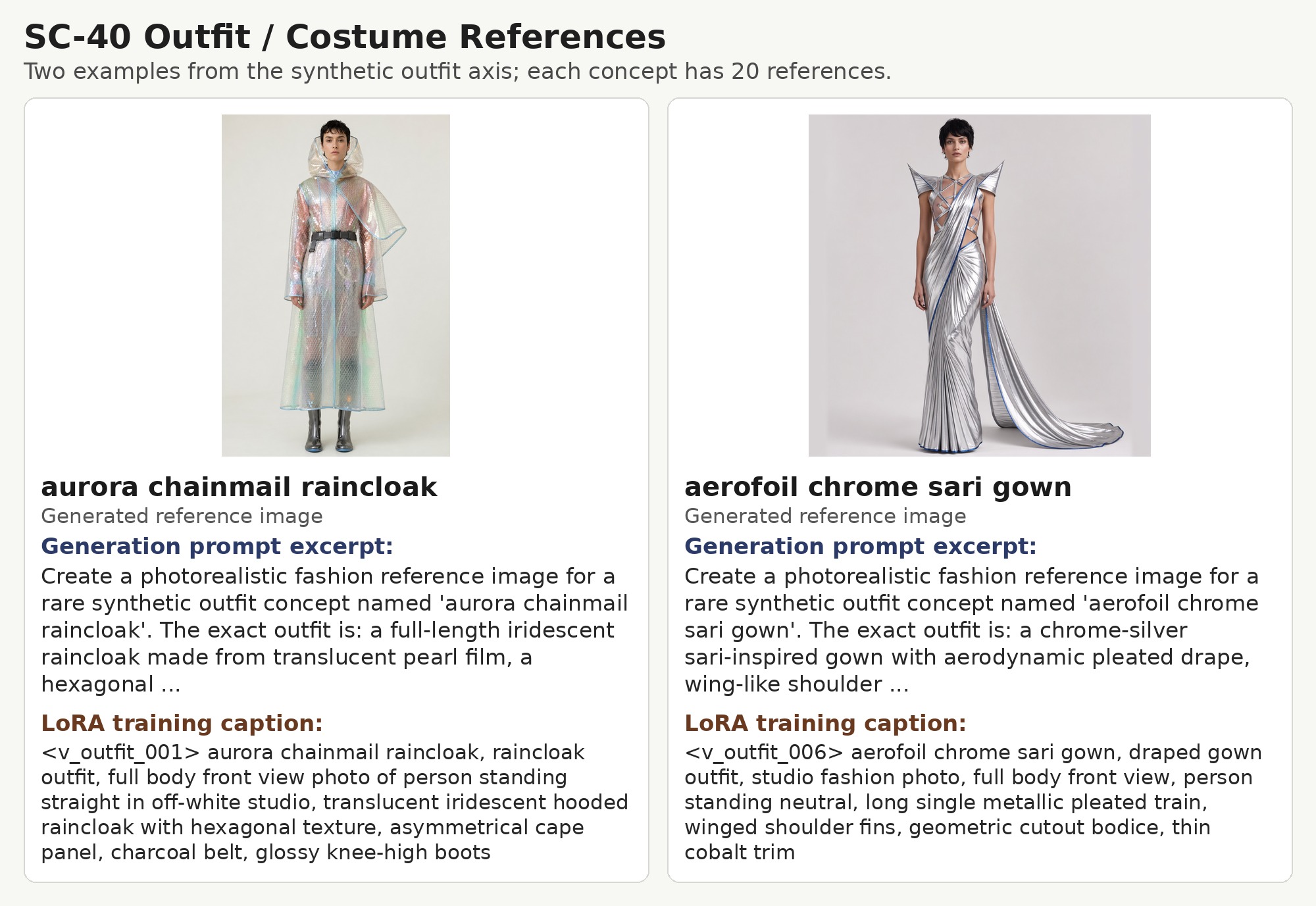}
  \caption{SC-40 outfit/costume reference gallery. The prompt locks rare
  garment construction details while the LoRA caption remains short and
  token-first.}
  \label{fig:data-gallery-outfit}
\end{figure}

\begin{figure}[!htbp]
  \centering
  \includegraphics[width=\textwidth]{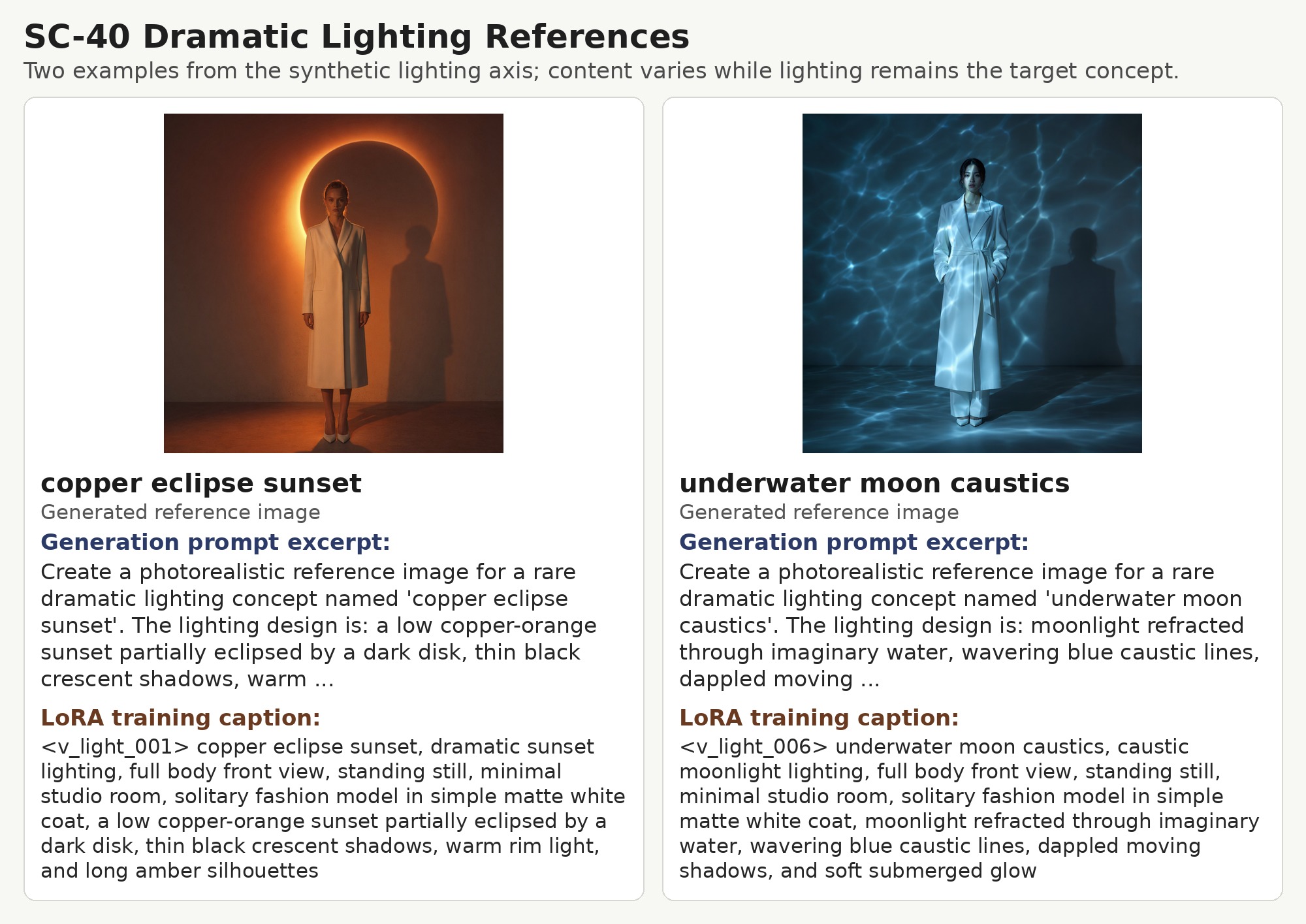}
  \caption{SC-40 dramatic-lighting reference gallery. The generated
  content is intentionally simple so that the lighting concept is the
  main transferable signal.}
  \label{fig:data-gallery-lighting}
\end{figure}

\begin{figure}[!htbp]
  \centering
  \includegraphics[width=\textwidth]{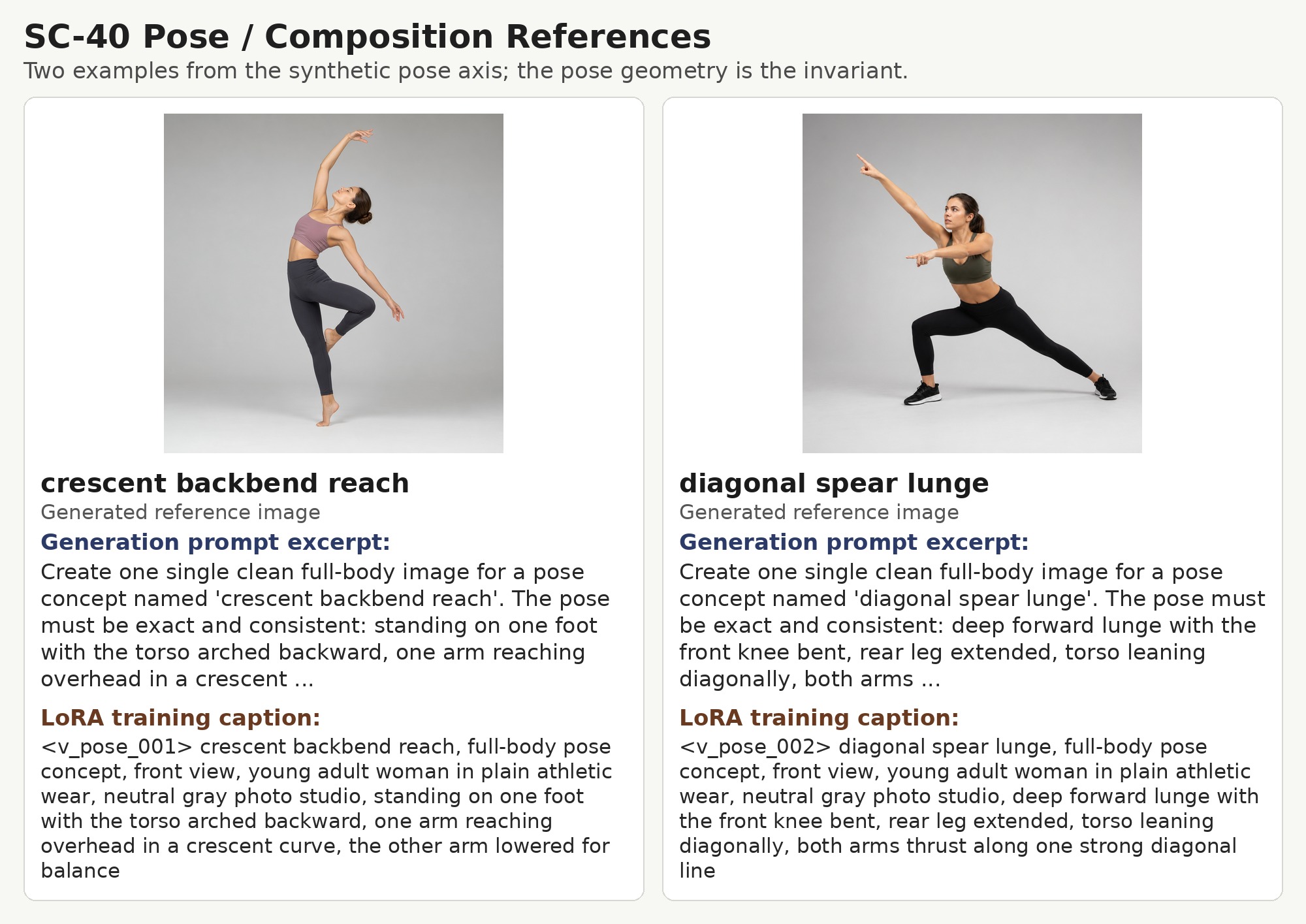}
  \caption{SC-40 pose/composition reference gallery. The prompt fixes
  the target pose geometry while varying the subject and background.}
  \label{fig:data-gallery-pose}
\end{figure}

\begin{figure}[!htbp]
  \centering
  \includegraphics[width=\textwidth]{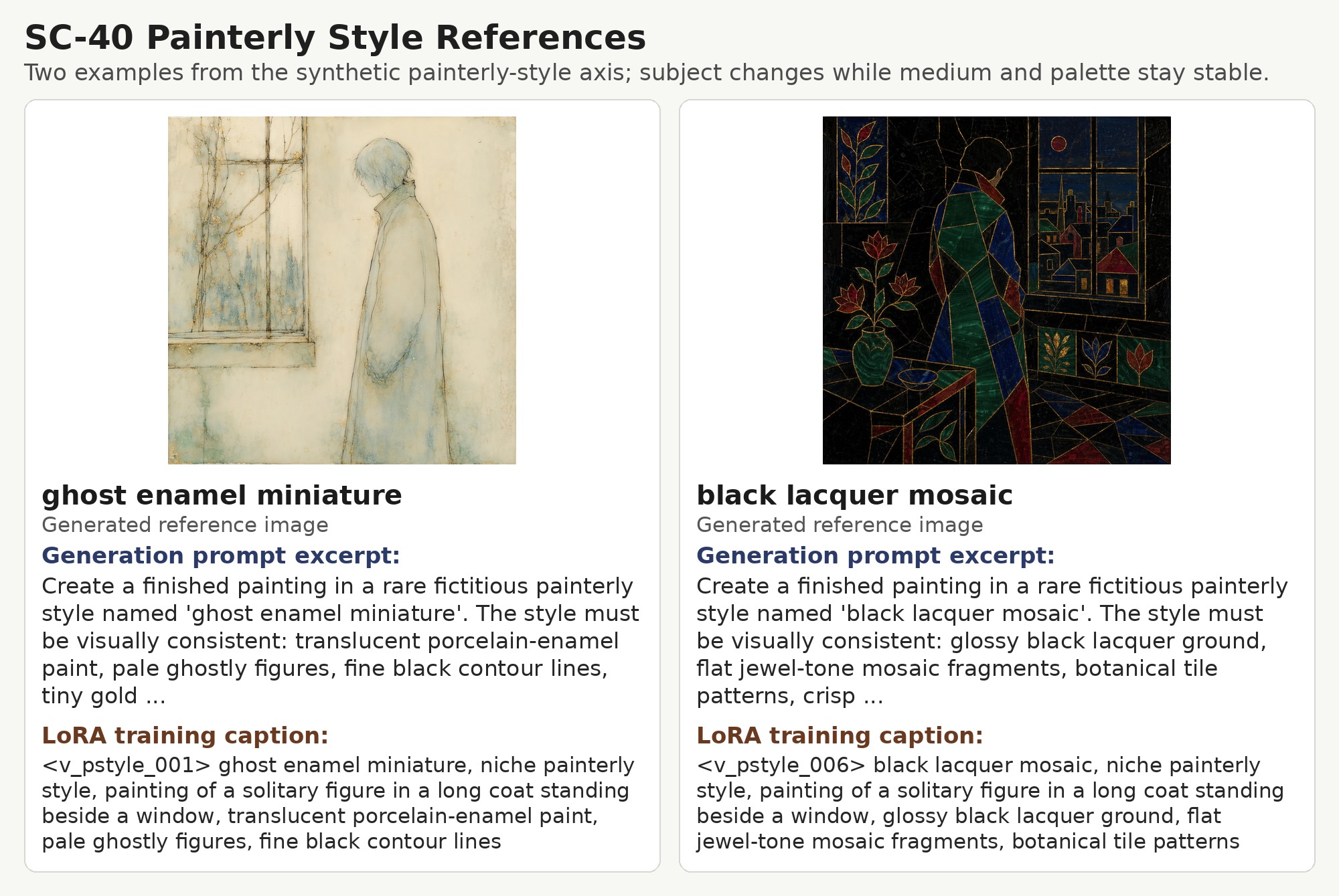}
  \caption{SC-40 painterly-style reference gallery. The concepts are
  fictional visual styles with stable medium, palette, texture, and
  linework constraints.}
  \label{fig:data-gallery-painter}
\end{figure}

\begin{figure}[!htbp]
  \centering
  \includegraphics[width=\textwidth]{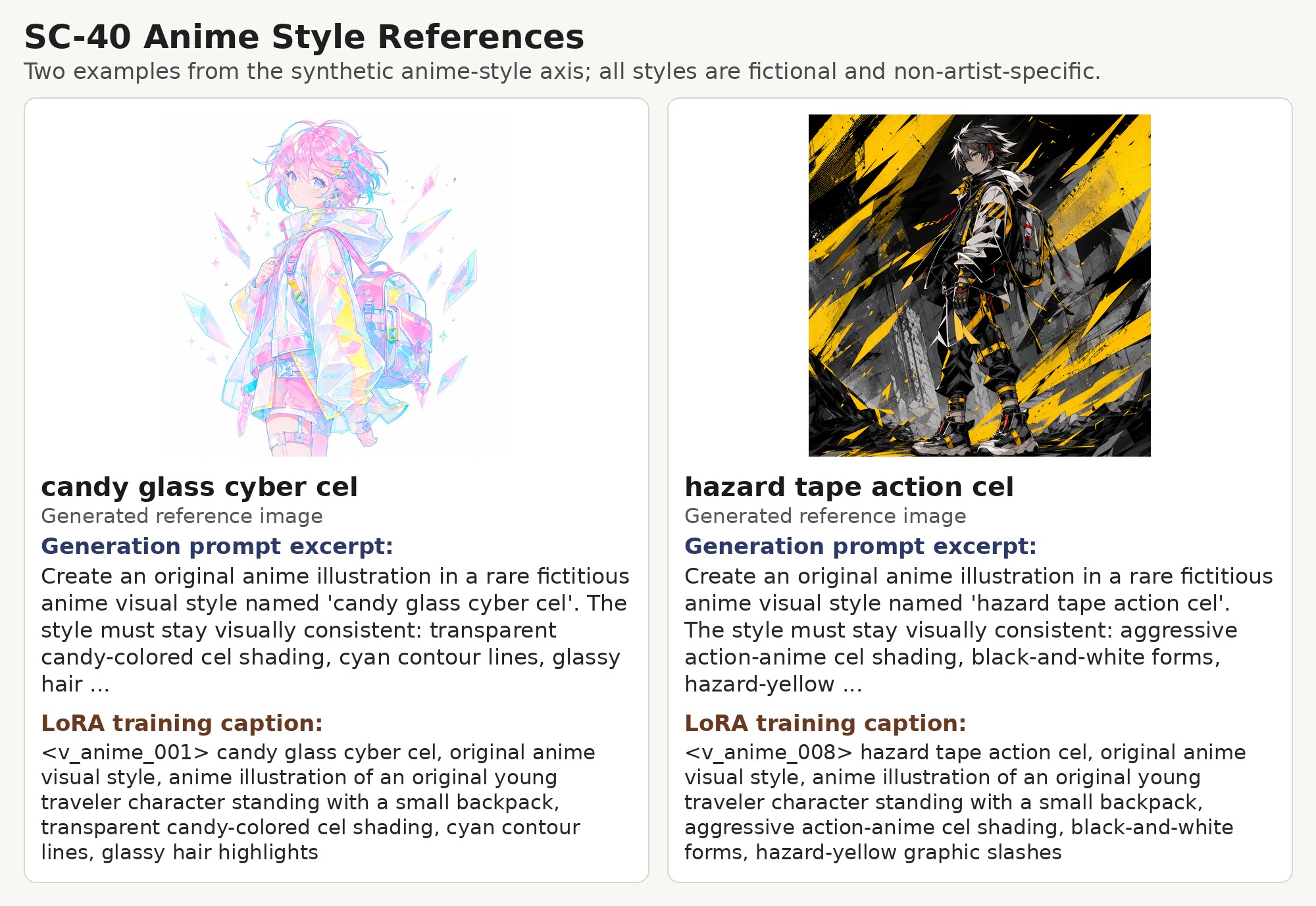}
  \caption{SC-40 anime-style reference gallery. The concepts are
  original non-artist-specific anime styles, each represented by a
  short LoRA caption and a longer, auditable GPT-Image-2 generation
  prompt used to synthesise the training set.}
  \label{fig:data-gallery-anime}
\end{figure}

\FloatBarrier
\endgroup

\section{Storage-matched comparison at full scale}
\label{app:storage-matched}

The main-text storage--quality panel (Tab.~\ref{tab:db30-pareto})
compares \method{} against PEFT baselines at their native operating
points. This section instead fixes the \emph{deployment storage} axis and
asks, at each budget, what quality is reachable. The study covers all
$30$ DreamBooth-30 subjects under one training and judging stack. Every
compressed variant starts from the same freshly retrained dense
rank-$16$ adapter, and ``post hoc'' means compressed after training with
no further gradient step. Scores are
the anchor-judge GPT-5.1 five-dimension average (SI/PF/VQ/SBD/CN) on the
same rubric as Tab.~\ref{tab:db30-pareto}.

\begin{table}[!htbp]
\centering
\caption{\textbf{Storage-matched comparison on DreamBooth-30}
($30$ subjects, GPT-5.1 five-dimension average). Every row below the
dense anchor is either a lower-rank retrain or a post-hoc compression of
the \emph{same} dense rank-$16$ adapter. Methods trained into their
compact form stay within $0.10$ of the dense anchor, while every
sub-$2$-bit post-hoc compression drops clear of that band.}
\label{tab:storage-matched}
\small
\setlength{\tabcolsep}{6pt}
\begin{tabular}{lrr}
\toprule
Method & Disk (MB) $\downarrow$ & GPT-5.1 avg $\uparrow$ \\
\midrule
Dense LoRA $r{=}16$ (compression source) & $103.5$ & $4.72$ \\
Post-hoc NF4 ($4$-bit)                    & $32.4$  & $4.72$ \\
LoRA $r{=}4$                              & $26.1$  & $4.70$ \\
LoRA $r{=}2$                              & $13.2$  & $4.67$ \\
LoRA $r{=}1$ (seeds $42$ / $1$)           & $6.8$   & $4.64$ / $4.64$ \\
Post-hoc $1$-bit scalar                   & $7.8$   & $4.30$ \\
Post-hoc BitDelta                         & $6.5$   & $4.26$ \\
Post-hoc PQ (rate-matched)                & $3.1$   & $4.16$ \\
\method{} codebook, applied post hoc (no STE) & $1.9$ & $4.13$ \\
\midrule
\textbf{\method{} (Ours), trained with STE, seeds $42$ / $1$} & $\bm{3.31}$ & $\bm{4.62}$ / $\bm{4.64}$ \\
\bottomrule
\end{tabular}
\end{table}

\paragraph{Trained-into-compact vs post-hoc.}
The table separates into two regimes. Methods trained directly into a
compact form (\method{} and the low-rank LoRA retrains) cluster
within $0.10$ GPT-avg of the dense anchor. Every post-hoc compression
below $2$ bits falls $0.3$--$0.6$ clear of that band, including the
post-hoc baselines BitDelta and $1$-bit scalar. Post hoc recovers only
at $4$ bits (NF4, at ${\sim}10{\times}$ \method{}'s bytes). The last two rows
isolate the training axis. At the \emph{identical} fixed rate of
$0.42$ bits/scalar, \method{}'s own deterministic codebook scores $4.62$ when trained
into with STE and $4.13$ when applied after training, so the difference
lies entirely in where the optimisation happens. After LZMA-9 the
post-hoc stream is more compressible ($1.9$ vs.\ $3.31$\,MB).

\paragraph{Comparison with rank-$1$ LoRA.}
The closest trained baseline in quality is a rank-$1$ LoRA. Across two
training seeds ($42$, $1$), the paired per-subject difference between
\method{} and rank-$1$ is $-0.01$ GPT-avg. Its $95\%$ bootstrap
interval, $[-0.05, +0.03]$, contains zero (per-subject signs
$13{:}15$ with $2$ even; each method's between-seed spread at most
$0.02$). The two methods are therefore statistically tied, and \method{}
reaches this quality at about half of rank-$1$'s disk footprint
($3.31$ vs.\ $6.8$\,MB).

\paragraph{Three further benchmarks.}
The same picture repeats on CC101-20, SC-40, and a $20$-subject animal
identity suite. For \method{}, rank-$1$, and the same-rate post-hoc
control, the GPT-5.1 averages read $4.37$ / $4.36$ / $3.99$ on CC101-20,
$4.15$ / $4.06$ / $3.44$ on SC-40, and $4.63$ / $4.68$ / $3.92$ on the
animal suite (\method{} nominally ahead on two). Across the four
benchmarks ($110$ concepts), the STE-versus-post-hoc ordering never
changes.

\paragraph{Storage-convention reconciliation.}
Tab.~\ref{tab:storage-recon} collects the three byte counts that appear
in the paper. Two describe the reported $304$-Linear adapter, its raw
bf16 size and its LZMA-9 size, and the LZMA-9 figure is the disk column
above for the retrained stack. The third, $89.7$\,MB, is the bf16 size
of a lighter $342$-Linear configuration without modulation layers,
which no reported quality row uses. The like-for-like axis is bits per
scalar, where \method{} sits at $0.42$ at the fixed $9$-bit rate and
$0.35$ after LZMA-9.

\begin{table}[!htbp]
\centering
\caption{\textbf{Storage conventions for a dense rank-$16$ \fluxd
adapter.} The first two figures describe the same adapter, and the third
counts a smaller module set that no reported quality row uses.}
\label{tab:storage-recon}
\small
\begin{tabular}{lr}
\toprule
Convention & Size \\
\midrule
Raw bf16 payload (uncompressed adapter form)             & $153.3$\,MB \\
LZMA-9 on disk (this section's retrained stack)          & $103.5$\,MB \\
$342$-Linear configuration (no modulation layers)        & $\phantom{1}89.7$\,MB \\
\bottomrule
\end{tabular}
\end{table}

\section{Repeated-run confidence intervals}
\label{app:repeated-ci}

To bound the \method{}-versus-rank-$1$ tie with a measured interval
rather than the trial-noise band of App.~\ref{app:impl-cb}, we retrained
both methods from scratch on three seeds ($42$, $1000$, $2000$) under one
single-GPU regime. All six models were judged in one common pass, so the
comparison is paired seed for seed (Tab.~\ref{tab:repeated-ci}).

\begin{table}[!htbp]
\centering
\caption{\textbf{Three-seed repeated-run comparison} on the five-concept
protocol (GPT-5.1 anchor judge). The paired \method{}$-$rank-$1$
difference is $+0.031$ with a $95\%$ CI of $[-0.107, +0.169]$ that
contains zero, and the per-seed sign flips, so the two are statistically
indistinguishable.}
\label{tab:repeated-ci}
\small
\setlength{\tabcolsep}{6pt}
\begin{tabular}{lrrr}
\toprule
Seed & LoRA $r{=}1$ GPT-avg $\uparrow$ & \method{} (Ours) GPT-avg $\uparrow$ & \method{}$-r{=}1$ \\
\midrule
$42$   & $3.987$ & $4.000$ & $+0.013$ \\
$1000$ & $3.973$ & $3.960$ & $-0.013$ \\
$2000$ & $3.933$ & $4.027$ & $+0.093$ \\
\midrule
mean $\pm$ $95\%$ CI & $3.964 \pm 0.069$ & $3.996 \pm 0.083$ & $+0.031 \pm 0.138$ \\
\bottomrule
\end{tabular}
\end{table}

The between-seed standard deviation is $0.03$ per method, about a third
of that $0.09$ band. The interval includes zero and extends to
about $0.17$ at its upper end. The three-judge panel also finds no
clear difference. The single-GPU run of \method{} comes within
$0.02$ GPT-avg of the main result obtained with four GPUs.

\section{Expanded human evaluation}
\label{app:human-eval}

We ran a blinded human preference study with the pair as the
independent unit. Eight internal volunteer raters cast $668$ blinded votes over identity and
style pairs. Each pair shows \method{} and the storage-matched rank-$1$
LoRA at the same prompt and seed, with method labels hidden, and no rater
saw a pair twice. A vote is one rater's complete four-question rating of one
pair, so the four rows of Tab.~\ref{tab:human-eval} share one set of
$427$ scored pairs. The $668$ votes split into a $94$-vote shared
calibration block and $574$ votes over the $427$ pairs ($324$
single-rater, $103$ multi-rater). For multi-rater pairs we take the
per-pair majority and record an even split as a tie. The reported $p$ is
a two-sided sign test on the decisive (non-tie) pairs.

\begin{table}[!htbp]
\centering
\caption{\textbf{Expanded human evaluation} ($8$ raters, $427$ scored
pairs, \method{} vs.\ storage-matched rank-$1$ LoRA). Ties dominate every
question and no direction reaches significance.}
\label{tab:human-eval}
\small
\setlength{\tabcolsep}{5pt}
\begin{tabular}{lrrrrr}
\toprule
Question & pairs & ties & rank-$1$ wins & \method{} (Ours) wins & sign-test $p$ \\
\midrule
Overall preference     & $427$ & $283$ & $66$ & $78$ & $0.36$ \\
Matches the reference  & $427$ & $314$ & $49$ & $64$ & $0.19$ \\
Follows the prompt     & $427$ & $365$ & $28$ & $34$ & $0.53$ \\
Visual quality         & $427$ & $286$ & $64$ & $77$ & $0.31$ \\
\bottomrule
\end{tabular}
\end{table}

Ties dominate, and the shared calibration block gives raw coarse
inter-rater agreement near $60\%$. With the pair as the unit of
analysis, the overall-preference sign test gives $p{=}0.36$. Human raters find \method{} and the storage-matched rank-$1$ LoRA similar in quality, with no significant preference, and \method{} needs about half the disk footprint ($3.31$ vs.\ $6.8$\,MB).

\section{Modern paging comparison and capacity regime}
\label{app:paging-modern}

The main-text serving comparison (Tab.~\ref{tab:walltime-main}) reports
\method{} against the measured serial-fuse path and resident LoRA-loop
and LoRA${+}$compile upper bounds. This section compares against the
mechanisms of modern paging systems. S-LoRA and Punica are
autoregressive-LM serving engines whose code cannot load a diffusion
transformer. Their unified-paging mechanism pools adapter weights
together with a KV cache, which a diffusion transformer does not have,
so we rebuild its adapter half. Their other signature mechanism, the
batched multi-adapter SGMV kernel, is the kernel \method{}'s same-batch
path runs. We therefore built the remaining components of a modern
pager: a resident pinned-host pool, conversion off the critical path, and
asynchronous double-buffered prefetch that hides the transfer completely
(exposed load wait below $1$\,ms). We measured this pager against the
serial baseline and \method{} on one exclusively held A100 at the
identical $B{=}96$ workload (Tab.~\ref{tab:paging-tiers}). An earlier pass, in which \method{} took $16.43$\,s, measured disk-backed serial fuse on the same workload at $163.5$\,s from cold CephFS, $172.8{\pm}2.4$\,s with a warm OS page cache, and $154.7{\pm}0.9$\,s from local NVMe. CPU-side deserialization and conversion of the weight files dominate the per-swap load, and page-cache warming does not shorten them, so the three storage tiers differ only within run-to-run variation. The advantage of \method{} therefore comes from the representation and the batched kernel and holds across the three storage tiers.

\begin{table}[!htbp]
\centering
\caption{\textbf{Serving-path comparison}, $B{=}96$ distinct rank-$16$
\fluxd adapters, $256^2$/$4$-step, $1{\times}$A100 80\,GB, $3$-trial
mean$\pm$std. Hiding the transfer buys under $4\%$, and
amortising every conversion reaches $41.57$\,s. Only the batched kernel
closes the rest; a fuse-per-adapter pager cannot run it, and
\method{}'s same-batch path is its diffusion port.}
\label{tab:paging-tiers}
\small
\setlength{\tabcolsep}{6pt}
\begin{tabular}{lrr}
\toprule
Serving path & Wall (s) $\downarrow$ & vs.\ ours $\downarrow$ \\
\midrule
Serial CPU-pinned                         & $59.16{\pm}0.30$ & $3.63{\times}$ \\
Async pipelined pager (transfer fully hidden)           & $56.88{\pm}0.35$ & $3.49{\times}$ \\
Diffusers hotswap API with graph compilation & $73.79{\pm}0.58$ & $4.53{\times}$ \\
Idealised hotswap (conversion amortised, in-place)      & $41.57{\pm}0.06$ & $2.55{\times}$ \\
Dense factors resident, same SGMV kernel (control)      & $16.26{\pm}0.12$ & $1.00{\times}$ \\
\midrule
\textbf{\method{} same-batch routing (Ours)}            & $\bm{16.30{\pm}0.08}$ & $\bm{1.00{\times}}$ \\
\bottomrule
\end{tabular}
\end{table}

\paragraph{Comparison with the released SGMV kernel.}
We additionally ran the vLLM release of the Punica/S-LoRA SGMV kernel
head-to-head against our Triton SGMV on the real $304$-layer \fluxd
adapter shapes at $B{=}96$ (Tab.~\ref{tab:sgmv-kernel}). The two kernels
agree to numerical precision (worst-case cosine $1.0000$, max relative
error $10^{-4}$); after FLUX-shape tuning ours runs $2.43{\times}$
faster. The modern batched mechanism is therefore the kernel \method{}
serves with, verified against the released implementation.

\begin{table}[!htbp]
\centering
\caption{\textbf{Batched SGMV kernel, one full $304$-layer pass}
($B{=}96$, real \fluxd shapes). Numerically identical outputs; \method{}
is tuned for FLUX's wide layers.}
\label{tab:sgmv-kernel}
\small
\setlength{\tabcolsep}{6pt}
\begin{tabular}{lr}
\toprule
Kernel & Time (ms) $\downarrow$ \\
\midrule
vLLM release of the Punica / S-LoRA SGMV kernel & $473.9$ \\
\textbf{Triton SGMV (Ours)} & $\bm{195.0}$ \\
\bottomrule
\end{tabular}
\end{table}

\paragraph{Capacity regime.}
Past the residency ceiling the comparison becomes one of capacity, not
speed. On a $500$-distinct-adapter workload at a batch width where both
representations fit ($B{=}64$), dense host-paging and \method{} serve at
the same pipelined wall ($170.2$\,s under a Zipf revisit,
$170.24$ vs.\ $170.15$\,s overlap-estimate). In strict serial order the
pager is even slightly faster, since a $\sim$$9.4$\,ms page-in costs less
than our on-device decode. The pager moves $58$--$86$\,GB per pass over
PCIe, while \method{} moves none. At the table's $B{=}96$ width, dense
paging cannot complete a single batch and runs out of memory at every
tested cache cap. \method{} serves all $500$ requests from a
$4.03$\,GB int16 index footprint (Diffusers split-QKV layout). Speed is equal wherever dense
fits; only \method{} still fits at scale.

\section{Migration and from-scratch control}
\label{app:migration}

Migrating an existing catalogue into \method{} does not require training
from scratch. Each adapter is warm-started from the scale-matched
post-hoc encode, which is already a serving-ready $0.42$-bits/scalar
adapter at zero training, and then continued with a short
straight-through-estimator fine-tune. Tab.~\ref{tab:migration} measures
the recovery curve against a from-scratch control trained at the same
step budgets. Every point was scored in one common judging pass, so the
two columns are directly comparable.

\begin{table}[!htbp]
\centering
\caption{\textbf{Migration recovery curve vs.\ from-scratch control}
(five SC-40 concepts, GPT-5.1 anchor judge). GPT-avg after each
fine-tune step budget for the warm-started migration and for a
from-scratch control at the same budget.}
\label{tab:migration}
\small
\setlength{\tabcolsep}{6pt}
\begin{tabular}{rrr}
\toprule
Fine-tune steps & Migration (warm-started) $\uparrow$ & From-scratch control $\uparrow$ \\
\midrule
$0$ (encode only) & $3.493$ & unusable (random init) \\
$100$             & $3.587$ & $3.613$ \\
$250$             & $3.720$ & $3.773$ \\
$500$             & $3.880$ & $3.893$ \\
\bottomrule
\end{tabular}
\end{table}

The from-scratch $750$-step anchor, which follows the SC-40 training recipe, reads
$4.013$ in this same pass (three-seed mean $3.996{\pm}0.083$,
App.~\ref{app:repeated-ci}) and bounds both columns. At every matched
budget, warm-start and from-scratch sit within $0.06$ GPT-avg, with
per-concept signs split near evenly. Warm-starting therefore neither
accelerates nor penalises training, and the recovery is a property of
the short STE fine-tune itself. What the encode adds is a serving-ready
adapter at zero training. A catalogue can serve from day one, and
quality climbs with the budget its owner chooses to spend: $74\%$ of the
gap is recovered at two-thirds of the budget, at ${\sim}4$ / ${\sim}9$ /
${\sim}18$ minutes per adapter for $100$ / $250$ / $500$ steps on one
A100, against ${\sim}27$ minutes to train from scratch. Migration is
therefore a bounded, one-time per-adapter cost, statistically
indistinguishable from retraining at every matched budget.

\end{document}